%% file: main.tex
\documentclass{article}

\usepackage[preprint]{main}

\usepackage[utf8]{inputenc} 
\usepackage[T1]{fontenc}    
\usepackage{url}            
\usepackage{booktabs}       
\usepackage{amsfonts}       
\usepackage{nicefrac}       
\usepackage{microtype}      
\usepackage{xcolor}         

\usepackage{amsmath}
\usepackage{amssymb}
\usepackage{amsthm}
\usepackage{graphicx}
\usepackage{algorithm}
\usepackage{algorithmic}

\newcommand{\draftfigure}[1]{%
  \IfFileExists{#1}{%
    \includegraphics[width=\columnwidth]{#1}%
  }{%
    \fbox{%
      \parbox[c][3cm][c]{0.90\columnwidth}{%
        \centering
        Figure placeholder\\[4pt]
        \texttt{\detokenize{#1}}%
      }%
    }%
  }%
}

\theoremstyle{plain}
\newtheorem{theorem}{Theorem}[section]
\newtheorem{proposition}[theorem]{Proposition}

\newtheorem{corollary}[theorem]{Corollary}
\theoremstyle{definition}
\newtheorem{definition}[theorem]{Definition}

\theoremstyle{remark}

\usepackage{multirow}
\usepackage{placeins}

\usepackage{hyperref}

\newcommand{\R}{\mathbb R}
\newcommand{\E}{\mathbb E}
\newcommand{\I}{\mathcal I}
\newcommand{\C}{\mathcal C}
\newcommand{\reg}{\mathfrak R}
\newcommand{\norm}[1]{\left\lVert#1\right\rVert}
\newcommand{\xzero}{x^0}
\newcommand{\task}{\mathrm{task}}
\newcommand{\probe}{\mathrm{p}}
\newcommand{\argmax}{\operatorname*{arg\,max}}

\title{Identifying Optimal Decisions from Local Information in Reinforcement Learning}

\author{%
    Zuyuan Zhang\\
    Yale University\\
    \texttt{zuyuan.zhang@yale.edu}\\
    \And
    Sizhe Tang\\
    The George Washington University\\
    \texttt{s.tang1@gwu.edu}\\
}

\begin{document}

\maketitle

\input{01abstract}

\input{02intro}

\input{04solution}

\input{05experiments}

\input{06conclusion}

\medskip

{
\small
\nocite{*}
\bibliographystyle{unsrtnat}
\bibliography{ref}
}


\input{07appendix}


\end{document}

%% file: 01abstract.tex
\begin{abstract}
An action can change future state visitation without
changing expected return under the reference continuation,
yet become decisive after downstream policy improvement.
We formalize decision observability in fully observed
Markov decision processes (MDPs) with horizon $H$, showing how local reward derivatives
factorize into visitation, reward-independent influence,
and task-dependent contrasts that can mask such influence.
Second-order task information identifies the objective
at almost every reference policy, but recovery is not
uniformly stable; under a fixed-reference oracle,
worst-case decision identification requires order $H$.
Adaptive local scalar-return queries can require
exponentially many episodes, whereas complete reference
trajectories suffice with polynomially many on the same
family.
A single centered reward probe reduces the worst-case
sufficient order to two, enabling stable
\emph{Decision Reconstruction} without altering the
task objective.
Estimating influence from offline trajectories improves
return in 58 of 60 matched-critic runs and ties in two
across 17 task configurations.
\end{abstract}

%% file: 02intro.tex
\section{Introduction}

In reinforcement learning (RL), the value of an action
depends on the policy followed after it
\citep{sutton1998reinforcement,puterman2014markov}.
Local reward derivatives guide policy improvement
\citep{williams1992simple,sutton1999policy,
agarwal2021theory,furmston2016approximate,tang2020taylor},
but an action that appears unimportant under the current
policy may become decisive after later decisions improve.
This raises a question prior to policy optimization:
does local reward information contain enough
information to determine an optimal policy?
In particular, we ask whether an action's effect
on future decisions can remain hidden even when
its local reward derivatives are observed exactly.

Consider two initial actions, each with zero immediate
reward. One leads to a region where a later choice
pays either zero or one; the other leads to a region
that always pays one-half. Consider two Markov decision
processes (MDPs) that swap which initial action leads
to which region.
Under a uniform reference policy (the fixed policy at
which information is collected), both regions have
value one-half and are visited equally often. Hence,
changing the initial action probabilities has no
first-order effect on return, and the downstream
first-order derivatives also agree across the models.
Yet an optimal continuation obtains one in the first
region and only one-half in the other. The two models
therefore require opposite initial actions. The ambiguity arises because the initial action is
evaluated under the reference continuation, rather
than according to the improvement opportunities
it makes available. Although a second-order
interaction can resolve this two-stage example,
the same ambiguity can propagate across multiple
intermediate decisions, making higher-order
information necessary.
Unlike conventional temporal credit assignment
or exploration
\citep{arjona2019rudder,pignatelli2023survey,jin2020reward},
the fundamental issue is not how to estimate
the optimization signal, but whether the observed
signal is sufficient to identify optimal decisions.

We call this information problem \emph{decision observability}.
Prior work considers incomplete state or reward feedback
\citep{bleile2025relative,efroni2021reinforcement,
cassel2024near,lancewicki2025near,chen2026outcome} and
decision-relevant representations
\citep{grimm2020value,barreto2017successor}.
We instead ask whether MDPs with known state--action
coordinates but identical local task-return observations
admit a common optimal policy. This is weaker than
identifying the entire objective. We study fixed-reference
policy-probability derivatives and finite-precision
queries nearby; neither oracle reveals transitions or
full trajectories.

The example suggests that two distinct quantities
are involved in evaluating an action: how it changes
future state visitation, and how valuable those
future states are under the current continuation.
Local reward observations combine these quantities,
making the former potentially invisible when the
latter provides no reward contrast.
Our central insight is that local reward information
is a task-dependent projection of reward-independent
decision influence.
For an earlier time--state position $i$, a later
position $j$, and actions $a,b$ distinct from baseline action~0,
the corresponding task Hessian entry $B_{ia,jb}$
at the reference policy admits the factorization
$
    B_{ia,jb}
    = \underbrace{d_i}_{\text{visitation}}
      \underbrace{K_{ia,j}}_{\text{influence}}
      \underbrace{A_{jb}}_{\text{task contrast}}.
$
Here $d_i$ is the reference visitation probability,
$K_{ia,j}$ measures the change in the probability
of visiting $j$ when replacing the baseline action
at $i$ with action $a$, and $A_{jb}$ is the
remaining-return contrast between action $b$ and
the baseline at $j$, both under the reference
continuation.
Thus, even if an earlier action changes where the agent
goes, that influence disappears from the task Hessian
when the affected position has no reference task contrast.
Higher derivatives can expose it through a chain ending
at a nonzero contrast, but the chain can span the entire
horizon. Weak contrasts also make inversion unstable.

The factorization suggests a direct way to remove
this information barrier: replace the unknown,
possibly vanishing task contrast in the observation
channel by a known nonzero contrast, while leaving
the underlying dynamics unchanged.
We achieve this using a centered auxiliary observation
reward with unit reference action contrasts.
Its gradient
reveals visitation and its Hessian reveals influence;
the task gradient then supplies task contrasts. Unlike
reward shaping \citep{ng1999policy}, the probe does not
alter the task objective. Full reference trajectories
also expose these influences directly, without Hessians.
Recovering influence is useful because an action that
increases visitation to a position with substantial
room for policy improvement may become preferable
after that improvement.
This leads to \emph{Decision Reconstruction} (DR):
combine reference action contrasts with downstream
decision gains weighted by their visitation influences.

Our contributions are fourfold:

\textbf{(i) Structural characterization.}
We factorize local reward derivatives and characterize
observability orders and information-equivalence classes.

\textbf{(ii) Information limits.}
Second-order task information is generically sufficient
but not uniformly stable; the fixed-reference worst-case
order equals the horizon $H$. Local scalar-return
observations can require exponentially more episodes
than full trajectories.

\textbf{(iii) Information recovery.}
One centered probe reduces the worst-case sufficient
order to two.
We derive exact, stable DR and a neural realization.

\textbf{(iv) Empirical validation.}
Controlled experiments expose hidden influence; across
17 offline tasks, neural influence correction improves
58 of 60 matched-critic runs and ties in two.

The main text develops the structural analysis,
reconstruction method, and principal guarantees.
Additional characterizations and complete proofs
are provided in the appendix.

%% file: 04solution.tex
\section{Preliminaries}
\label{sec:prelim}

We specify which information is available to the learner
and distinguish recovering the entire return function
from identifying a policy that is optimal in every
compatible MDP.

\subsection{Finite-Horizon MDPs}

Consider a finite-horizon MDP $M$ with horizon $H$,
state layers $\{\mathcal S_t\}_{t=1}^H$, transition law
$P$, expected task reward $r_t(s,a)\in[0,1]$, and
initial distribution $\rho$
\citep{puterman2014markov,sutton1998reinforcement}.
Index each time--state position $(t,s)$ by $i$,
with time $t_i$, state $s_i$, and
$n=\sum_t|\mathcal S_t|$ positions in total.
Write $r(i,a)=r_{t_i}(s_i,a)$ and $P(j\mid i,a)$
for the transition probability to position $j$.
Transitions connect consecutive layers; terminal rows
are zero, and unreachable positions are removed.

Let $\mathcal A=\{0,\ldots,m-1\}$, $m\ge2$, with
baseline action $0$. A Markov policy is represented
by independent probabilities $x_{ia}=\pi(a\mid i)$
for $a>0$, with $x_{i0}=1-\sum_{a>0}x_{ia}$.
Write $x_i$ for its action distribution and
$\mathcal X$ for the product of action simplexes.
Fix a known interior reference policy $\xzero$.
The objective and optimal value are
\begin{equation}
 J_M(x)=\E_{M,x}\left[\sum_{t=1}^H r_t(s_t,a_t)\right],
 \qquad J_M^*=\max_{x\in\mathcal X}J_M(x).
 \label{eq:J}
\end{equation}
Here $(s_t,a_t)$ is the state--action pair at time $t$.
Write $J=J_M$, $J^*=J_M^*$, and $J_{\task}=J_M$
when distinguishing reward channels.
Auxiliary rewards need only be bounded.

Let $P^0_{ij}=\sum_a x^0_{ia}P(j\mid i,a)$ and
$G^0=(I-P^0)^{-1}=\sum_{l=0}^{H-1}(P^0)^l$,
where $I$ denotes an identity matrix of appropriate size.
The reference visitation vector is
$d^\top=\rho^\top G^0$, with $\rho\in\R^n$ supported
on the first layer. Reachability and full reference
support ensure $d_i>0$.
Let $V^0$ be the reference state-value vector and
$Q^x(i,a)$ the expected remaining task return after
choosing $a$ at $i$ and following $x$ thereafter.
Write $Q^0=Q^{\xzero}$ and $Q^*$ for the optimal
action-value function. Define, for $a>0$,
\begin{equation}
 A_{ia}=Q^0(i,a)-Q^0(i,0),\qquad
 D_{ia,j}=P(j\mid i,a)-P(j\mid i,0).
 \label{eq:AD}
\end{equation}
Thus $A\in\R^{n(m-1)}$ is a baseline contrast, not
a policy-centered advantage, and
$D\in\R^{n(m-1)\times n}$ is the transition contrast.
For any $x\in\mathcal X$, define
$\delta_{ia}=x_{ia}-x^0_{ia}$ and the linear map
$\Delta_x:\R^{n(m-1)}\to\R^n$ by
$(\Delta_x h)_i=\sum_{a>0}\delta_{ia}h_{ia}$,
acting columnwise on matrices. The transition matrix
under $x$ is $P^0+\Delta_x D$.

Throughout, $\norm{\cdot}_\infty$ denotes the
maximum absolute entry for vectors and the maximum
absolute row sum for matrices.
The notation $\norm{\cdot}_{\max}$ denotes the
maximum absolute entry of an array.

\subsection{Local Reward Information Models}

\begin{definition}[Local reward information]
\label{def:oracle}
The order-$k$ task information at $\xzero$ is
$\I_k(J)=(J(\xzero),\nabla J(\xzero),\ldots,
\nabla^kJ(\xzero))$, for integers $k\ge0$.
For $k=0$, only the reference return is observed.
Derivatives use the independent coordinates $x_{ia}$,
$a>0$; write $\partial_{ia}=\partial/\partial x_{ia}$.
The oracle returns only this jet, not trajectories,
transitions, or queries at other policies.
For multiple reward channels it returns one jet per channel.
\end{definition}

The return is a polynomial of degree at most $H$,
affine within each time layer. Consequently,
$\I_k(J)$ is equivalent to return observations on
all policies differing from $\xzero$ at no more
than $k$ positions. These derivatives are not taken
with respect to shared neural policy parameters. The reference policy is fixed for information
collection, not for policy optimization. The learner
may select any policy in $\mathcal X$ using the
available observations.

For a model class $\mathcal M$ with common state and
action spaces, a common known reference policy and
positive (not necessarily observed) reference visitation, define
\begin{align}
 \C_k(M)&=\{\widetilde M\in\mathcal M:
 \I_k(J_{\widetilde M})=\I_k(J_M)\},\\
 \reg_k(M)&=\inf_{x\in\mathcal X}
 \sup_{\widetilde M\in\C_k(M)}
 [J_{\widetilde M}^*-J_{\widetilde M}(x)].
 \label{eq:regret}
\end{align}
The sufficient order for tolerance $\epsilon\ge0$ is
$\kappa_\epsilon(M)=\min\{k\ge0:\reg_k(M)\le\epsilon\}$,
with empty minimum $+\infty$; $\kappa_0^{\rm wc}$ is
its supremum for $\epsilon=0$ over admissible models
and references at fixed horizon. Because the observed information is identical across
$\C_k(M)$, the learner must select one policy without
knowing which compatible model is correct. This explains
why the policy minimization precedes the worst-case model
selection in Eq.~\eqref{eq:regret}.
A positive $\reg_k(M)$ means that no such policy is
optimal in every compatible model. Conversely, zero
regret requires only a common optimal policy, not
identification of the underlying MDP or return function.
A positive $\reg_k(M)$ means that no single policy is
optimal from the initial distribution in all those
models, even with exact order-$k$ information.

\begin{definition}[Adaptive local reward oracle]
\label{def:adaptive_oracle}
For $R>0$, an order-$k$ query at any
$x\in\mathcal N_R(\xzero)=\{x\in\mathcal X:
\norm{x-\xzero}_\infty\le R\}$ returns an approximation
$\widetilde{\I}_k(J;x)$ to $(J(x),\ldots,\nabla^kJ(x))$
with entrywise error at most
$\epsilon_{\mathrm{obs}}\ge0$. The learner observes
no trajectories and may output any policy in $\mathcal X$.
\end{definition}

Unlike the fixed-reference oracle, exact queries on
an open neighborhood identify the polynomial. The
adaptive barrier concerns finite precision or sampled
returns.

\section{Decision Observability}
\label{sec:obs}

We characterize how local reward derivatives expose
decision influence, and then remove task-dependent
visibility through a centered observation channel.

\subsection{Decision Influence and Reward Observability}

For $t_i<t_j$, let $p(j\mid i,a)$ denote the conditional
probability of visiting $j$ after taking action $a$
at $i$ and following $\xzero$ thereafter. Define
\begin{equation}
 K_{ia,j}=p(j\mid i,a)-p(j\mid i,0),
 \qquad t_i<t_j,
 \label{eq:K}
\end{equation}
with $K_{ia,j}=0$ otherwise. Equivalently, $K=DG^0$.
This signed, reward-independent influence is related
to action-conditioned successor representations
\citep{dayan1993improving,barreto2017successor}.
For any policy $x$, define
$A^x_{ia}=Q^x(i,a)-Q^x(i,0)$ for $a>0$.
Changing the continuation affects an action contrast
through the values of future states.
Let $V^x$ denote the value vector under policy $x$.
Comparing the action-value equations gives
$A^x-A=D(V^x-V^0)$.
The Bellman equations further imply
$V^x-V^0=G^0\Delta_x A^x$, where $\Delta_x A^x$
measures the local value change from replacing the
reference action distribution under continuation $x$.
Combining these identities with $K=DG^0$ yields
\begin{equation}
 A^x=A+K\Delta_x A^x.
 \label{eq:contrast_recursion}
\end{equation}

Moreover, multiplying the value difference by the
initial distribution gives
$J_M(x)-J_M(\xzero)=d^\top\Delta_x A^x$.
Together with Eq.~\eqref{eq:contrast_recursion},
this shows that both the global return and the
interactions among policy changes can be expressed
using the same three quantities $(d,K,A)$.

\begin{theorem}[Decision information factorization]
\label{thm:factor}
For every $x\in\mathcal X$,
\begin{equation}
 J_M(x)=J_M(\xzero)+d^\top\Delta_x(I-K\Delta_x)^{-1}A.
 \label{eq:resolvent}
\end{equation}
For $l\ge1$ and $t_{i_1}<\cdots<t_{i_l}$, define
$C_{i_1a_1,\ldots,i_la_l}=\partial_{i_1a_1}\cdots
\partial_{i_la_l}J_M(\xzero)$, with all $a_u>0$.
Then
\begin{equation}
 C_{i_1a_1,\ldots,i_la_l}
 =d_{i_1}\prod_{u=1}^{l-1}K_{i_ua_u,i_{u+1}}A_{i_la_l}.
 \label{eq:factor}
\end{equation}
The empty product is one. Any derivative involving
two coordinates from the same time layer is zero.
\end{theorem}

Temporal ordering makes $K\Delta_x$ nilpotent.
Expanding the inverse in Eq.~\eqref{eq:resolvent}
gives a finite series whose linear and quadratic terms
are $d^\top\Delta_x A$ and
$d^\top\Delta_x K\Delta_x A$, respectively.
Each additional order introduces another influence
link before reaching a task contrast.
Let $g=\nabla J(\xzero)$ and $B=\nabla^2J(\xzero)$.
Differentiating these terms gives
\begin{equation}
 g_{ia}=d_iA_{ia},\qquad
 B_{ia,jb}=d_iK_{ia,j}A_{jb}\quad(t_i<t_j).
 \label{eq:gradient}
\end{equation}
The gradient is the visitation-weighted reference
contrast. The Hessian additionally measures how changing
an earlier action alters visitation to $j$, but only
through the task contrast at $j$. If every $A_{jb}=0$,
all corresponding Hessian entries vanish even when
$K_{ia,j}\ne0$. We call this \emph{reward-induced decision
blindness}. Later policy improvement can expose these
hidden effects through higher-order interactions. The missing information is therefore not necessarily
lost from the entire objective. Rather, it may be
encoded in interactions that become visible only when
several decisions are varied together.
This differs from $A=0$ everywhere,
which implies a constant objective by
Eq.~\eqref{eq:resolvent}.

\subsection{The Observability Hierarchy}

Since the task oracle does not observe $d$ separately,
define $W_{ia,j}=d_iK_{ia,j}/d_j$.
Equation~\eqref{eq:factor} becomes
\begin{equation}
 C_{i_1a_1,\ldots,i_la_l}
 =\prod_{u=1}^{l-1}W_{i_ua_u,i_{u+1}}g_{i_la_l}.
 \label{eq:normalized_factor}
\end{equation}

For example, if $g_{jb}=0$ for all $b$, second-order
information cannot expose incoming influence to $j$.
A third-order derivative can expose it if a nonzero
influence from $j$ reaches a later nonzero gradient.
More generally, a nonzero derivative chain starting
at $j$ provides an observation anchor: prepending
the coordinate $(i,a)$ multiplies its coefficient by
$W_{ia,j}$ in Eq.~\eqref{eq:normalized_factor}.
Dividing the extended derivative by this anchor
therefore recovers the incoming influence.
If the shortest nonzero derivative starting at $j$
has order $l$, this influence is exposed at order
$l+1$.
Thus, the minimum observation order for an incoming
influence is governed by the shortest downstream
influence path to a nonzero gradient, rather than
by the temporal distance between the two positions.
Two models have identical order-$k$ task information
precisely when their reference returns, gradients,
and incoming normalized influences exposed within
this order agree
(Proposition~\ref{prop:graph}, Theorem~\ref{thm:equiv}).
However, identifying every influence is unnecessary
if the remaining ambiguity leaves a common optimal policy.

\subsection{Reward-Independent Observation}
\label{sec:probe}

The preceding analysis suggests that recovering
influence does not inherently require high-order
information; the difficulty arises from the absence
of a reliable downstream observation anchor.
Rather than searching for such anchors through
higher-order derivatives, we seek an observation
reward that creates a known, nonzero reference
contrast at every position.
An action indicator provides a unit immediate
reward contrast, but its future rewards may still
depend on the states reached by the current action.
We eliminate this continuation dependence by
subtracting its statewise reference expectation,
giving the centered probe reward
\begin{equation}
 r_{\probe}(i,a)=\mathbf1\{a\ne0\}-(1-x^0_{i0}).
 \label{eq:probe}
\end{equation}
Its reference expected reward is zero at every position,
so its reference continuation value is zero and every
nonbaseline action has probe contrast $A^\probe_{ia}=1$.
Let $J_{\probe,M}$ be its expected cumulative return
in $M$, abbreviated $J_\probe$, with reference
gradient $g^\probe$ and Hessian $B^\probe$. Then
\begin{equation}
 g^\probe_{ia}=d_i,\qquad
 B^\probe_{ia,jb}=d_iK_{ia,j}\quad(t_i<t_j).
 \label{eq:probederiv}
\end{equation}
Consequently $d_i=g^\probe_{i1}>0$,
$K_{ia,j}=B^\probe_{ia,j1}/d_i$ for $t_i<t_j$, and
$A_{ia}=g_{ia}/d_i$. Unlike task-Hessian inversion,
none of these ratios divides by a task contrast.
For visitation $d_j(x)$ under policy $x$,
$\left.\partial_{ia}d_j(x)\right|_{x=\xzero}=d_iK_{ia,j}$
when $t_i<t_j$.
Thus the probe isolates the occupancy sensitivity
that is also observable from full reference trajectories.
Let $\kappa_{0,\probe}^{\rm wc}$
be the worst-case sufficient order when equivalence
classes use the augmented jets
$(\I_k(J_M),\I_k(J_{\probe,M}))$.
The probe is an observation reward, not reward shaping
\citep{ng1999policy}; the pair $(d,K)$ can be reused
across tasks (Corollary~\ref{cor:reuse}).

\section{Decision Reconstruction}
\label{sec:method}

We now use the recovered representation to plan under
the original reward, first exactly and then from
reference trajectories with neural approximation.

\subsection{Reconstruction from Exact Local Information}

Recovering $A$ and $K$ does not justify choosing
actions greedily according to $A$, since $A$ evaluates
the reference continuation rather than the improved one.
Instead, Eq.~\eqref{eq:contrast_recursion} shows that
each downstream policy change contributes to earlier
action contrasts through its visitation influence.
The apparent difficulty is that the corrected action
contrasts depend on the policy they are used to select.
Temporal ordering resolves this circular dependence:
each contrast depends only on decisions at strictly
later positions. We can therefore determine the
continuation contrasts $h_{ia}$ and statewise
corrections $z_i$ backwards from the terminal layer:
\begin{align}
 h_{ia}&=A_{ia}+\sum_{j:t_j>t_i}K_{ia,j}z_j,
 \qquad a>0,\\
 z_i&=\sum_{a>0}(\widehat x_{ia}-x^0_{ia})h_{ia}.
 \label{eq:backward}
\end{align}
Set $h_{i0}=0$.
Here $\widehat x_i$ is the selected action distribution.
At each layer, compute $h_{ia}$ using the already fixed
later decisions, select
$\widehat a_i\in\argmax_{a\in\mathcal A}h_{ia}$,
set $\widehat x_i$ to its point mass, and compute $z_i$.
Here $z_i\ge0$ measures the improvement obtained
by replacing the reference action distribution with
the selected greedy action under the same continuation.
At the final layer, there are no downstream decisions
to improve, so $h_{ia}=A_{ia}$.
At earlier layers, an action becomes more attractive
if it increases visitation to positions with large
downstream gains, and less attractive if it reduces
their visitation. The term $K_{ia,j}z_j$ quantifies
exactly this correction. By
Eq.~\eqref{eq:contrast_recursion}, once the later choices
are fixed, $h$ gives their exact continuation contrasts.
Backward greedy choices are therefore optimal
(Algorithm~\ref{alg:dr}).

\begin{theorem}[Exact planning]
\label{thm:plan}
Given exact $A,K$, Algorithm~\ref{alg:dr} returns an
all-state optimal deterministic Markov policy.
Dense time and storage complexity are $O(n^2(m-1))$
after information extraction. The centered probe
recovers the representation from at most second-order
local information.
\end{theorem}

Replacing $(A,K)$ by $(g,W)$ scales contrasts by $d_i$
and preserves greedy actions. DR is equivalent to
Bellman planning when its representation comes from a
valid model (Proposition~\ref{prop:model_equivalence});
its distinction is the information representation,
not a different optimality criterion.

\subsection{Trajectory-Based Estimation}

The probe Hessian is useful because it isolates
decision influence, not because second-order
differentiation is itself necessary for reconstruction.
When complete trajectories are available, the same
influence can be estimated by comparing future
visitation conditional on different current actions.
Let $\mathcal D=\{\tau^q\}_{q=1}^N$ contain $N$ independent
reference trajectories, with
$\tau^q=\{(i_t^q,a_t^q,r_t^q)\}_{t=1}^H$ and remaining
sampled return $Y_t^q=\sum_{\ell=t}^H r_\ell^q$.
For each observed $(i,a)$, let $\widehat Q^0(i,a)$ be
the conditional mean of $Y_{t_i}^q$ and
$\widehat p(j\mid i,a)$ the conditional fraction
visiting $j$ at time $t_j$, among trajectories
with $(i_{t_i}^q,a_{t_i}^q)=(i,a)$.
Estimate
\begin{align}
 \widehat A_{ia}&=\widehat Q^0(i,a)-\widehat Q^0(i,0),\\
 \widehat K_{ia,j}&=\widehat p(j\mid i,a)-\widehat p(j\mid i,0),
 \quad t_i<t_j,
 \label{eq:estimators}
\end{align}
Set influence to zero for $t_j\le t_i$. The estimators
require observations of both $(i,a)$ and $(i,0)$;
bounded defaults for missing pairs do not ensure accuracy.
The first difference estimates the reference task
contrast, while the second directly estimates the
occupancy response isolated by the probe Hessian.
Thus, the probe establishes which information is
sufficient, whereas complete reference trajectories
provide a direct way to estimate that information
without new rollouts or explicit Hessians.
Grouped computation avoids forming dense $\widehat K$
(Appendix~\ref{app:baselines}).

\subsection{Neural Decision Reconstruction}
\label{sec:neural_dr}

Directly storing $K$ requires a separate influence
coefficient for each source action and future position.
However, reconstruction only uses these coefficients
through their weighted sum against downstream gains.
To express this sum as an expectation over reference
trajectories, we normalize conditional visitation by
marginal reference visitation. Specifically, for
$t_i<t_j$ and $a\in\mathcal A$, define the normalized
occupancy
\begin{equation}
 \Gamma_{ia,j}=p(j\mid i,a)/d_j.
 \label{eq:occupancy_ratio}
\end{equation}
Let $u_\theta(i,a),v_\nu(j)\in\R^{p_{\mathrm{emb}}}$
be embeddings parameterized by $\theta,\nu$, with dimension
$p_{\mathrm{emb}}$. Following reward-independent predictive
representations \citep{barreto2018transfer,touati2021learning,
touati2022does,eysenbach2022contrastive}, approximate
\begin{equation}
 \widehat\Gamma_{ia,j}=u_\theta(i,a)^\top v_\nu(j).
 \label{eq:neural_ratio}
\end{equation}
Since $K_{ia,j}=d_j(\Gamma_{ia,j}-\Gamma_{i0,j})$,
its estimated representation is
\begin{equation}
 \widehat K_{ia,j}=\widehat d_j
 [u_\theta(i,a)-u_\theta(i,0)]^\top v_\nu(j),
 \quad t_i<t_j,
 \label{eq:neural_influence}
\end{equation}
and zero otherwise, with empirical visitation
$\widehat d_j=N^{-1}\sum_q\mathbf1\{i_{t_j}^q=j\}$.

Let $\E_+$ and $\E_-$ denote expectations over ordered
triples $(i_t,a_t,i_\ell)$ and $(i_t,a_t,i'_\ell)$,
respectively, with $t<\ell$. Both use the same distribution
with full support over ordered times and the same source
state--action marginal; $i_\ell$ is from the source
reference trajectory and $i'_\ell$ from an independent
reference trajectory at time $\ell$.
Least-squares density-ratio learning
\citep{kanamori2009least} minimizes
\begin{equation}
 \mathcal L_{\mathrm{inf}}(\theta,\nu)
 =\E_-[\widehat\Gamma_{ia,j}^{\,2}]
 -2\E_+[\widehat\Gamma_{ia,j}].
 \label{eq:neural_influence_loss}
\end{equation}
Conditioned on the source pair and target time,
positive samples follow $p(j\mid i,a)$, whereas
negative samples follow the marginal visitation $d_j$.
Because their source and time marginals agree,
their density ratio is precisely $\Gamma_{ia,j}$.
Completing the square in the loss gives
$
 \mathcal L_{\mathrm{inf}}
 =\E_-[(\widehat\Gamma_{ia,j}-\Gamma_{ia,j})^2]
 +\mathrm{const}.
$
Thus the population objective estimates the occupancy
ratio required for reconstructing decision influence.

Independently, fit the reference critic $Q_\omega^0$
with parameters $\omega$ by
\begin{equation}
 \mathcal L_{\mathrm{task}}(\omega)
 =\E_{\mathcal D}[(Q_\omega^0(i_t^q,a_t^q)-Y_t^q)^2],
 \label{eq:neural_task_loss}
\end{equation}
where $\E_{\mathcal D}$ averages sampled trajectory--time
pairs. Set $\widehat A_{ia}=Q_\omega^0(i,a)-Q_\omega^0(i,0)$.
The influence parameters receive no task-loss gradients.

The embedding factorization allows the contributions
of future positions to be aggregated independently
of the current source action. Consequently, the same
downstream representation can be reused when comparing
different actions. Substituting
Eq.~\eqref{eq:neural_influence} into DR yields
\begin{equation}
 \widehat h_{ia}=\widehat A_{ia}+
 [u_\theta(i,a)-u_\theta(i,0)]^\top c_{t_i},
 \quad a>0,
 \label{eq:neural_backward}
\end{equation}
where $\widehat h_{i0}=0$ and
\begin{equation}
 c_t=\sum_{j:t_j>t}\widehat d_j v_\nu(j)\widehat z_j.
 \label{eq:neural_context}
\end{equation}
Initialize $c_H=0$. At each position, select
$\widehat a_i\in\argmax_{a\in\mathcal A}\widehat h_{ia}$ and set
$\widehat z_i=\widehat h_{i\widehat a_i}-
\sum_{a\in\mathcal A}x^0_{ia}\widehat h_{ia}$.
After computing the gains at layer $t$, update
the context using the reference trajectories:
$
 c_{t-1}=c_t+\frac1N\sum_{q=1}^N
 v_\nu(i_t^q)\widehat z_{i_t^q}.
$
This follows directly from the empirical visitation
weights in Eq.~\eqref{eq:neural_context} and avoids
enumerating all future positions.
After the backward pass, the resulting policy can
be evaluated at position $i$ using
\begin{equation}
 \widehat a(i)\in\argmax_{a\in\mathcal A}
 [Q_\omega^0(i,a)+u_\theta(i,a)^\top c_{t_i}].
 \label{eq:neural_policy}
\end{equation}
The context summarizes downstream gains, turning a
reference critic into a continuation-corrected scorer.
After neural outputs are computed, reconstruction costs
$O(NHm p_{\mathrm{emb}})$ operations and
$O(Hp_{\mathrm{emb}})$ context storage.
Proposition~\ref{prop:neural_exact} establishes exact
realizability.

\section{Information Limits and Reconstruction Stability}
\label{sec:theory}

The probe and trajectory estimators expose the same
population representation. We now ask whether task-only
information could recover optimal decisions just as
reliably, and quantify the regret when reconstruction
uses approximate estimates.

\subsection{Information-Order and Sample Complexity}

For the pair of models $M_+,M_-$, write
$J_\sigma=J_{M_\sigma}$ and $J_\sigma^*=J_{M_\sigma}^*$
for $\sigma\in\{+,-\}$. A degree-$H$ objective does not
by itself require order-$H$ observations for optimal
decisions; the lower bound must separate optimal policies.

\begin{theorem}[Worst-case information-order separation]
\label{thm:separation}
Fix $H\ge2$. For admissible layered MDPs with binary
actions, $\kappa_0^{\rm wc}=H$. There exist two MDPs with
$O(H)$ positions, identical rewards, reference mean dynamics
and visitation, and minimum reference state--action
probability at least $H^{-2}$, satisfying
\begin{equation}
 \I_{H-1}(J_+)=\I_{H-1}(J_-),\quad
 \inf_{x\in\mathcal X}\max_{\sigma\in\{+,-\}}
 [J_\sigma^*-J_\sigma(x)]\ge\frac{1}{4e}.
 \label{eq:lb}
\end{equation}
The lower bound also holds in expectation for randomized
choices of common Markov policies. With the probe in
Eq.~\eqref{eq:probe}, the augmented sufficient order is
\begin{equation}
 \kappa_{0,\probe}^{\rm wc}=2.
 \label{eq:aug_order}
\end{equation}
For arbitrary finite action sets with at least two actions,
$(\I_1(J_M),\I_2(J_{\probe,M}))$ identifies the entire
task objective, without a task Hessian.
\end{theorem}

The mechanism underlying this lower bound is a return
difference of the form
$
 J_+(x)-J_-(x)=2\prod_{t=1}^H\delta_{i_t,1},
$
where $i_1$ is the initial position and $i_t$ for
$t>1$ denotes a designated position in layer $t$.
Every derivative of order below $H$ leaves at least
one zero deviation at the reference policy.
Nevertheless, after optimizing the downstream decisions,
the two models favor opposite initial actions.
The probe avoids observing this entire interaction
by exposing its individual influence links
(Appendix~\ref{app:chain}).
Moving to nearby policies need not solve the problem:
the derivative gap at order $k<H$ is bounded by
$2R^{H-k}$ throughout $\mathcal N_R(\xzero)$ for
$0<R<1$ (Theorem~\ref{thm:local_attenuation}). Thus
an interaction can become nonzero but remain exponentially
hard to measure. In particular, observation errors of size $R^{H-k}$
permit identical responses from both models throughout
the query neighborhood. Thus, adaptive query selection
cannot remove the ambiguity at this precision.
For sampled scalar returns, the Bernoulli construction
makes the information per episode of order at most
$R^{2H}$, explaining the exponential sample requirement.
For the same pair and $0<R\le1/4$, adaptive scalar-return
queries require
$\Omega(R^{-2H})$ episodes for worst-case expected regret
below $1/(8e)$. Full reference trajectories instead
suffice with $O(H^{10}\epsilon^{-2}\log(H/\alpha))$
episodes for regret at most $\epsilon$ with probability
$1-\alpha$, where $0<\epsilon<1/(8e)$ and $0<\alpha<1$
(Theorem~\ref{thm:local_sample},
Corollary~\ref{cor:sample_separation}). This is a
separation between observation channels, not algorithms
with identical input.

\subsection{Generic Sufficiency and Uniform Instability}
\label{sec:generic}

The worst-case separation raises a natural question:
does high-order information remain necessary at
typical reference policies?
For a fixed MDP, each coordinate derivative is a
polynomial in the policy probabilities. Unless it is
identically zero, its zero set has measure zero.
Hence, at almost every interior reference, every
position on which the objective depends has at least
one nonzero gradient component. Its incoming normalized
influence can then be recovered from
$W_{ia,j}=B_{ia,jb}/g_{jb}$ using a nonzero $g_{jb}$.
The remaining positions are irrelevant to the objective,
and no nonzero influence chain can connect them to
a reward-visible position.
Consequently, second-order task information is
generically sufficient (Theorem~\ref{thm:generic}).
The worst-case order $H$ arises at exceptional
references, whereas generic sufficiency concerns
exact identification outside a measure-zero set.
Although an arbitrarily small nonzero gradient can
identify an influence exactly, the division
$B_{ia,jb}/g_{jb}$ amplifies observation errors when
$g_{jb}$ approaches zero.
Thus almost-everywhere identifiability does not imply
uniformly reliable decision recovery.
The relevant question is therefore not only whether
an observation anchor is nonzero, but whether it
remains sufficiently informative when observations
are imperfect.
In the horizon-three
pair of Theorem~\ref{thm:unstable}, the return and gradient
agree and coverage is fixed, yet Hessian error $\eta$
permits a common observation with minimax regret at least
$(1-5\eta)/8$ for $0<\eta<1/5$. This does not vanish
as $\eta\to0$. The barrier is therefore intrinsic to
noisy task observations, not merely numerical inversion.

\subsection{Stable Reconstruction and Finite Samples}

We now quantify the task regret from errors in the
recovered representation.

\begin{theorem}[Stable decision reconstruction]\label{thm:stable}
Let $\epsilon_A=\norm{\widehat A-A}_\infty$ and $\epsilon_K=\norm{\widehat K-K}_\infty$, using the maximum absolute entry for vectors and maximum absolute row sum for matrices. Assume $\widehat K_{ia,j}=0$ whenever $t_j\le t_i$, task rewards lie in $[0,1]$, and $2C_H\epsilon_K\le1/2$, where $C_H=1+4H$. Algorithm~\ref{alg:dr}, applied to $(\widehat A,\widehat K)$ with all actions available, returns $\widehat x$ satisfying
\begin{equation}
 J^*-J(\widehat x)
 \le4HC_H(\epsilon_A+2H\epsilon_K).
 \label{eq:stable}
\end{equation}
\end{theorem}

The key distinction is that DR uses influence through
multiplication by downstream gains, rather than
recovering it by division by weak task contrasts.
Consequently, the regret bound depends on errors
in the recovered representation without any inverse
task-contrast factor.
Probe recovery still requires sufficient reference
coverage, but its conditioning does not deteriorate
merely because the task contrasts vanish
(Corollary~\ref{cor:probe_stable}).
Independent full
reference trajectories give consistent estimates with
sufficient state--action coverage (Corollary~\ref{cor:sample});
there is no guarantee for unobserved actions.

\paragraph{Neural reconstruction.}
\label{sec:neural_theory}

For a policy $\widehat x$ greedy with respect to the
estimated contrasts $\widehat h$, set $\widehat z=
\Delta_{\widehat x}\widehat h$. Define the residual
$e_{\mathrm{DR}}=\norm{\widehat h-A-K\widehat z}_\infty$.
Theorem~\ref{thm:neural_stable} gives
\begin{equation}
 J^*-J(\widehat x)\le 2HC_H e_{\mathrm{DR}}.
\end{equation}
Unlike entrywise influence recovery, this result
requires accuracy only in the quantities that enter
the reconstructed action contrasts. In particular,
errors in individual influence entries need not affect
the decision if their contraction with downstream gains
is accurate. This explains why a compact neural
representation can be sufficient for planning,
although average training loss alone does not ensure
uniform residual control.

%% file: 05experiments.tex
\section{Experiments}
\label{sec:exp}

Our experiments address two questions arising from
the theory. First, does the observation channel determine
whether hidden decision influence can be reliably
recovered? Second, once this influence is available,
does incorporating it into policy reconstruction
improve decisions beyond the reference critic?
Evaluation uses the original rewards; native reward scales
and neural observations need not satisfy the tabular
assumptions (Appendix~\ref{app:exp}).

\subsection{Information Limits of Local Task Rewards}
\label{sec:exp_controlled}

\begin{figure}[!htbp]
\centering
\includegraphics[width=.328\linewidth]
{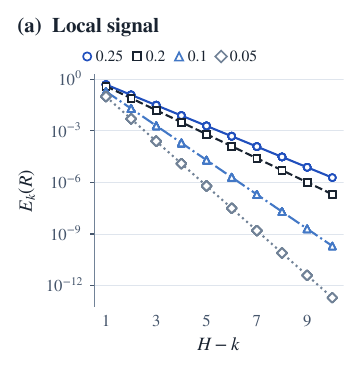}\hfill
\includegraphics[width=.324\linewidth]
{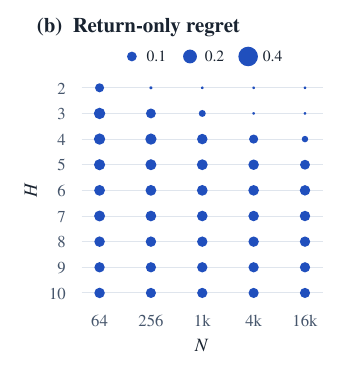}\hfill
\includegraphics[width=.330\linewidth]
{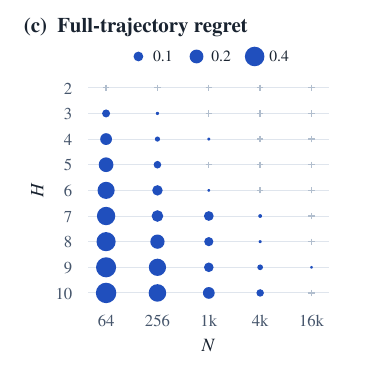}
\caption{Information available in the chain pair.
(a) Derivative differences and the bound $2R^{H-k}$.
(b) Worst-case regret of the return-only likelihood-ratio
test at $R=1/4$.
(c) Larger mean regret across the two models for occupancy DR.
Circle area encodes regret; crosses denote zero.
Here 1k denotes 1,024 episodes.}
\label{fig:controlled_mechanisms}
\end{figure}

The chain pairs of Theorem~\ref{thm:separation} isolate
observability from optimization. For $H=2,\ldots,10$,
task jets first differ at order $H$, while the probe
Hessian and task gradient recover an optimum at every
horizon. At $H=10$ and $R=1/4$, 16,384 scalar returns
at the boundary query yield worst-case regret $0.1080$;
occupancy DR with the same number of complete reference
episodes attains zero mean regret on both models
(Figure~\ref{fig:controlled_mechanisms}). This gap
reflects information per episode, not an equal-input
algorithm comparison.

To test instability independently of coverage, we
decrease the weak task contrast $\eta$ while keeping
reference visitation fixed.
All three estimators for the instability pair
(Theorem~\ref{thm:unstable}) use identical trajectories
and the same planner, differing only in how they
recover decision influence.
At $\eta=10^{-3}$, occupancy and probe-Hessian DR
attain zero mean regret from 256 and 1,024 episodes,
respectively, whereas task-Hessian DR still incurs mean
regret $0.086$ at 16,384 episodes.
The result isolates the effect of observation
and estimation, rather than the planning rule
(Appendix~\ref{app:controlled}).

\subsection{Decision Reconstruction and Policy Optimality}
\label{sec:exp_benchmark}

\begin{figure}[!htbp]
\centering
\includegraphics[width=\linewidth]{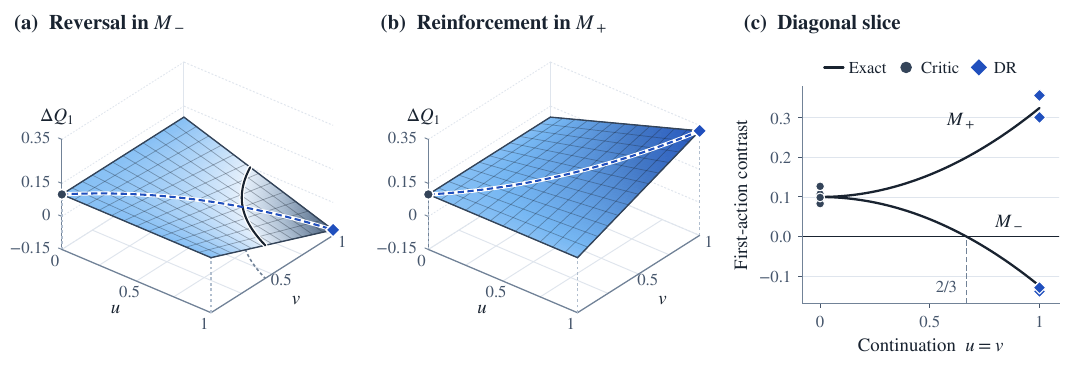}
\caption{Decision reversal under improved continuation.
(a,b) Exact root-contrast surfaces in $M_-$ and $M_+$;
the dark contour marks indifference in $M_-$.
(c) Exact contrasts along $u=v$; circles denote fitted
reference-critic contrasts at $u=v=0$, and diamonds denote
Neural DR scores at $u=v=1$. The switch at $u=v=2/3$
occurs only in $M_-$. Markers from different seeds may overlap.}
\label{fig:weak_reversal}
\end{figure}

The instability pair with $\eta=0.1$ illustrates why
better continuation decisions can reverse an earlier
action preference. Let $x(u,v)$ retain the reference root
distribution and assign action~1 probabilities $(1+u)/2$
and $(1+v)/2$ in both states of layers two and three,
respectively, with $u,v\in[0,1]$.
For root position~1 in $M_\sigma$, $\sigma\in\{+,-\}$,
write $Q_{M_\sigma}^{x(u,v)}$ for its action-value function.
\begin{equation}
 \Delta Q_1^\sigma(u,v):=Q_{M_\sigma}^{x(u,v)}(1,1)
 -Q_{M_\sigma}^{x(u,v)}(1,0)=0.1\pm0.225uv.
 \label{eq:weak_reversal_contrast}
\end{equation}
Thus the reference critic favors action~1 in both models,
but improving the continuation reverses this preference in
$M_-$ when $uv>4/9$ (Figure~\ref{fig:weak_reversal}).
Both learned policies choose action~1 downstream in all
six runs. Neural DR corrects the mean root contrast in
$M_-$ from $+0.103$ to $-0.132$ (exact: $-0.125$),
switches the root action in all three seeds, and improves
return from $0.975$ to $1.100$. In $M_+$ it preserves
the optimal return $1.200$. Thus the correction changes
the decision when required, not simply the score.

The reversal example establishes that an influence
correction can recover the correct decision even when
the reference critic favors the opposite action.
We next examine whether this mechanism remains
effective when many such interactions must be learned
and combined. For example, in the inspection tasks,
a lower immediate payment can increase the probability
of profitable downstream dispatch decisions.
Evaluating the initial contract therefore requires
accounting for subsequent policy improvement.
We evaluate 17 offline task configurations using
uniform-reference datasets: nine synthetic tasks
with 16,384 episodes per seed and six UCI-based
simulations plus two International Probabilistic Planning Competition (IPPC) variants with 4,096 episodes
per seed. We use six seeds for three automatic
connection tasks and three elsewhere. Baselines are
behavior cloning (BC) \citep{ross2011reduction},
Neural Greedy, fitted Q iteration (FQI)
\citep{ernst2005tree}, conservative Q-learning (CQL)
\citep{kumar2020conservative}, and implicit Q-learning
(IQL) \citep{kostrikov2021offline}.
All neural methods receive 49,152 optimizer updates;
DR splits them equally between the critic and the
influence model. This controls update counts, not
wall-clock costs.

\input{table/appendix/endpoints}

Neural Greedy uses only the reference critic and
therefore provides a direct test of whether downstream
influence correction adds useful decision information
beyond reference action-value estimation. Adding
influence correction to identical critics at 24,576
updates improves 58 of 60 paired runs and ties in two
(Table~\ref{tab:endpoints}), isolating the effect of the
correction. 
This improvement is not automatic: at 128 critic
updates, the correction reduces return in nine paired
runs (Figure~\ref{fig:matched_critics}).
The matched-critic comparison therefore isolates the
effect of reconstruction, while also revealing its
dependence on the quality of the learned representation.
At 49,152 updates, DR attains $J^*$ in every
seed on all 13 exactly evaluated tasks, versus ten for
at least one neural baseline. By 3,072 updates, DR
sustains all-seed optimality on 11 tasks, versus six
for the best qualifying baseline per task
(Table~\ref{tab:benchmark}, Figure~\ref{fig:optimality_speed}).
On held-out Satellite and
Retail records \citep{uciSat,uciRetail}, DR exceeds IQL
by $1.795\pm0.118$ and $1.933\pm0.030$ (paired means
$\pm$ one standard error). These comparisons support
continuation correction, not uniform superiority over
other offline RL methods (Appendix~\ref{app:allocation}).
\FloatBarrier

%% file: table/appendix/endpoints.tex
\begin{table}[!htbp]
\centering
\caption{Return at 49,152 total updates. Bold denotes
the highest mean (ties within $10^{-10}$). Same-critic
gain is DR minus Greedy at 24,576 critic updates
(paired mean $\pm$ standard error). Task versions are
in Appendix~\ref{app:allocation} and
Table~\ref{tab:benchmark}.}
\label{tab:endpoints}
\small
\setlength{\tabcolsep}{5.5pt}
\renewcommand{\arraystretch}{1.0}
\begin{tabular}{@{}lrrrrrrr@{}}
\toprule
Task & BC & Greedy & FQI & CQL & IQL & DR & Same-critic gain \\
\midrule
Calibration & 1.047 & 2.117 & \textbf{3.362} & \textbf{3.362} & 2.108 & \textbf{3.362} & $+1.245{\scriptstyle\,\pm\,}0.000$ \\
Relay & 3.394 & 4.600 & \textbf{6.420} & \textbf{6.420} & 4.622 & \textbf{6.420} & $+1.923{\scriptstyle\,\pm\,}0.036$ \\
Reserve & 0.830 & 1.177 & \textbf{1.747} & \textbf{1.747} & 1.151 & \textbf{1.747} & $+0.520{\scriptstyle\,\pm\,}0.051$ \\
\midrule
Express & 2.055 & 2.677 & \textbf{3.529} & \textbf{3.529} & 2.789 & \textbf{3.529} & $+0.852{\scriptstyle\,\pm\,}0.000$ \\
Pipeline & 3.699 & 4.637 & \textbf{7.477} & \textbf{7.477} & 5.602 & \textbf{7.477} & $+2.840{\scriptstyle\,\pm\,}0.000$ \\
Arbitrage & 3.101 & 3.455 & \textbf{5.077} & \textbf{5.077} & 4.367 & \textbf{5.077} & $+1.622{\scriptstyle\,\pm\,}0.000$ \\
\midrule
Yield & 3.735 & 4.464 & 4.464 & 4.464 & 4.631 & \textbf{6.770} & $+2.306{\scriptstyle\,\pm\,}0.000$ \\
Fulfillment & 3.642 & 4.424 & 4.424 & 4.424 & 4.609 & \textbf{6.862} & $+2.438{\scriptstyle\,\pm\,}0.000$ \\
Spectrum & 3.124 & 4.053 & \textbf{6.589} & \textbf{6.589} & 4.331 & \textbf{6.589} & $+2.536{\scriptstyle\,\pm\,}0.000$ \\
\midrule
BikeSharing & 1.709 & 2.008 & \textbf{3.785} & \textbf{3.785} & 3.135 & \textbf{3.785} & $+1.777{\scriptstyle\,\pm\,}0.000$ \\
Appliances & 1.668 & 1.994 & 3.347 & \textbf{3.517} & 2.934 & \textbf{3.517} & $+1.523{\scriptstyle\,\pm\,}0.000$ \\
HAR & 1.826 & 3.495 & \textbf{3.865} & 3.851 & 3.316 & \textbf{3.865} & $+1.483{\scriptstyle\,\pm\,}0.214$ \\
DryBean & 1.752 & 2.012 & 3.765 & 3.867 & 3.197 & \textbf{3.868} & $+0.928{\scriptstyle\,\pm\,}0.536$ \\
\midrule
Satellite & 2.486 & 4.252 & 4.468 & 4.458 & 4.469 & \textbf{6.265} & $+1.996{\scriptstyle\,\pm\,}0.106$ \\
Retail & 3.744 & 4.494 & 4.460 & 4.464 & 5.013 & \textbf{6.946} & $+2.554{\scriptstyle\,\pm\,}0.058$ \\
\midrule
SysAdmin & 0.8915 & 1.1058 & \textbf{1.4641} & 1.4627 & 1.1983 & 1.4640 & $+0.243{\scriptstyle\,\pm\,}0.122$ \\
Game of Life & 8.276 & 9.081 & \textbf{10.372} & 10.195 & 9.560 & 10.122 & $+1.042{\scriptstyle\,\pm\,}0.175$ \\
\bottomrule
\end{tabular}
\end{table}

%% file: 06conclusion.tex
\section{Conclusion}
Local task rewards can conceal action-dependent changes
in future visitation even when local derivatives are exact.
We characterize when these influences are identifiable,
why task-only recovery can be unstable, and how a centered
observation probe removes task-dependent masking. Decision
Reconstruction converts the recovered information into
optimal decisions; its trajectory-based implementation
improves decisions without changing the task reward.

%% file: 07appendix.tex
\clearpage
\onecolumn
\appendix

\input{03background}

\section{Experimental Protocol and Reproducibility}
\label{app:exp}

\subsection{Controlled experiments}
\label{app:controlled}

\paragraph{Exact and local observations.}
We propagated the state probabilities of each chain as polynomials in the
policy deviations, using rational arithmetic. We independently computed the
coefficients from the ordered products in Eq.~\eqref{eq:factor}.
For $H=2,\ldots,10$, both calculations gave the same answer. Only one coefficient
separated the models, with a gap of 2 at order $H$.
The regret of the best policy shared by the two models was
$r_H=\tfrac14(1-1/H)^{H-2}$.

For the local queries in Figure~\ref{fig:controlled_mechanisms}a, we set
every deviation in Eq.~\eqref{eq:local_product} to $+R$, with
$R\in\{0.05,0.10,0.20,0.25\}$. For $k\in\{0,1,2\}$ with $k<H$, the
largest absolute difference of order $k$ was $2R^{H-k}$.
We checked the analytic derivatives of the state recursion against automatic
differentiation at the boundary and at additional feasible policies. The largest
absolute discrepancy was below $1.12\times10^{-16}$.

\paragraph{Scalar returns and full trajectories.}
We used the Bernoulli terminal reward in Appendix~\ref{app:local_construction}
and budgets $N\in\{64,256,1024,4096,16384\}$. At the fixed query $R=1/4$,
the number of successes has distribution $\mathrm{Binomial}(N,J_\sigma)$
under $M_\sigma$. We summed the two binomial tails for the equal-prior
likelihood-ratio test. Choosing the other model's optimal initial action
costs $2r_H$, so the test's worst-case regret is $2r_H$ times the larger
conditional error probability. For the trajectory comparison, we drew
ten reference datasets per model, seed and budget, with seeds 0--2.
We evaluated the learned policies by dynamic programming (DP) and took
the larger of the two model-specific mean regrets. At 16,384 episodes
this was zero at eight horizons and $0.0073$ at $H=9$.

\input{analysis/channel_limits}

\paragraph{Sensitivity to noise at fixed coverage.}
In the three-layer pair we perturbed each time-ordered Hessian entry
independently by uniform noise on $[-\sigma,\sigma]$ for
$\sigma\in\{10^{-6},10^{-4},10^{-2}\}$, holding the gradients fixed.
For the task we divided by the downstream gradient to recover $W$,
then used $K_{ia,j}=W_{ia,j}d_j/d_i$ solely to measure error.
For the probe we divided directly
by $d_i$. At each setting we averaged the maximum absolute row-sum
error $\epsilon_K$ over 100 draws for each of two models and three seeds.
At $\sigma=0.01$, decreasing $\eta$ from $0.1$ to $0.001$ increased the
task error from $0.177$ to $16.711$. The probe error changed from $0.026$
to $0.027$.

\input{analysis/noise_stability}

We separately sampled 40 datasets per model and seed at each $(\eta,N)$,
with $\eta\in\{0.001,0.01,0.1\}$ and the five budgets above. We measured
regret under the generating model with its own task reward. Occupancy DR
incurred zero regret in all 2,160 trials with $N\ge 1024$.

\input{analysis/finite_samples}

\begin{figure}[!htbp]
\centering
\includegraphics[width=.465\linewidth]
{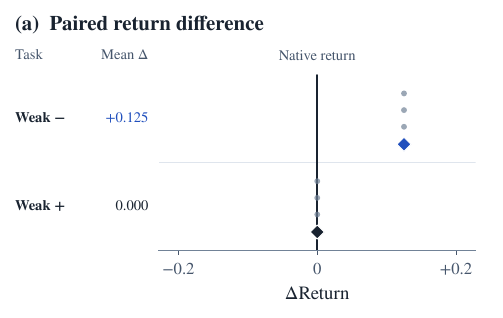}\hfill
\includegraphics[width=.465\linewidth]
{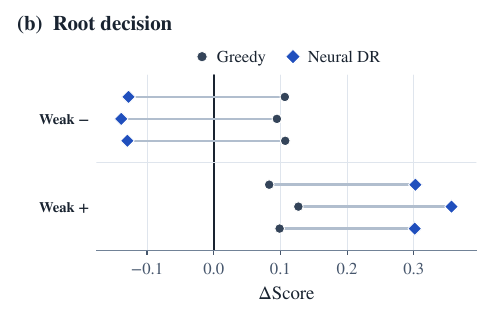}
\caption{Weak-signal pair. (a) Return gain over Neural
Greedy. (b) Fitted and corrected root contrasts
(action~1 minus action~0) for each seed.
Only the contrasts in $M_-$ change sign.}
\label{fig:neural_dr_ablation}
\end{figure}

For Figure~\ref{fig:neural_dr_ablation}, each seed supplied 16,384
uniform-reference episodes per model at $\eta=0.1$. The network observed
normalized time and a one-hot state indicator. We trained the common
critic for 20,000 updates and the influence model for another 20,000.

\paragraph{Additional numerical checks.}
For random layered MDPs we crossed horizons $\{4,6,8\}$, layer widths
$\{2,4,8\}$ and action counts $\{2,3,5\}$, with 100 draws per cell and
seed. We used a uniform initial distribution, symmetric Dirichlet
transition and reference rows with concentrations 1 and 2, respectively,
and uniform rewards on $[0,1]$. We also repeated the test after making
rewards independent of the action at half the terminal states. Across
8,100 draws of the dynamics and ten test policies per draw,
the largest error in the return reconstructed from the task derivatives
was below $3.6\times10^{-15}$. On the four-state example in
Appendix~\ref{app:cyclic}, the two probes recovered $K$ to within
$10^{-16}$ in maximum absolute entry.

\input{analysis/reward_reuse}

\subsection{Estimators and policy extraction}
\label{app:baselines}

\paragraph{Tabular decisions.}
We estimated $\widehat Q^0(i,a)$ by averaging the observed returns
from $(i,a)$ onward. Reference greedy maximizes this estimate.
The tabular methods restrict improvement to observed actions and
revert to $x_i^0$ at unseen positions or when action~0 is missing.
For scores tied to within $10^{-12}$, we choose the action with the
largest reference probability, then the smallest index.

\paragraph{Computing the occupancy correction.}
For each trajectory $q$ maintain a scalar
$S_t^q=\sum_{u>t}\widehat z_{i_u^q}$, initially $S_H^q=0$.
Let $\overline S_t(i,a)$ be its mean over trajectories with
$(i_t^q,a_t^q)=(i,a)$. By interchanging the two finite sums in
Eq.~\eqref{eq:estimators}, we obtain
$
  \sum_{j:t_j>t}\widehat K_{ia,j}\widehat z_j
  =\overline S_t(i,a)-\overline S_t(i,0).
$
After choosing the actions at time $t$, update
$S_{t-1}^q=S_t^q+\widehat z_{i_t^q}$ for each trajectory.
Grouping the observations once per layer and scanning the action
scores once per position costs $O(NH+nm)$ operations with
constant expected time per group lookup.

\paragraph{Task and probe Hessians.}
For $a>0$, write the score of trajectory $q$ as
$
  s_{ia}^q=\mathbf 1\{i_{t_i}^q=i\}
  \left(\frac{\mathbf 1\{a_{t_i}^q=a\}}{x^0_{ia}}
       -\frac{\mathbf 1\{a_{t_i}^q=0\}}{x^0_{i0}}\right).
$
For $t_i<t_j$, we estimated the Hessian entry by
$\widehat B_{ia,jb}=N^{-1}\sum_q s_{ia}^q s_{jb}^q Y_{t_j}^q$,
where $Y_{t_j}^q$ sums rewards from $t_j$ onward.
With $v_b=\widehat d_i\widehat A_{jb}$, task-Hessian DR estimates
$K_{ia,j}$ by $\sum_{b>0}v_b\widehat B_{ia,jb}/(\sum_{b>0}v_b^2+1/N)$.
Probe-Hessian DR uses the reward in Eq.~\eqref{eq:probe} to compute
$Y_{t_j}^q$, averages $\widehat B^{\probe}_{ia,jb}$ over $b>0$,
and divides by $\widehat d_i$. We clip both estimates to $[-1,1]$
and use the original task contrasts for the backward pass.

\paragraph{Other tabular estimators.}
Empirical model-based DP follows standard Bellman
planning \citep{puterman2014markov,sutton1998reinforcement} and averages
the immediate reward plus the next estimated value
within each state--action group. The pessimistic
variant, motivated by pessimistic offline RL
\citep{jin2021pessimism}, subtracts $0.1/\sqrt{N_{ia}}$ at each backup for count $N_{ia}>0$.
Tabular CQL \citep{kumar2020conservative} adds $0.1$ times the difference between the log-sum-exp of
the observed action values and their empirical mean to the count-weighted
half squared Bellman error.

\paragraph{Neural architecture and training.}
Each network has two fully connected layers of 256 ReLU units followed
by a linear output. We used AdamW with learning rate $3\times10^{-4}$,
weight decay $10^{-5}$ and batch size 512. We fitted the reference
critic to observed returns using Eq.~\eqref{eq:neural_task_loss}.
The independent influence model used
Eq.~\eqref{eq:neural_influence_loss}
with $p_{\mathrm{emb}}=64$ coordinates.
For $t_i<t_j$, we parameterized the normalized
conditional occupancy as
$
 \widehat\Gamma_{ia,j}
 =
 1+\sum_{r=1}^{p_{\mathrm{emb}}-1}
 f_r(i,a)\widetilde\varphi_r(j)
 \exp\{-\lambda_r(t_j-t_i-1)\}.
$
Here $f$ and $\varphi$ are learned signed features.
We centered each target feature under the empirical
marginal of its layer and divided by
$\sqrt{\operatorname{Var}(\varphi_r)+10^{-4}}$
to obtain $\widetilde\varphi_r$.
The learned rates start evenly spaced from $1/H$
to $2.5$ and use a softplus transformation capped
at $300/H$.

This parameterization is a structured realization of
Eq.~\eqref{eq:neural_ratio}, since the exponential
factor separates into source- and target-dependent
terms:
$
 u_{\theta,r}(i,a)
 =
 f_r(i,a)\exp(\lambda_r t_i),
$
$
 v_{\nu,r}(j)
 =
 \widetilde\varphi_r(j)
 \exp\{-\lambda_r(t_j-1)\},
$
for $r=1,\ldots,p_{\mathrm{emb}}-1$, with
$u_{\theta,0}(i,a)=v_{\nu,0}(j)=1$.
The shared decay rates are learned jointly with
the influence embeddings.
The constant coordinate cancels in the action
difference defining $\widehat K$.

For each pass through the ordered time pairs we shuffled a list containing
$\ell-1$ copies of each future time $\ell=2,\ldots,H$. At a given $\ell$
we stratified the batch over earlier times and episodes sorted by
state--action group. The positive pairs came from the same episode.
We integrated the squared term over the full empirical target marginal.
After training, we froze the networks and normalization statistics,
computed Eq.~\eqref{eq:neural_context_update} backward, and scored all actions.

\paragraph{Neural baselines.}
BC fits a categorical policy by cross-entropy, following standard supervised imitation learning \citep{ross2011reduction}. Neural Greedy maximizes
the fitted reference critic. FQI~\citep{ernst2005tree} uses a maximum
over next actions in its Bellman target. Neural CQL~\citep{kumar2020conservative}
uses the same target and adds the conservative penalty with weight $0.1$.
IQL~\citep{kostrikov2021offline} learns a value function
by expectile regression at $0.7$.
For our finite-action experiments, we use
reference-weighted policy extraction,
$
 \pi_{\rm IQL}(a\mid i)
 \propto
 x^0_{ia}\exp\{Q(i,a)/0.3\}.
$

\subsection{From estimation error to decision quality}
\label{app:small}

We varied the number of offline trajectories on six original tasks.
Calibration and Pipeline have horizons 6 and 10. The agent can produce
with a standard tool, spend a step calibrating a precision tool, or use
the precision tool. Express and Relay have horizons 5 and 9. The agent
selects a trunk and then matches frequencies to demand, with a second
trunk decision on Relay. Reserve and Arbitrage have horizons 6 and 10.
Their two actions determine whether to store or sell energy subject to a
two-unit capacity. The reference policy is uniform over three actions
in production and routing and two in storage. For each seed we took
five nested prefixes of one dataset, shared them across methods and
evaluated each policy by DP.

\begin{figure}[!htbp]
\centering
\includegraphics[width=.493\linewidth]{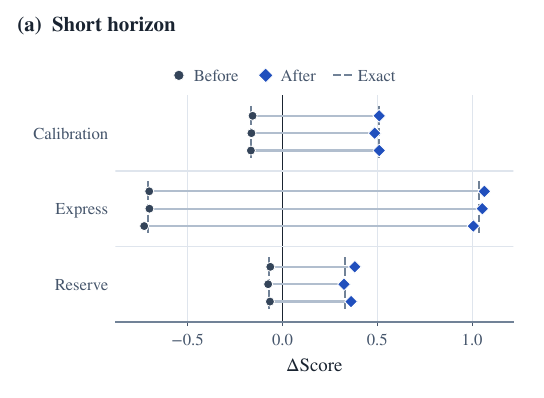}\hfill
\includegraphics[width=.493\linewidth]{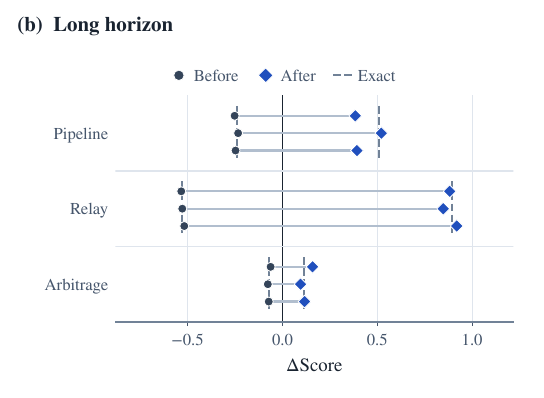}
\caption{First-decision scores at 16,384 trajectories. Each difference subtracts the score of the population reference-greedy action from that of the optimal action. A link connects the two estimates before and after the occupancy correction. Dashed marks give the exact contrasts under reference and optimal continuation. Seeds 0--2 appear from top to bottom within a task.}
\label{fig:tabfirst}
\end{figure}

\paragraph{Changing the first decision.}
At the largest budget, reference greedy missed the optimal first action
in all 18 runs. Occupancy DR selected it in all 18
(Figure~\ref{fig:tabfirst}). The two storage problems required opposite
changes. On Reserve the policy kept the initial unit of energy instead
of selling it. On Arbitrage it stored the first solar input for later use.
Table~\ref{tab:tabular} measures the quality of the entire policy.
Occupancy DR attained optimal return in 13 of 18 runs at 1,024 trajectories
and all 18 at 16,384. Model-based DP and tabular CQL reached 18 at 4,096.

\input{table/appendix/tabular}

\input{analysis/temporal_credit}

\begin{figure}[!htbp]
\centering
\includegraphics[width=.493\linewidth]{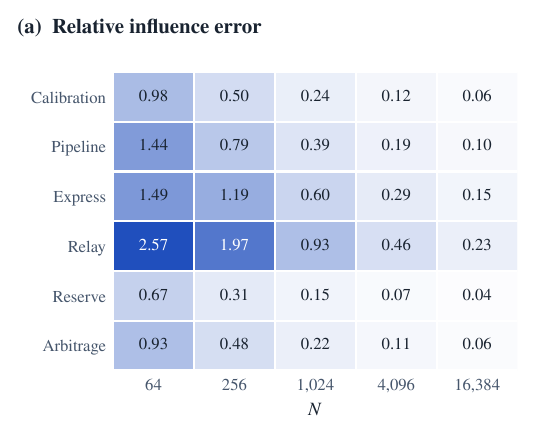}\hfill
\includegraphics[width=.493\linewidth]{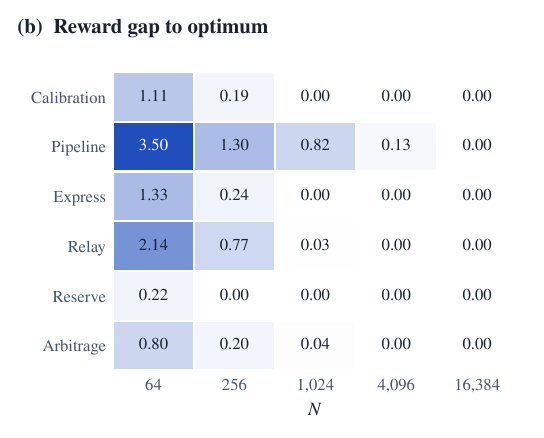}
\caption{Occupancy DR on the original six tasks. The left panel reports relative influence error and the right reports regret in task units. Each cell averages three seeds. Darker cells indicate larger errors, with a separate scale for each panel.}
\label{fig:taberror}
\end{figure}

\FloatBarrier
\paragraph{Influence Estimation Error and Decision Regret.}
We measured relative error as
$\|\widehat K-K\|_w/(\|K\|_w+10^{-12})$,
where the weighted norm of a generic matrix $Z$ is
defined as
$
 \|Z\|_w^2
 =
 \sum_{i,a>0}d_i x^0_{ia}
 \sum_j Z_{ia,j}^2.
$
On Relay at 4,096 trajectories this error averaged $0.457$, yet every
learned policy had zero regret (Figure~\ref{fig:taberror}).
Only the contraction with the downstream improvements enters the action
scores. Its error can leave the action ordering intact.

\input{analysis/influence_projection}

\begin{figure}[!htbp]
\centering
\includegraphics[width=.329\linewidth]{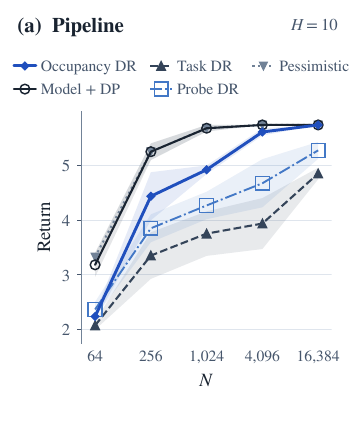}\hfill
\includegraphics[width=.329\linewidth]{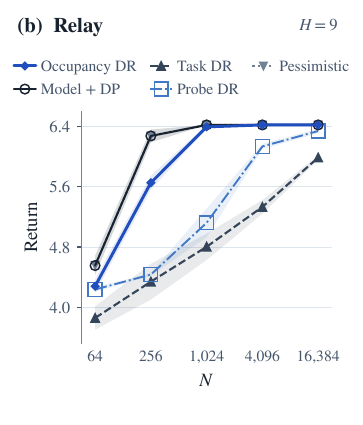}\hfill
\includegraphics[width=.329\linewidth]{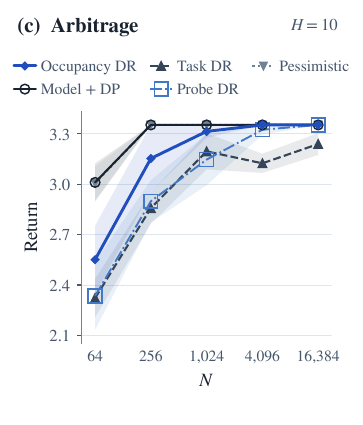}
\caption{Exact returns against the number of offline trajectories on the longer original tasks. The three DR estimators share the same task contrasts. Curves and bands give the mean and one standard error over three seeds.}
\label{fig:tabcurves}
\end{figure}

Figure~\ref{fig:tabcurves} compares the three ways of estimating influence.
On the original ten-step Pipeline task at 16,384 trajectories, replacing
the task Hessian with the probe Hessian raised mean return from $4.855$
to $5.280$. Using the observed future positions directly raised it to
the optimum of $5.745$.

\input{analysis/policy_reconstruction}

\FloatBarrier

\subsection{Offline tasks and training budgets}
\label{app:allocation}

\paragraph{Paired comparisons.}
Table~\ref{tab:endpoints} reports the final version tested for each task.
We used seeds 0--5 for the automatic connection variants and 0--2 for
the others. Within each task and seed, the methods received the same
training trajectories. We averaged returns across seeds and computed
paired standard errors as the sample standard deviation of the within-seed
differences divided by the square root of the number of seeds.

For the six neural policy columns we compared 49,152 optimizer updates
per method. For the last column we paired DR with Greedy evaluated
at 24,576 updates of the identical reference critic. The additional
24,576 updates trained only the influence model. The two ties in this
comparison were DryBean and SysAdmin, both at seed 1. On Satellite and
Retail, the baseline with the highest mean at the common budget was
IQL. The paired gains over IQL in Section~\ref{sec:exp_benchmark}
use its policy at that budget.

\input{analysis/matched_critics}

\paragraph{Exact evaluation and checkpoint times.}
\input{table/main/benchmark}
For the 13 tasks in Table~\ref{tab:benchmark} we computed the expected
return by summing over the state transitions or the service distribution.
We compared 24 checkpoints from 16 to 49,152 total updates.
At each checkpoint a method qualified if every seed was within
$10^{-10}$ of the optimal expected return. We recorded both the first
qualifying checkpoint and the earliest one followed exclusively by
qualifying checkpoints. We used the recorded grid without interpolation.
A fixed tabular policy has no training curve and enters only the return
comparison. For the other four tasks we used 256 paired evaluation
episodes per training seed.

\input{analysis/optimality_speed}

\paragraph{Original and automatic connection tasks.}
Calibration, Relay and Reserve retain the dynamics in
Appendix~\ref{app:small}. The automatic versions of Express, Pipeline
and Arbitrage use one, two and two independent six-step shifts, respectively.
For Express and Pipeline the three contracts pay $(0.40,0.20,0)$ up front
and connect with probabilities $(0.05,0.50,0.95)$. For Arbitrage the two
contracts pay $(0.30,0)$ and connect with probabilities $(0.05,0.95)$.
An automatic check compares the parity of two triples of wiring bits.
The agent sees the six bits and receives zero reward during the check.
A successful connection enables four decisions on frequency selection,
fixture matching or charging and discharging. After a failed check, the
system chooses physical actions uniformly regardless of the agent's commands.
We enumerated the transitions of all six tasks for DP evaluation.

\paragraph{Automatic inspection.}
Yield, Fulfillment and Spectrum each comprise two independent six-step
cycles. The four contracts pay $(0.56,0.33,0.15,0)$ immediately and
pass inspection with probabilities $(0.05,0.30,0.62,0.95)$.
The next observation contains the inspection record. Yield requires
at most nine mismatches between two 18-bit strings, Fulfillment requires
six distinct arrival slots, and Spectrum requires a common free band
for four stations among ten bands. The inspection action has no effect
and earns zero reward.

Each of the next four observations gives the pass indicator and the loads
at four destinations. One uniformly chosen destination has peak demand.
The peak and other loads are $(0.75,0.04)$ or $(1,0.32)$ with equal
probability. After a pass, selecting load $x$ earns $0.10+0.88x$ on Yield,
$0.06+0.94x$ on Fulfillment and $x^{1.25}$ on Spectrum. After a failure
the three payments are fixed at the values of $0.38+0.04x$, $0.36+0.08x$
and $0.32+0.06x$, respectively, at $x=0.35375$. We integrated each
policy over the 16 service states per step and the contract probabilities.

\begin{figure}[!htbp]
\centering
\includegraphics[width=.495\linewidth]{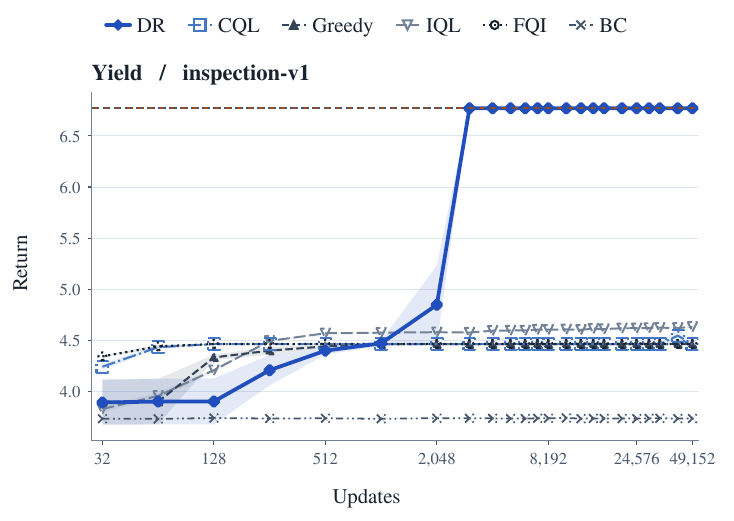}\hfill
\includegraphics[width=.495\linewidth]{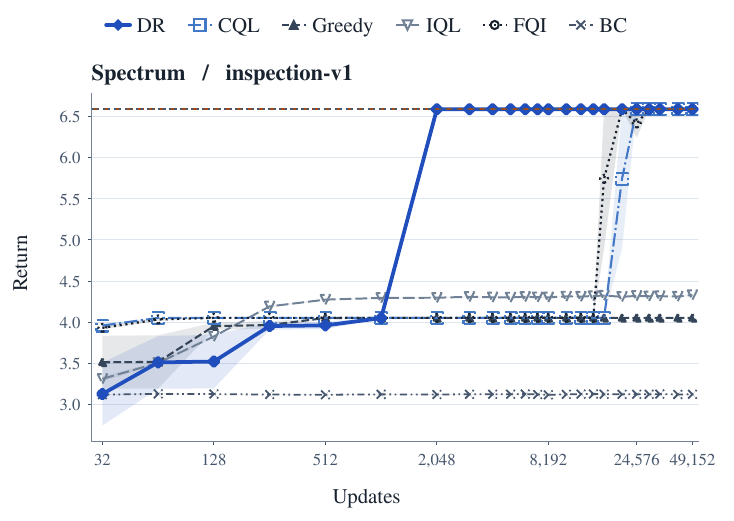}
\caption{Exact expected returns under automatic inspection. The dashed horizontal line marks the optimum
and the dotted line marks the strongest fixed
tabular baseline.
They coincide in both tasks. Shading gives one standard error over three seeds.}
\label{fig:inspection}
\end{figure}

On the inspection tasks, giving up an immediate payment increases the
chance of flexible service.
The trade-off favors flexible service when the policy can exploit peak demand.
On Yield, Neural DR attained the optimal return of $6.770$ at 3,072 updates,
while Greedy, FQI and CQL finished at $4.464$.
On Spectrum, Neural DR remained optimal from 2,048 updates onward.
The earliest neural baseline to do so was CQL at 24,576 updates
(Figure~\ref{fig:inspection}). Tabular CQL, empirical model-based planning
and occupancy DR also achieved the optimum on all three inspection tasks.
At 2,048 updates, Neural DR already made optimal service
decisions given its contracts on all three tasks. The remaining
mean regret on Yield was entirely due to contract choice
(Figure~\ref{fig:inspection_regret}).

\input{analysis/inspection_regret}

\begin{figure}[!htbp]
\centering
\includegraphics[width=.329\linewidth]{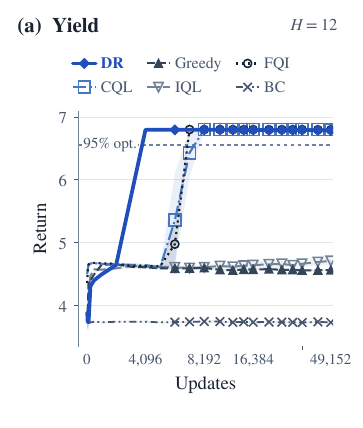}\hfill
\includegraphics[width=.329\linewidth]{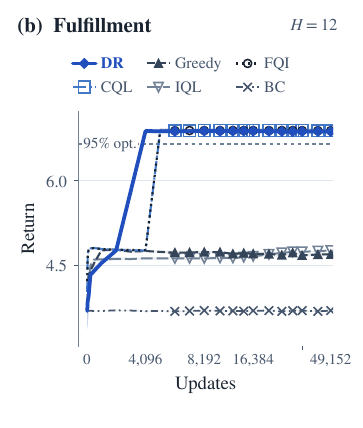}\hfill
\includegraphics[width=.329\linewidth]{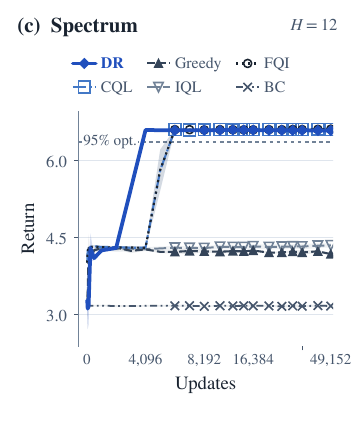}
\caption{Original 12-step service tasks with a priority order and variable demand. Returns average 256 evaluation episodes per seed. Bands give one standard error across three seeds. The axis changes from linear to logarithmic at 8,192 updates. Figure~\ref{fig:inspection} uses the automatic inspection variants.}
\label{fig:originalservice}
\end{figure}

\paragraph{Original service tasks.}
Figure~\ref{fig:originalservice} gives a separate comparison with the
original demand distribution. Correctly identifying a priority order at
inspection paid $0.06$. Peak loads were uniform over 16 levels in
$[0.75,1]$ and other loads independently uniform over 16 levels in
$[0.04,0.32]$. The failure payments above used the selected load.
With 16,384 reference trajectories per seed, Neural DR first reached and
sustained $95\%$ of the analytical optimum at 4,096 total updates in all
nine runs. FQI and CQL reached this threshold between 5,120 and 8,192
updates and had slightly higher mean returns at 49,152 updates.

\paragraph{Allocation from held-out observations.}
Table~\ref{tab:records} gives the splits for six simulations built from
UCI records. For $m$ actions, contract $a$ has $q_a=a/(m-1)$, immediate
payment $f_a=0.52(1-q_a)$ and pass probability $p_a=0.05+0.90q_a$.
The simulator draws four records from the active split with distinct
classes for a pass and one repeated class for a failure. Networks observe
record features at inspection and the pass indicator at service time.
Class labels and record indices stay internal to the simulator.

\input{table/appendix/records}

Satellite and Retail use two six-step cycles. Predicting the first
record's class at inspection earns $0.06$. For each of the next four
requests the simulator draws an independent record. A service action
of value $v$ earns $v$ on a pass and $0.34+0.08v$ on a failure. On
Satellite, $v$ indicates correct classification of a Landsat patch.
On Retail the policy chooses one of four invoice lines. Its value is
the line revenue above the minimum, divided by the larger of the
within-invoice range and $0.01$.

\begin{figure}[!htbp]
\centering
\includegraphics[width=.405\linewidth]{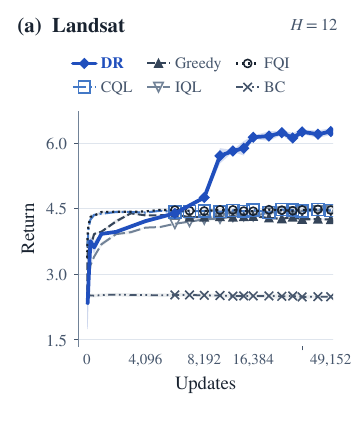}\hspace{.070\linewidth}
\includegraphics[width=.405\linewidth]{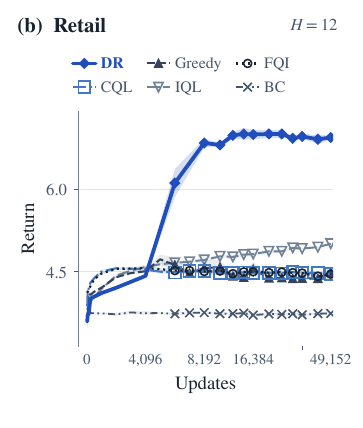}
\caption{Held-out returns on the 12-step allocation tasks. Landsat denotes Satellite. Shading gives one standard error across three seeds. The axis is linear through 8,192 total updates and logarithmic up to the common budget of 49,152.}
\label{fig:benchmark_regret}
\end{figure}

\paragraph{Allocation on held-out observations.}
On Satellite and Retail, the simulator draws
observation records from held-out UCI splits
\citep{uciSat,uciRetail}. We estimated each policy's return using 256 paired
episodes per seed. Neural DR achieved mean returns of $6.265$ and $6.946$,
respectively (Figure~\ref{fig:benchmark_regret}).
The gains over IQL, the strongest baseline on both tasks, were
$1.795\pm0.118$ and $1.933\pm0.030$ (paired mean $\pm$ one standard error).
All three seeds favored DR on each task.
A separate comparison with Greedy at identical critic weights
shows how the gain varies with the number of additional
inspection passes (Figure~\ref{fig:heldout_passes}).

\FloatBarrier

\input{analysis/heldout_passes}

\paragraph{Single-lot dispatch.}
BikeSharing, Appliances, HAR and DryBean use a three-step version with
one contract, a passive inspection and one dispatch covering four
identical units. Each candidate in a queue has two measurements. We
used rentals in the two halves of a four-hour window for BikeSharing,
negated energy use in the two halves of a 40-minute window for Appliances,
sensor columns 4 and 5 for HAR, and area and perimeter for DryBean.
We mapped each measurement to its midrank in the training distribution.
Within each split we formed each candidate column by an independent
permutation of the records, with random seeds $(2026,0)$ for training
and $(2026,1)$ for evaluation.

\begin{figure}[!htbp]
\centering
\includegraphics[width=.494\linewidth]{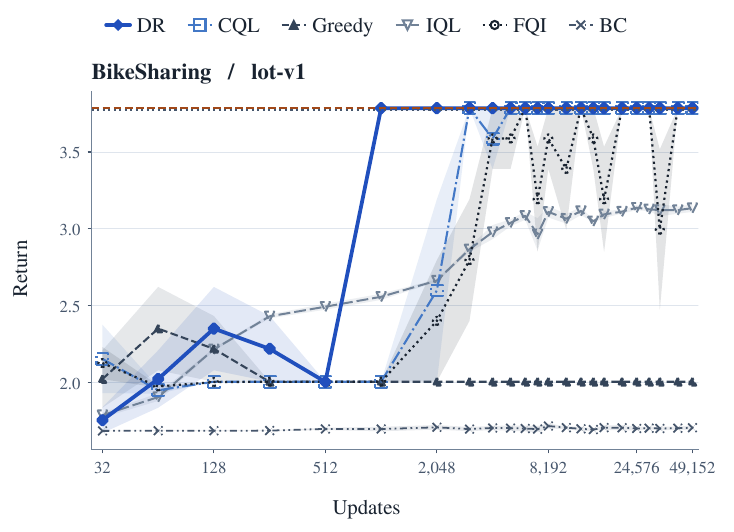}\hfill
\includegraphics[width=.494\linewidth]{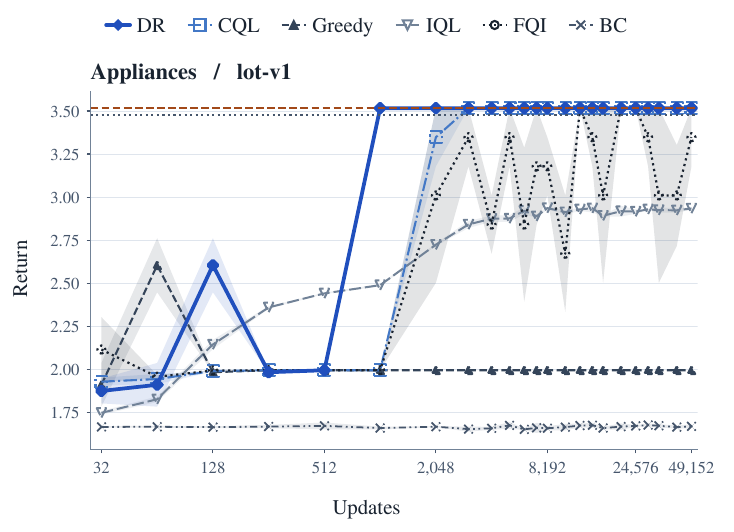}
\caption{Expected returns on held-out queues. Shading gives one standard error over three seeds. The dashed line indicates the exact optimum and the dotted line the strongest fixed baseline. DR reached the optimum in all seeds at 1,024 total updates on both tasks.}
\label{fig:lot}
\end{figure}

The policy sees two flags per candidate, each indicating a measurement
strictly above its queue median. After a pass, choosing a candidate with
both flags earns 4, and any other choice earns zero. A failure pays
$1.36$ for any action. If $b$ is the fraction of held-out queues with an
eligible candidate, the optimal expected return is
$\max_a\{f_a+4[p_a b+0.34(1-p_a)]\}$. The reference continuation favors
the largest immediate payment on all four tasks. Optimal dispatch favors
the highest pass probability. Figure~\ref{fig:lot} shows the resulting
difference on BikeSharing and Appliances. DryBean illustrates why we
also report sustained performance. DR first reached the optimum in
all seeds at 2,048 updates, then lost it and regained it at 49,152.

\FloatBarrier
\paragraph{Maintenance and grid control.}
SysAdmin uses the 30 servers and stochastic faults of IPPC 2011
SysAdmin instance 5 \citep{sanner2010,ippc2011}. The policy books one visit, waits for an automatic
parts check, then selects a rack for repair or skips dispatch. The
three-step return combines uptime and service revenue less procurement
and dispatch costs. Game of Life uses the noisy $5\times5$ board of
IPPC 2011 instance 7 \citep{ippc2011}. The agent prepays for up to five interventions,
then visits one row per step. The return sums surviving cells in each
row after its visit and subtracts the prepaid cost.

\begin{figure}[!htbp]
\centering
\includegraphics[width=.91\linewidth]{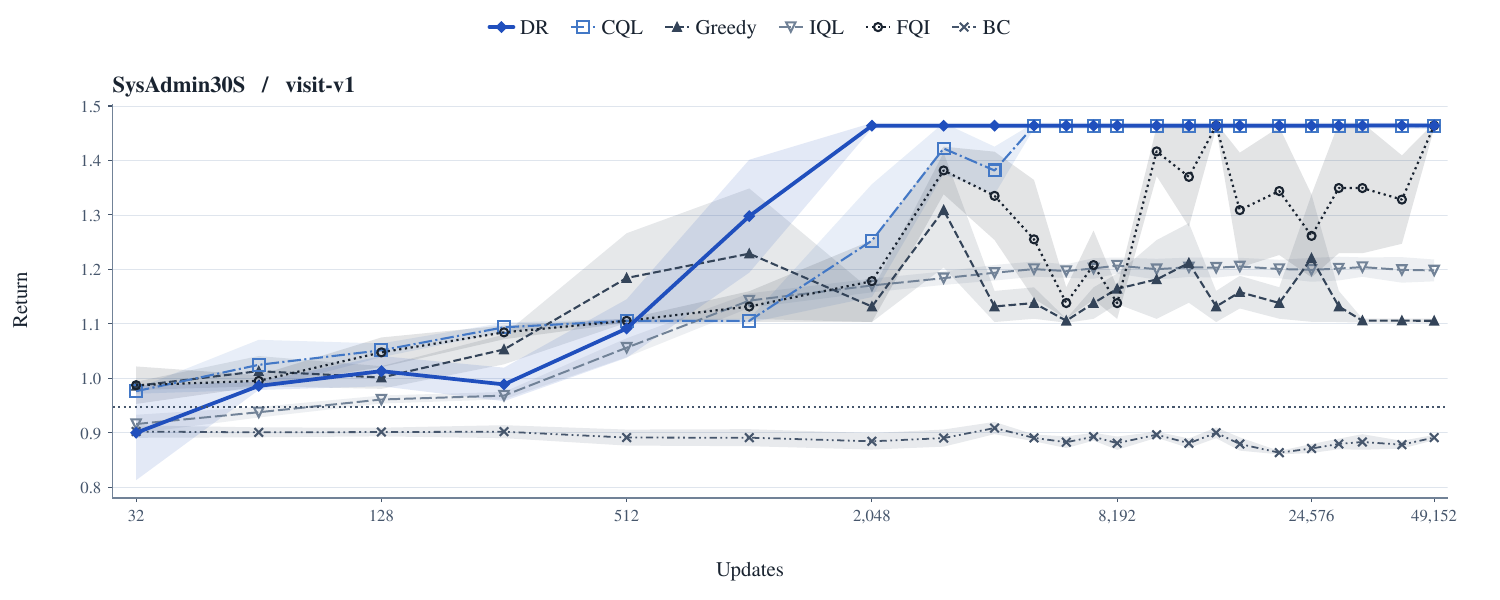}
\caption{Single-visit SysAdmin. Curves show the mean return over three seeds with one standard error. The dotted line marks the best fixed baseline. Each policy was evaluated on 256 paired episodes per seed.}
\label{fig:visit}
\end{figure}

FQI had the highest final mean on both tasks. On SysAdmin, Neural DR
improved on the same fitted critic by $0.243$ on average and finished
$0.00016$ below FQI (Figure~\ref{fig:visit}). On Game of Life, the
correction added $1.042$ on average. At equal total updates DR scored
$10.122$ and FQI scored $10.372$.

\FloatBarrier

\section{Additional Theoretical Results}
\label{app:additional_theory}

This section complements the main results with
additional properties of decision observability,
reward-independent information recovery, and
decision reconstruction.

\subsection{Observability Hierarchy and Information Equivalence}

\begin{definition}[Observability order]
For each position $i$, define
\begin{equation}
 \ell_i=\min\{l\ge1:C_{i_1a_1,\ldots,i_la_l}\ne0,
 i_1=i,\ t_{i_1}<\cdots<t_{i_l}\},
 \label{eq:ell}
\end{equation}
where the minimum ranges over admissible positions
and nonbaseline actions and is infinite if empty.
\end{definition}

\begin{proposition}[Graph characterization of observability]
\label{prop:graph}
Construct the directed graph with edge $i\to j$ if
$W_{ia,j}\ne0$ for some $a>0$. Let
$\mathcal O=\{j:\exists b>0,\ g_{jb}\ne0\}$.
Then
\begin{equation}
 \ell_i=1+\operatorname{dist}(i,\mathcal O),
 \label{eq:graph_order}
\end{equation}
where distance counts the shortest directed path
and is infinite if no path exists.
\end{proposition}

\begin{theorem}[Exact information equivalence]
\label{thm:equiv}
For $1\le k\le H$, two admissible MDPs $M,\widetilde M$
sharing the reference policy have identical order-$k$
task jets if and only if their reference returns and
gradients agree and
\begin{equation}
 W^M_{ia,j}=W^{\widetilde M}_{ia,j}
 \quad(t_i<t_j,\ a>0,\ \ell_j^M\le k-1).
 \label{eq:equiv}
\end{equation}
Here superscripts specify the model in which the
quantities are evaluated.
\end{theorem}

Thus an incoming influence is exposed by a nonzero
downstream derivative of sufficient order. The order
$\ell_i$ measures positional visibility, not necessarily
the information required to determine an optimal action.
Unexposed entries can still be constrained by valid
transition laws. Appendix~\ref{app:row} discusses
additional known reference dynamics.

\subsection{Decision Reconstruction Algorithm}

\begin{algorithm}[!htbp]
\caption{Decision Reconstruction (DR)}
\label{alg:dr}
\begin{algorithmic}[1]
\REQUIRE Reference policy $\xzero$; contrasts $A$
and influence $K$ (or their estimates).
\FOR{$t=H,H-1,\ldots,1$}
\FOR{each $i$ with $t_i=t$}
\STATE Compute $h_{ia}$ for all actions using
Eq.~\eqref{eq:backward} and $h_{i0}=0$.
\STATE Select $\widehat a_i\in\argmax_{a\in\mathcal A}h_{ia}$;
set $\widehat x_i$ to its point mass.
\STATE Compute $z_i$ using Eq.~\eqref{eq:backward}.
\ENDFOR
\ENDFOR
\RETURN $\widehat x$.
\end{algorithmic}
\end{algorithm}

\subsection{Neural Reconstruction Details and Guarantees}
\label{app:neural_details}
Using reference trajectories, compute the context by
\begin{equation}
 c_{t-1}=c_t+\frac1N\sum_{q=1}^N
 v_\nu(i_t^q)\widehat z_{i_t^q}.
 \label{eq:neural_context_update}
\end{equation}
Set $\widehat h_{ia}=\widehat z_i=0$ at dummy padding
positions with action-independent rewards and transitions.
The positive-to-negative density ratio is $\Gamma_{ia,j}$,
so
\begin{equation}
 \mathcal L_{\mathrm{inf}}
 =\E_-[(\widehat\Gamma_{ia,j}-\Gamma_{ia,j})^2]
 +\mathrm{const},
 \label{eq:neural_ratio_identity}
\end{equation}
where the constant is independent of the parameters.

\begin{theorem}[Neural reconstruction stability]
\label{thm:neural_stable}
Let $\widehat h$ denote the reconstructed
action contrasts, with $\widehat h_{i0}=0$.
Let $\widehat x$ be greedy with respect to
$\widehat h$ at every position, with all actions
available.
Write
$
 \widehat z=\Delta_{\widehat x}\widehat h.
$
Define the reconstruction residual
\begin{equation}
 e_{\mathrm{DR}}
 =
 \norm{
 \widehat h-A-K\widehat z
 }_\infty.
 \label{eq:neural_residual}
\end{equation}

Then
\begin{equation}
 J^*-J(\widehat x)
 \le 2HC_H e_{\mathrm{DR}},
 \label{eq:neural_regret}
\end{equation}
where $C_H=1+4H$.

In particular, for Neural DR, let
$\epsilon_A=\norm{\widehat A-A}_\infty$
and define the influence-contraction error
\begin{align}
 \epsilon_{\mathrm{corr}}
 =
 \max_{i,a>0}
 \Big|
 &[u_\theta(i,a)-u_\theta(i,0)]^\top
 c_{t_i}\nonumber\\
 &-\sum_{j:t_j>t_i}
 K_{ia,j}\widehat z_j
 \Big|.
 \label{eq:neural_correction_error}
\end{align}
Then
\begin{equation}
 J^*-J(\widehat x)
 \le
 2HC_H(\epsilon_A+\epsilon_{\mathrm{corr}}).
 \label{eq:neural_error_bound}
\end{equation}
\end{theorem}

The training losses control average errors, whereas
this guarantee requires uniform residual control;
it is not an unconditional neural generalization bound.

\subsection{Local Return Sample Complexity}
Consider an adaptive return-only learner that queries
policies in $\mathcal N_R(\xzero)$, observing one sampled
cumulative task reward per episode, but no states or
actions. Write $N_{\mathrm q}$ for its query budget and
$\E_\sigma$ for expectation over observations and learner
randomness in $M_\sigma$.

\begin{theorem}[Local reward sample complexity]
\label{thm:local_sample}
For every $H\ge2$ and $0<R\le1/4$, there exist
two horizon-$H$ MDPs satisfying the reference coverage
condition of Theorem~\ref{thm:separation} such that
every adaptive return-only learner using
$N_{\mathrm q}$ episodes satisfies
\begin{equation}
 \begin{aligned}
 &\max_{\sigma\in\{+,-\}}
 \E_\sigma[J_\sigma^*-J_\sigma(\widehat x)]\\
 &\quad\ge
 \frac14\left(1-\frac1H\right)^{H-2}
 \left[
 1-\sqrt{\frac{32N_{\mathrm q}}{3}}R^H
 \right]_+,
 \end{aligned}
 \label{eq:local_sample_lb}
\end{equation}
where $[u]_+=\max\{u,0\}$.

In particular, if
\begin{equation}
 N_{\mathrm q}\le
 \frac{3}{128}R^{-2H},
\end{equation}
then the worst-case expected regret is at least
$1/(8e)$.
Consequently, achieving a uniformly smaller regret
requires $\Omega(R^{-2H})$ return-only episodes.
\end{theorem}

In contrast, complete reference trajectories reveal
transition effects directly. Combining the lower bound
with Corollary~\ref{cor:sample} gives the following.

\begin{corollary}[Observation-channel sample separation]
\label{cor:sample_separation}
For the family in Theorem~\ref{thm:local_sample},
fix $0<R\le1/4$, $0<\epsilon<1/(8e)$, and
$0<\alpha<1$.
An adaptive return-only learner restricted to
$\mathcal N_R(\xzero)$ requires
$\Omega(R^{-2H})$ episodes in the worst case
to achieve expected regret below $\epsilon$.

In contrast, occupancy DR using complete independent
reference trajectories achieves
\[
 J^*-J(\widehat x)\le\epsilon
\]
with probability at least $1-\alpha$ whenever
\begin{equation}
 N\ge
 c'\frac{H^{10}}{\epsilon^2}
 \log\left(\frac{H}{\alpha}\right)
 \label{eq:channel_sample_upper}
\end{equation}
for a sufficiently large absolute constant $c'$.
\end{corollary}

The exponent in the sufficient trajectory bound is
conservative. Since the constructed cumulative rewards
lie in $[0,1]$, choosing accuracy and failure probability
at most $\epsilon/2$ also yields expected regret at most
$\epsilon$. This comparison is between observation channels,
not algorithms given identical information.

\subsection{Generic Sufficiency and Uniform Instability}

\begin{theorem}[Generic second-order sufficiency]\label{thm:generic}
For any fixed finite-horizon MDP in the admissible class with $H\ge2$, draw the reference policy from a distribution absolutely continuous with respect to Lebesgue measure on the independent policy-probability coordinates in $\operatorname{int}(\mathcal X)$. With probability one over this draw, $\I_2(J_M)$ uniquely determines $J_M(x)$ for all $x\in\mathcal X$ among the admissible models.

In particular, let $b_j$ be any maximizer of $|g_{jb}|$ over $b>0$ and complete the normalized influence by
\begin{equation}
 \overline W_{ia,j}=
 \begin{cases}
 B_{ia,jb_j}/g_{jb_j},& g_{jb_j}\ne0,\ t_i<t_j,\\
 0,&\text{otherwise}.
 \end{cases}
 \label{eq:generic_completion}
\end{equation}
At almost every reference policy, the representation $(J_M(\xzero),g,\overline W)$ reproduces the entire objective through the normalized factorization in Eq.~\eqref{eq:normalized_factor}. Hence $\kappa_0(M)\le2$ almost surely.
\end{theorem}

At generic references, zero-gradient blocks are
identically irrelevant to the objective. Their
unobserved incoming influences need not be recovered.
Exceptional references may still attain the worst-case
order. Moreover, nonzero anchors can be arbitrarily
small, so generic identifiability does not imply
uniform stability.

\begin{theorem}[Uniform instability]\label{thm:unstable}
For each $0<\eta<1/5$, there exist two horizon-three binary-action MDPs with the same uniform reference policy, identical reference visitation, return and task gradient, and minimum reference state--action probability $1/4$. Every gradient component is nonzero. Their task Hessians satisfy $\|B_+-B_-\|_{\max}=2\eta$, where the maximum norm is entrywise, but
\begin{equation}
 \begin{aligned}
 &\inf_{x\in\mathcal X}\max_{\sigma\in\{+,-\}}
 [J_\sigma^*-J_\sigma(x)]\\
 &\qquad=\frac{C_\eta^2-\eta^2}{2C_\eta}
 \ge\frac{1-5\eta}{8},
 \qquad C_\eta=\frac{1-\eta}{4}.
 \end{aligned}
 \label{eq:unstable}
\end{equation}
The same minimax regret holds for randomization over common Markov policies.
\end{theorem}

Even with exact gradients, Hessian error at most $\eta$
permits the common midpoint observation. Its minimax
regret tends to $1/8$ as $\eta\to0$, despite fixed
reference coverage. This motivates avoiding task-contrast
inversion. The distinction between objective and
common-optimum identification is developed in
Proposition~\ref{prop:common}.

\subsection{Reward-Independent Reuse}
\begin{corollary}[Reward-independent reuse]\label{cor:reuse}
Fix the finite-horizon transition law, initial distribution and reference policy. The pair $(d,K)$ is invariant to changes in the task reward. Given the exact second-order probe jet, the reference return and gradient of any bounded task-reward channel suffice to identify its entire policy objective and hence its optimal value and a globally optimal policy.
\end{corollary}
This consequence separates the part of the observation that can be reused across tasks from the task-specific information that must be recomputed, consistent with the principle of reward-independent representation learning \citep{dayan1993improving,barreto2017successor, barreto2018transfer,jin2020reward,touati2021learning, touati2022does}. It does not imply that different reward channels share optimal policies. For a new reward on the same trajectories, one can reuse the occupancy representation and re-estimate the task contrasts.
Across 8,100 random layered MDPs, a change in terminal rewards
left the original policy with positive regret in 3,640 cases. Reusing the exact $(d,K)$ with the
new task gradient recovered an optimal policy in every case
(Figure~\ref{fig:reward_reuse}).

\subsection{Model-Induced Reconstruction Equivalence}
\paragraph{Relationship to model-based planning.}
Decision reconstruction operates on a representation
of downstream decision effects rather than on
one-step transition probabilities.
This distinction concerns the information used for
planning, not the optimality criterion itself.
This perspective is related to value-equivalent models
that preserve planning-relevant information
without necessarily recovering all environmental
details \citep{grimm2020value,grimm2021proper}.

\begin{proposition}[Model-induced reconstruction equivalence]
\label{prop:model_equivalence}
Let $\widetilde M$ be any valid finite-horizon
Markov decision model on the given state and
action spaces.
Construct its reference action contrasts
$\widetilde A$ and directed influence
$\widetilde K$ using the same reference policy
$\xzero$.

Algorithm~\ref{alg:dr} applied to
$(\widetilde A,\widetilde K)$ and Bellman backward
induction applied to $\widetilde M$ produce optimal
policies for the same model.

More precisely, at every position, the reconstructed
action contrasts satisfy
\begin{equation}
 h_{ia}
 =
 \widetilde Q^*(i,a)-\widetilde Q^*(i,0),
 \label{eq:model_equivalence}
\end{equation}
where $\widetilde Q^*$ is the optimal action-value
function of $\widetilde M$.

With identical tie-breaking, the resulting
deterministic policies coincide.
\end{proposition}

The proposition establishes that DR changes the sufficient
representation for planning, not the Bellman optimality
criterion. When an empirical transition model is already
available, direct Bellman planning is sufficient.
The finite-data distinction lies in estimation:
occupancy DR directly averages downstream visitation,
whereas model-based methods compose estimated one-step
transition laws.

\subsection{Local Information Attenuation}
\label{sec:local_attenuation}

Theorem~\ref{thm:separation} establishes an exact
information barrier at a single reference policy.
We now examine whether this barrier can be removed
by adaptively querying nearby policies.
The central issue is that a previously invisible
interaction may become observable after a policy
perturbation, while its magnitude remains too small
to support reliable global decisions.

\begin{theorem}[Local information attenuation]
\label{thm:local_attenuation}
Consider the horizon-$H$ pair from
Theorem~\ref{thm:separation}, with $H\ge2$.
For any $0<R<1$ and $0\le l\le H$,
\begin{equation}
 \sup_{x\in\mathcal N_R(\xzero)}
 \norm{\nabla^l J_+(x)-\nabla^l J_-(x)}_{\max}
 \le 2R^{H-l},
 \label{eq:local_attenuation}
\end{equation}
where $\nabla^0J=J$ and the tensor norm denotes
the maximum absolute entry.

Consequently, for any $0\le k<H$, if
\begin{equation}
 \epsilon_{\mathrm{obs}}\ge R^{H-k},
 \label{eq:local_noise_threshold}
\end{equation}
there exists a common admissible response rule for
the order-$k$ adaptive local reward oracle of both
MDPs.

Under this admissible common response rule, every adaptive
decision rule, including randomized rules with arbitrarily
many queries, has worst-case expected regret at least
\begin{equation}
 \max_{\sigma\in\{+,-\}}
 \E\left[J_\sigma^*-J_\sigma(\widehat x)\right]
 \ge
 \frac14\left(1-\frac1H\right)^{H-2}
 \ge\frac{1}{4e}.
 \label{eq:adaptive_regret}
\end{equation}
The two MDPs retain the common reference visitation
and polynomial coverage guarantees of
Theorem~\ref{thm:separation}.
\end{theorem}

The attenuation in Eq.~\eqref{eq:local_attenuation}
reveals a distinction between making an interaction
nonzero and making it reliably observable.
Moving away from the reference policy may activate
a previously invisible decision interaction.
Nevertheless, when that interaction involves a chain
of $H$ coordinated decisions, its order-$k$ local
reward response can decay as $R^{H-k}$.

Thus, for fixed observation order and neighborhood
radius, the precision required to distinguish
globally different decisions can increase
exponentially with the decision horizon.
This phenomenon persists even when the reference
state--action coverage decreases only polynomially.

The lower bound concerns a fixed neighborhood
and bounded observation errors, rather than
unrestricted policy optimization.
In particular, it does not contradict convergence
results for policy-gradient methods that can move
throughout the policy space or obtain increasingly
accurate observations.

In contrast, the centered probe exposes the directed
influence at the reference policy itself.
Its reconstruction does not require observing the
attenuated horizon-order task interaction.

\subsection{Common Optimal Decisions}

The previous results characterize identification of the
entire policy objective, which is stronger than what
decision-making necessarily requires.
Different objectives may still admit the same optimal
policy.
To determine whether missing information is consequential
for reinforcement learning, we must therefore distinguish
value identifiability from decision sufficiency. Even if compatible objectives disagree away from the optimum, the available information may still be sufficient to determine a policy that is optimal for every compatible MDP. Write $A^*_{ia}(M)=Q_M^*(i,a)-Q_M^*(i,0)$ for $a>0$, set $A^*_{i0}=0$, and define the optimal action set $\mathcal A_i^*(M)=\argmax_{a\in\mathcal A}A^*_{ia}(M)$.

\begin{proposition}[Common optimum]\label{prop:common}
A common all-state optimal Markov policy for $\C_k(M)$ exists if and only if
\begin{equation}
 \bigcap_{\widetilde M\in\C_k(M)}
 \mathcal A_i^*(\widetilde M)\ne\varnothing
 \quad\text{for every }i.
 \label{eq:common_opt}
\end{equation}
If every position has positive visitation under every feasible policy in every model of $\C_k(M)$, this condition is also equivalent to $\reg_k(M)=0$.
\end{proposition}

The additional visitation assumption matters because a policy optimal from the initial distribution need not take optimal actions at states it never visits. The proposition separates the stronger all-state decision certificate from initial-distribution optimality. It also explains why missing local coefficients alone do not establish a regret lower bound: the hidden information must affect an optimal decision. Appendix~\ref{app:row} gives a row-wise description of the feasible equivalence class when the reference average dynamics and task reward are additionally known.

\subsection{Probe Stability and Finite Samples}

To connect this representation-level result to local reward observations, we next quantify the error introduced when recovering $A,K$ from a noisy centered-probe jet. Let $L_{ia,j}=d_iK_{ia,j}$ denote the unnormalized ordered occupancy response. It can be read directly from any nonbaseline downstream anchor of the exact probe Hessian.

\begin{corollary}[Stability of probe-based observation]\label{cor:probe_stable}
For each position use the nonbaseline action $1$ as a fixed probe anchor, and define
\[
 \widehat d_i=\widehat g^\probe_{i1},\qquad
 \widehat L_{ia,j}=\widehat B^\probe_{ia,j1}\quad(t_i<t_j),
\]
with $\widehat L_{ia,j}=0$ otherwise. Let
\[
 d_{\min}=\min_i d_i,\quad
 e_d=\norm{\widehat d-d}_\infty,\quad
 e_g=\norm{\widehat g-g}_\infty,\quad
 e_L=\norm{\widehat L-L}_\infty.
\]
If $e_d\le d_{\min}/2$, then the estimates
$\widehat A_{ia}=\widehat g_{ia}/\widehat d_i$ and
$\widehat K_{ia,j}=\widehat L_{ia,j}/\widehat d_i$ satisfy
\begin{align}
 \epsilon_A&\le\frac{2}{d_{\min}}(e_g+He_d),\\
 \epsilon_K&\le\frac{2}{d_{\min}}\big(e_L+2(H-1)e_d\big).
 \label{eq:probe_stable}
\end{align}
If the resulting errors satisfy the small-perturbation condition in Theorem~\ref{thm:stable}, Eq.~\eqref{eq:stable} bounds the task regret. The bound is independent of the smallest task contrast.
\end{corollary}

The row-sum norm in $e_L$ aggregates errors over later positions, whereas $e_d$ and $e_g$ are maximum-entry errors. The horizon factors reflect that $|A_{ia}|\le H$ and the difference of two future visitation distributions has absolute row sum at most $2(H-1)$. The probe therefore separates two fundamentally different sources of instability: insufficient reference coverage and weak task-dependent visibility. It removes the latter from the reconstruction denominator without claiming to eliminate the former. The remaining coverage requirement is consistent with
the importance of data coverage in offline RL
\citep{levine2020offline,jin2021pessimism}. Under fixed positive reference coverage, the recovery remains well-conditioned with respect to vanishing task contrasts. The guarantee is uniform under fixed bounds on horizon, representation dimension and minimum reference visitation; it does not remove the need for adequate coverage.

Finally, consider the direct occupancy estimates in Eq.~\eqref{eq:estimators}. They use conditional trajectory averages rather than a numerical inversion of a noisy task Hessian. The following result relates their estimation errors to a reference-data budget.

\begin{corollary}[Finite-reference-sample consistency]\label{cor:sample}
Assume independent reference trajectories with sampled task rewards in $[0,1]$ almost surely. Define $\mu=\min_{i,a\in\mathcal A}d_ix^0_{ia}>0$. For $0<\alpha<1$, suppose $N\mu\ge c\log(nm/\alpha)$ for an absolute constant $c$. With probability at least $1-\alpha$, all state--action pairs are observed and the estimates in Eq.~\eqref{eq:estimators} satisfy
\begin{equation}
 \begin{gathered}
 \epsilon_A=O(Hu_N),\qquad \epsilon_K=O(nu_N),\\
 u_N=\sqrt{\frac{\log(n^2m/\alpha)}{N\mu}}.
 \end{gathered}
 \label{eq:sample_rates}
\end{equation}
Whenever the small-perturbation condition of Theorem~\ref{thm:stable} holds, Eq.~\eqref{eq:stable} then bounds the resulting task regret.
\end{corollary}

\subsection{Exact Neural Realization}

\begin{proposition}[Exact neural realization]
\label{prop:neural_exact}
Assume that
$\widehat A_{ia}=A_{ia}$ and
\[
 u_\theta(i,a)^\top v_\nu(j)
 =
 \Gamma_{ia,j}
\]
for every temporally ordered pair.
Replace empirical reference averages in
Eq.~\eqref{eq:neural_context_update}
by their population expectations.

Then Neural DR reproduces the action contrasts
of Algorithm~\ref{alg:dr} and returns a globally
optimal policy.

Moreover, on a finite time--state space, the exact
influence representation is realizable in the
unrestricted embedding class with $p_{\mathrm{emb}}=n$ by
choosing one-hot target embeddings and the
corresponding normalized occupancy vectors.
\end{proposition}

For smaller representation dimensions or structured
embedding architectures, exact recovery depends on
the representability of the ordered influence structure.
The finite-dimensional architecture used in our
experiments is an approximation of this general
representation.

\subsection{Directional Observability in Cyclic Dynamics}
\label{sec:cyclic}
Restricted-input identification in dynamical systems
provides a related perspective on the information
required to distinguish internal interactions
\citep{sontag2009input}.
The finite-horizon analysis relies on a crucial structural property: time determines the direction of an interaction between two policy coordinates. If a state can be revisited under a stationary policy, both directions can contribute to the same symmetric Hessian entry. This setting provides a further test of the underlying principle of decision observability. The finite-horizon analysis removes ambiguity caused by task-dependent endpoint contrasts. Cyclic dynamics reveal a different ambiguity: the loss of direction when multiple directed influences contribute to the same symmetric reward derivative.

Consider an infinite-horizon discounted MDP with $n$ states, binary actions $\{0,1\}$, discount $0<\gamma<1$, and a known interior stationary reference policy. In this subsection, $i$ indexes a state rather than a time--state position, and $J_M(x)=\E_{M,x}[\sum_{t\ge0}\gamma^t r(s_t,a_t)]$. Retain the action-contrast definitions in Eq.~\eqref{eq:AD} and replace the finite-horizon quantities by
\[
 G^0=(I-\gamma P^0)^{-1},\qquad
 d^\top=\rho^\top G^0,\qquad
 K=\gamma DG^0.
\]
Here $d$ is unnormalized discounted visitation, and $\mathbf1\in\R^n$ denotes the all-ones vector. All quantities in this subsection refer to stationary discounted dynamics rather than finite-horizon time--state positions. We suppress the nonbaseline action index $1$ and write $A_i=A_{i1}$, $K_{ij}=K_{i1,j}$, and $L_{ij}=d_iK_{ij}$. Equation~\eqref{eq:resolvent} remains valid, but its inverse is no longer a finite polynomial. The gradient and Hessian now satisfy
\begin{equation}
 g_i=d_iA_i,\qquad B_{ij}=L_{ij}A_j+L_{ji}A_i,
 \label{eq:cyclic_hessian}
\end{equation}
including $B_{ii}=2L_{ii}A_i$. In contrast to Eq.~\eqref{eq:gradient}, both directed interactions contribute to a single unordered second-order observation. For a unit centered probe, its Hessian is $L+L^\top$, so an antisymmetric influence can be invisible even though the probe eliminates task-contrast degeneracy.

This suggests a second observation channel whose state-dependent contrasts distinguish the two directions. The following result states both the sufficient construction and the residual ambiguity when only the canonical unit probe is used.

\begin{theorem}[Directional observability in cyclic dynamics]\label{thm:direction}
Consider binary-action discounted MDPs with $d_i>0$. Two predetermined centered probes,
\[
 r^{(1)}(i,a)=a-x^0_{i1},\qquad
 r^{(2)}(i,a)=\beta_i(a-x^0_{i1}),
\]
where the $\beta_i$ are bounded pairwise distinct constants, suffice with the task reference return and task gradient to identify the entire task objective from the second-order probe jets.

For the unit probe alone, at fixed $d$ and $A$, the linear ambiguity in $L$ consistent with the unit-probe Hessian, task Hessian and the Markov row-sum constraint consists of matrices $\Xi$ satisfying
\begin{equation}
 \Xi=-\Xi^\top,\qquad \Xi\mathbf1=0,\qquad
 \Xi_{ij}(A_i-A_j)=0.
 \label{eq:null}
\end{equation}
If $n_v=|\{i:A_i=v\}|$ for each distinct contrast value $v$, this linear space has dimension $\sum_v(n_v-1)(n_v-2)/2$. Valid transition laws may further restrict the feasible ambiguity. In particular, there exist four-state MDPs with strictly positive transitions that agree on the task and unit-probe second-order jets but have opposite unique optimal actions in one state.
\end{theorem}

Let $B^{(1)},B^{(2)}$ denote the probe Hessians. Their distinct endpoint contrasts allow the two directions to be separated:
\begin{equation}
 \begin{aligned}
 L_{ij}&=\frac{B^{(2)}_{ij}-\beta_iB^{(1)}_{ij}} {\beta_j-\beta_i},
 &&i\ne j,\\
 L_{ii}&=\tfrac12 B^{(1)}_{ii}.
 \end{aligned}
 \label{eq:cyclic_recovery}
\end{equation}
The unit-probe gradient gives $d$, after which $K$ and $A$ are recovered from $L$ and the task gradient. This is a value-identification result. It neither establishes uniform stability as the differences $|\beta_j-\beta_i|$ shrink, nor proves that two probes are necessary among all possible probe designs. The counterexample in Appendix~\ref{app:cyclic} establishes insufficiency of the canonical unit probe specifically.

The finite-horizon and cyclic results identify two
distinct mechanisms of decision-information loss.
Reward-dependent projection can suppress the magnitude
of a directed influence, whereas Hessian symmetry can
conceal its direction.
Both mechanisms arise because the observation channel
does not necessarily preserve the structure of the
underlying decision interactions. Together, these results demonstrate that information
sufficiency depends on the interaction between
environment dynamics and the structure of the
observation channel. The finite-horizon backward DR algorithm is not applied directly to cyclic dynamics.

\section{Explicit Finite-Horizon Constructions}
\label{app:chain}
We specify two families of finite-horizon MDPs used to distinguish exact information loss from instability. The first family isolates a single horizon-order difference under full reference support. The second perturbs the task rewards of a three-layer instance so that all first-order anchors are nonzero while second-order observations remain nearly indistinguishable. These are explicit construction specifications; formal proofs are reserved for Appendix~\ref{app:proofs}.

\subsection{Horizon-Order Indistinguishability}
For each $H\ge2$, let layer 1 contain a single state and every subsequent layer contain two states $\mathrm G$ and $\mathrm B$. Both actions are available at every position. The reference probability of action 1 is $1/2$ at the initial state, $p=1/H$ in every intermediate $\mathrm G$ state, and $1/2$ elsewhere. In $M_+$, action 1 at the initial state leads to $\mathrm G$ and action 0 to $\mathrm B$; in $M_-$ the outcomes are swapped. At intermediate $\mathrm G$ states, action 1 leads to $\mathrm G$ and action 0 to $\mathrm B$ in the next layer. At intermediate $\mathrm B$ states, either action leads to $\mathrm G$ with probability $p$. All rewards before layer $H$ are zero; the last-layer reward is $a$ in $\mathrm G$ and $1/2$ in $\mathrm B$.

Let $x_{1,1}$ denote the first action-1 probability, and write $x_{(t,\mathrm G),1}$ for the action-1 probability at the good state in layer $t$. The action probabilities at the bad states are immaterial in this unperturbed construction. Let $q_t^\sigma$ be the probability of the good state at layer $t$ under model $M_\sigma$. Then $q_2^+=x_{1,1}$, $q_2^-=1-x_{1,1}$, and $q_{t+1}^\sigma=p+(x_{(t,\mathrm G),1}-p)q_t^\sigma$ for $2\le t<H$. In both models $J_\sigma=1/2+(x_{(H,\mathrm G),1}-1/2)q_H^\sigma$. Their return difference is
\begin{equation}
 J_+(x)-J_-(x)=(2x_{1,1}-1)(x_{(H,\mathrm G),1}-1/2)\prod_{t=2}^{H-1}(x_{(t,\mathrm G),1}-p).
\label{eq:chain}
\end{equation}
The common optimal continuation sets every intermediate $\mathrm G$ action and the final $\mathrm G$ action to 1. The two optimal initial actions differ; the exact pairwise minimax regret for a common policy is $\tfrac14(1-p)^{H-2}$. Every reference state--action probability is at least $p^2$. The empty product for $H=2$ is one.

\input{analysis/visibility}

\input{analysis/chain_geometry}

\subsection{Adaptive Local Observation Construction}
\label{app:local_construction}

We reuse the horizon-order pair without modifying
its dynamics, reference policy or expected task
rewards.

In terms of the policy deviations introduced in
Section~\ref{sec:prelim}, Eq.~\eqref{eq:chain}
becomes
\begin{equation}
 J_+(x)-J_-(x)
 =
 2\delta_{1,1}\delta_{(H,\mathrm G),1}
 \prod_{t=2}^{H-1}\delta_{(t,\mathrm G),1}.
 \label{eq:local_product}
\end{equation}
This representation isolates the same horizon-order
interaction throughout the policy space.
It is the construction underlying
Theorem~\ref{thm:local_attenuation}.

For the statistical observation model in
Theorem~\ref{thm:local_sample}, retain the
deterministic terminal reward $a$ at $\mathrm G$,
but replace the terminal reward at $\mathrm B$
by an independent Bernoulli$(1/2)$ variable.

All earlier rewards remain zero. The expected
reward function and the return polynomial are
therefore unchanged. In particular, the optimal
policies, pairwise decision regret and reference
coverage coincide with those of the original
construction.

For each query policy $x$, the sampled cumulative
return has distribution
$
 \operatorname{Bernoulli}(J_\sigma(x)),
 \qquad \sigma\in\{+,-\}.
$
Within $\mathcal N_R(\xzero)$,
\begin{equation}
 J_\sigma(x)\in[1/2-R,1/2+R].
\end{equation}
This keeps the Bernoulli parameters uniformly away
from zero and one when $R\le1/4$.

The formal proofs of the adaptive indistinguishability
and statistical lower bounds are organized in
Appendix~\ref{app:proofs}.

\subsection{Uniformly Covered Instability Pair}
Use the same construction with $H=3$ and $p=1/2$, so all reference action probabilities are $1/2$. Add $r_1(a)=\eta a$ and $r_2(s,a)=\eta a$ at both intermediate states. Keep the final $\mathrm G$ reward $a$ and set $r_3(B,a)=1/2+\eta(a-1/2)$. Use the same policy-coordinate notation, with $x_{(t,\mathrm B),1}$ denoting action-1 probability at the bad state in layer $t$. The return difference is
\begin{equation}
  \begin{aligned}
 J_+-J_-=(2x_{1,1}-1)\big[&
 \eta(x_{(2,\mathrm G),1}-x_{(2,\mathrm B),1})\\
 &+(x_{(2,\mathrm G),1}-1/2)
 (x_{(3,\mathrm G),1}-1/2-\eta(x_{(3,\mathrm B),1}-1/2))\big].
 \end{aligned}
\end{equation}
The only differing Hessian entries are the symmetric pairs for $(1,(2,\mathrm G))$ and $(1,(2,\mathrm B))$, of magnitude $2\eta$. The two models have identical gradients, with action contrasts $\eta$ at the first and intermediate positions, and $1,\eta$ in the final layer. Under their common optimal continuation the difference in the intermediate optimal state values is $C_\eta=(1-\eta)/4$. The two initial optimal action gaps are $C_\eta+\eta$ and $C_\eta-\eta$ with opposite preferred actions. The exact minimax expression in Theorem~\ref{thm:unstable} follows from balancing the two linear regrets.

\input{analysis/midpoint_regret}

\input{analysis/common_optimum}

\section{Row-Wise Information Equivalence with Known Reference Dynamics}
\label{app:row}
This appendix specifies an optional, stronger information model for computing the feasible class. Assume $P^0$, $r$, and $\rho$ are additionally known. For each position $i$ let $D_{ia,\cdot}$ denote the unknown contrast row. At nonterminal positions, these rows obey $D_{ia,\cdot}\mathbf1=0$ and have support on the next time layer. All terminal contrast rows are zero. The baseline and alternative transition rows can be expressed as
\begin{equation}
 P_{i0}=P_i^0-\sum_{b>0}x^0_{ib}D_{ib},\qquad P_{ia}=P_{i0}+D_{ia}.
\end{equation}
Impose their nonnegativity, and the constraints
\begin{align}
 D_{ia}V^0 &= A_{ia}-[r(i,a)-r(i,0)],\\
 D_{ia}G^0e_j &= \frac{d_j}{d_i}W_{ia,j},\qquad t_i<t_j,\ \ell_j\le k-1.
\end{align}
Here $d$ and $V^0$ are known, and $A=g/d$ componentwise by state. By Theorem~\ref{thm:equiv}, these row-block linear constraints characterize the compatible transition laws within the specified class. A row block consists of all action contrast rows at a state; their feasible set is coupled by the common baseline transition row. Different state blocks are independent. This additional information model should not be conflated with the task-jet-only oracle in Definition~\ref{def:oracle}.

\section{Cyclic Counterexample}
\label{app:cyclic}
This construction isolates directional ambiguity with a common centered unit probe. All states are reachable with positive probability, so the ambiguity arises from Hessian symmetry rather than missing coverage.
Let $n=4$, $\gamma=1/2$, $\rho=\mathbf1/4$, $x^0_{i1}=1/2$, and $P^0=\mathbf1\mathbf1^\top/4$. Define $D^0$ to be zero except $D^0_{24}=1/4$ and $D^0_{23}=-1/4$. Let
\begin{equation}
 T=\begin{pmatrix}0&1&-1&0\\-1&0&1&0\\1&-1&0&0\\0&0&0&0\end{pmatrix},\qquad
 D^\pm=D^0\pm0.05T,\qquad P^\pm_a=P^0+(a-1/2)D^\pm.
\end{equation}
Choose $A=(0,0,0,1)^\top$ and task reward $r(i,a)=1/2+(a-1/2)A_i$. All reference state values are constant, so the reference action contrasts are $A$. The discounted visitation is constant and $K^\pm=\gamma D^\pm$ since $D^\pm\mathbf1=0$. The skew perturbation is invisible to both the task Hessian and the unit-probe Hessian. For the second probe take $\beta=(1/4,1/2,3/4,1)^\top$. Exact enumeration of the $2^4$ deterministic stationary policies gives the unique optimal action vectors $(1,1,0,1)$ for $M_+$ and $(0,1,1,1)$ for $M_-$, with the common optimal initial-distribution value $1642/1297\approx1.26599846$. The example has positive transition probabilities and does not rely on missing state coverage.

\input{analysis/cyclic_direction}

\FloatBarrier

\section{Proofs of Theoretical Results}
\label{app:proofs}

The following table summarizes the main proof
ingredients. We use the constructions in
Appendices~\ref{app:chain} and~\ref{app:cyclic}
where appropriate.

\begin{center}
\begin{tabular}{@{}p{.31\textwidth}p{.62\textwidth}@{}}\toprule
Result & Intended proof ingredients \\\midrule
Theorem~\ref{thm:factor} & Bellman perturbation identity; nilpotent resolvent; ordered differentiation.\\
Proposition~\ref{prop:graph} & Nonzero ordered products and shortest directed paths to a nonzero gradient block.\\
Theorem~\ref{thm:equiv} & Ratio of an extended coefficient to a nonzero suffix; induction on the derivative order.\\
Corollary~\ref{cor:reuse} & Reward independence of $d,K$; probe extraction; global objective representation.\\
Theorem~\ref{thm:plan} & Backward induction on continuation-policy action contrasts.\\
Proposition~\ref{prop:model_equivalence} &
Application of exact reconstruction to the
fitted model; equality of continuation-dependent
action contrasts and Bellman optimal action
contrasts.\\
Theorem~\ref{thm:separation} & Explicit chain pair in Appendix~\ref{app:chain}; multiaffinity; probe extraction; first-order indistinguishability.\\
Theorem~\ref{thm:local_attenuation} &
Differentiation of the horizon-order product;
uniform local bounds; common midpoint responses;
adaptive indistinguishability.\\

Theorem~\ref{thm:local_sample} &
Bernoulli return construction; adaptive KL
chain rule; Pinsker's inequality; two-model
decision regret.\\

Theorem~\ref{thm:generic} & Polynomial zero sets and the observability hierarchy, including identically irrelevant action blocks.\\
Proposition~\ref{prop:common} & Bellman optimality and performance difference, with the specified coverage condition.\\
Theorem~\ref{thm:unstable} & Three-layer reward perturbation; exact two-model regret; adversarial midpoint observation.\\
Theorem~\ref{thm:stable} & Inverse resolvent perturbation and the performance difference lemma.\\
Corollary~\ref{cor:probe_stable} & Ratio perturbations with positive visitation; bounded contrast and influence norms.\\
Corollary~\ref{cor:sample} & Binomial count bounds and conditional bounded-variable concentration.\\

Corollary~\ref{cor:sample_separation} &
Polynomial reference coverage;
finite-sample reconstruction;
comparison with the return-only lower bound.\\
Proposition~\ref{prop:neural_exact} &
Conditional occupancy factorization;
population reference expectation;
backward equivalence with exact DR;
one-hot realization.\\

Theorem~\ref{thm:neural_stable} &
Reconstruction residual identity;
reference resolvent bound;
greedy-action error;
performance difference lemma.\\
Theorem~\ref{thm:direction} & Two linear Hessian observations; block-skew row-sum constraints; explicit four-state example.\\\bottomrule
\end{tabular}
\end{center}


\subsection{Proof of Theorem~\ref{thm:factor}
(Decision Information Factorization)}
\label{proof:factor}

\begin{proof}
Let $P^x$, $V^x$, and $r^x$ denote the transition
matrix, value vector, and expected immediate reward
vector under policy $x$, respectively.
Define the immediate reward contrast
$\bar r_{ia}=r(i,a)-r(i,0)$.
By the policy parameterization,
\[
 P^x-P^0=\Delta_xD,\qquad
 r^x-r^0=\Delta_x\bar r.
\]
Subtracting the reference Bellman equation
$V^0=r^0+P^0V^0$ from $V^x=r^x+P^xV^x$ gives
\begin{align*}
 (I-P^0)(V^x-V^0)
 &=r^x-r^0+(P^x-P^0)V^x\\
 &=\Delta_x(\bar r+DV^x)\\
 &=\Delta_x[A+D(V^x-V^0)],
\end{align*}
where the last equality follows from
$A=\bar r+DV^0$.
For each nonbaseline action, the Bellman
action-value equations imply
\begin{align*}
 A^x_{ia}
 &=Q^x(i,a)-Q^x(i,0)\\
 &=r(i,a)-r(i,0)\\
 &\quad+\sum_j
 [P(j\mid i,a)-P(j\mid i,0)]V^x(j)\\
 &=\bar r_{ia}+\sum_jD_{ia,j}V^x(j).
\end{align*}
Similarly, under the reference continuation,
\[
 A_{ia}=\bar r_{ia}+\sum_jD_{ia,j}V^0(j).
\]
Subtracting these two identities gives
\begin{align*}
 A^x_{ia}-A_{ia}
 &=\sum_jD_{ia,j}[V^x(j)-V^0(j)].
\end{align*}
In matrix notation, this is
\[
 A^x-A=D(V^x-V^0).
\]
Substituting this identity into the preceding
Bellman perturbation equation yields
\begin{align*}
 (I-P^0)(V^x-V^0)
 &=\Delta_x[A+D(V^x-V^0)]\\
 &=\Delta_x A^x.
\end{align*}
Multiplying both sides by
$G^0=(I-P^0)^{-1}$ gives
\[
 V^x-V^0=G^0\Delta_x A^x.
\]
Substituting this value difference back into
the action-contrast identity, we obtain
\begin{align*}
 A^x
 &=A+D(V^x-V^0)\\
 &=A+DG^0\Delta_x A^x\\
 &=A+K\Delta_x A^x,
\end{align*}
where the last equality follows from $K=DG^0$.
For any two nonbaseline decision coordinates
$(i,a)$ and $(j,b)$, we have
\[
 (K\Delta_x)_{ia,jb}
 =K_{ia,j}\delta_{jb}.
\]
Since $K_{ia,j}=0$ whenever $t_j\le t_i$,
every nonzero entry of $K\Delta_x$ connects
an earlier position to a strictly later position.

Consequently, a nonzero entry of
$(K\Delta_x)^q$ requires a sequence of
$q+1$ positions with strictly increasing
time indices. Since there are only $H$
time layers, no such sequence exists for
$q=H$. Therefore,
\[
 (K\Delta_x)^H=0.
\]

Using this nilpotency, we obtain
\begin{align*}
 &(I-K\Delta_x)
 \sum_{q=0}^{H-1}(K\Delta_x)^q\\
 &=
 \sum_{q=0}^{H-1}(K\Delta_x)^q
 -
 \sum_{q=1}^{H}(K\Delta_x)^q\\
 &=I-(K\Delta_x)^H\\
 &=I.
\end{align*}
Hence $I-K\Delta_x$ is invertible and
\[
 (I-K\Delta_x)^{-1}
 =\sum_{q=0}^{H-1}(K\Delta_x)^q.
\]
Rearranging the contrast recursion gives
\begin{align*}
 (I-K\Delta_x)A^x&=A,\\
 A^x&=(I-K\Delta_x)^{-1}A.
\end{align*}
Multiplying the value difference by $\rho^\top$
and using $d^\top=\rho^\top G^0$ gives
\[
 J_M(x)-J_M(\xzero)
 =
 d^\top\Delta_x(I-K\Delta_x)^{-1}A,
\]
which proves Eq.~\eqref{eq:resolvent}.

Expanding the finite series yields
\[
 J_M(x)-J_M(\xzero)
 =
 \sum_{l=1}^{H}d^\top\Delta_x(K\Delta_x)^{l-1}A.
\]
To make the temporal interaction structure
explicit, consider the first three terms
of this expansion. The first-order term is
\begin{align*}
 d^\top\Delta_x A
 &=\sum_i d_i(\Delta_x A)_i\\
 &=\sum_{i,a>0}
 d_iA_{ia}\delta_{ia}.
\end{align*}
For the second-order term, we have
\begin{align*}
 d^\top\Delta_x K\Delta_x A
 &=\sum_{i,a>0}
 d_i\delta_{ia}(K\Delta_x A)_{ia}\\
 &=\sum_{i,a>0}\sum_j
 d_i\delta_{ia}K_{ia,j}(\Delta_x A)_j\\
 &=\sum_{\substack{t_i<t_j\\a,b>0}}
 d_iK_{ia,j}A_{jb}
 \delta_{ia}\delta_{jb}.
\end{align*}
Similarly, the third-order term is
\begin{align*}
 &d^\top\Delta_x(K\Delta_x)^2A\\
 &=
 \sum_{\substack{t_i<t_j<t_k\\a,b,c>0}}
 d_iK_{ia,j}K_{jb,k}A_{kc}
 \delta_{ia}\delta_{jb}\delta_{kc}.
\end{align*}

Each additional multiplication by $K\Delta_x$
introduces one downstream influence factor
and one policy deviation. More precisely,
for any vector $h$ indexed by nonbaseline
decision coordinates,
\[
 (K\Delta_xh)_{ia}
 =
 \sum_{\substack{j:t_j>t_i\\b>0}}
 K_{ia,j}\delta_{jb}h_{jb}.
\]
Repeated application of this identity yields,
for every $1\le l\le H$,
\begin{align*}
 &d^\top\Delta_x(K\Delta_x)^{l-1}A\\
 &=
 \sum_{\substack{t_{i_1}<\cdots<t_{i_l}\\
 a_1,\ldots,a_l>0}}
 d_{i_1}A_{i_la_l}
 \prod_{u=1}^{l-1}K_{i_ua_u,i_{u+1}}
 \prod_{u=1}^{l}\delta_{i_ua_u}.
\end{align*}
Since $\delta_{ia}=x_{ia}-x^0_{ia}$,
the policy deviations satisfy
\[
 \frac{\partial\delta_{jb}}{\partial x_{ia}}
 =
 \mathbf1\{i=j,\ a=b\}.
\]
Fix an ordered collection of $l$ distinct
decision coordinates with
$t_{i_1}<\cdots<t_{i_l}$. For its corresponding
degree-$l$ monomial,
\begin{align*}
 &\frac{\partial^l}
 {\partial x_{i_1a_1}\cdots\partial x_{i_la_l}}
 \left(\prod_{u=1}^{l}\delta_{i_ua_u}\right)\\
 &=\prod_{u=1}^{l}
 \frac{\partial\delta_{i_ua_u}}
 {\partial x_{i_ua_u}}\\
 &=1.
\end{align*}

Every monomial of degree smaller than $l$
vanishes after taking these $l$ derivatives.
A monomial of degree larger than $l$ either
vanishes upon differentiation or retains at least
one policy deviation, which is zero at $\xzero$.
Among monomials of degree exactly $l$, only
the monomial containing precisely the specified
decision coordinates survives.

Therefore, evaluating the differentiated objective
at $\xzero$ gives
\[
 C_{i_1a_1,\ldots,i_la_l}
 =
 d_{i_1}
 \prod_{u=1}^{l-1}K_{i_ua_u,i_{u+1}}
 A_{i_la_l},
\]
which establishes Eq.~\eqref{eq:factor}.

Finally, every monomial in the objective contains
at most one policy coordinate from each time layer.
Differentiating with respect to two coordinates
from the same layer therefore annihilates every
monomial, including the case of repeated
differentiation with respect to a single coordinate.
Thus all such derivatives vanish identically.
\end{proof}

\subsection{Proof of Proposition~\ref{prop:graph}
(Graph Characterization of Observability)}
\label{proof:graph}

\begin{proof}
First, the normalization of the influence
factors follows from
\[
 W_{ia,j}=\frac{d_iK_{ia,j}}{d_j},
 \qquad
 g_{ia}=d_iA_{ia}.
\]
For an ordered sequence of $l$ decisions,
we consequently have
\begin{align*}
 &\prod_{u=1}^{l-1}W_{i_ua_u,i_{u+1}}
 \,g_{i_la_l}\\
 &=
 \left(
 \prod_{u=1}^{l-1}
 \frac{d_{i_u}K_{i_ua_u,i_{u+1}}}
 {d_{i_{u+1}}}
 \right)d_{i_l}A_{i_la_l}\\
 &=
 \frac{d_{i_1}}{d_{i_l}}
 \left(
 \prod_{u=1}^{l-1}K_{i_ua_u,i_{u+1}}
 \right)d_{i_l}A_{i_la_l}\\
 &=
 d_{i_1}
 \prod_{u=1}^{l-1}K_{i_ua_u,i_{u+1}}
 A_{i_la_l}\\
 &=C_{i_1a_1,\ldots,i_la_l}.
\end{align*}
For $l=1$, the same identity reduces to
$C_{i_1a_1}=g_{i_1a_1}$.
By Eq.~\eqref{eq:normalized_factor},
an ordered derivative of order $l$ beginning at $i$
is nonzero if and only if
\[
 W_{i_ua_u,i_{u+1}}\ne0
 \quad (1\le u<l),
 \qquad
 g_{i_la_l}\ne0,
\]
where $i_1=i$.

Such a derivative therefore determines a directed path
of length $l-1$ from $i$ to a position in $\mathcal O$.
Conversely, for any directed path from $i$ to
$\mathcal O$, the definition of an edge guarantees
a nonbaseline action with nonzero normalized influence
at each nonterminal position of the path. At its endpoint,
the definition of $\mathcal O$ guarantees a nonzero
gradient component. These choices produce a nonzero
ordered derivative by Eq.~\eqref{eq:normalized_factor}.

Minimizing over all admissible paths gives
\[
 \ell_i=1+\operatorname{dist}(i,\mathcal O).
\]
If no such path exists, no nonzero ordered derivative
can begin at $i$, and both sides are infinite.
\end{proof}

\subsection{Proof of Theorem~\ref{thm:equiv}
(Exact Information Equivalence)}
\label{proof:equiv}

\begin{proof}
Suppose first that
$\I_k(J_M)=\I_k(J_{\widetilde M})$.
The reference returns and gradients then agree.
For any $j$ satisfying $\ell_j^M\le k-1$, choose
a nonzero ordered derivative $C_S^M$ of order
$\ell_j^M$ whose earliest position is $j$.
Write $s=\ell_j^M$ for the order of the
selected suffix and express its ordered
coordinates as
\[
 S=((j_1,b_1),\ldots,(j_s,b_s)),
 \qquad j_1=j.
\]
By Eq.~\eqref{eq:normalized_factor},
\[
 C_S^M
 =
 \left(
 \prod_{u=1}^{s-1}
 W^M_{j_ub_u,j_{u+1}}
 \right)g^M_{j_sb_s}.
\]
For every earlier position $i$ and
nonbaseline action $a$, prepending $(i,a)$
to this suffix gives
\begin{align*}
 C_{ia,S}^M
 &=
 W^M_{ia,j}
 \left(
 \prod_{u=1}^{s-1}
 W^M_{j_ub_u,j_{u+1}}
 \right)g^M_{j_sb_s}\\
 &=W^M_{ia,j}C_S^M.
\end{align*}
Applying the same factorization to
$\widetilde M$ yields
\[
 C_{ia,S}^{\widetilde M}
 =
 W^{\widetilde M}_{ia,j}
 C_S^{\widetilde M}.
\]
Since $s\le k-1$, the suffix coefficient has
order at most $k-1$, whereas the extended
coefficient has order $s+1\le k$.
Both derivatives belong to the observed jets, and
$C_S^M=C_S^{\widetilde M}\ne0$. Hence
\[
 W_{ia,j}^M
 =\frac{C_{ia,S}^M}{C_S^M}
 =\frac{C_{ia,S}^{\widetilde M}}{C_S^{\widetilde M}}
 =W_{ia,j}^{\widetilde M},
\]
establishing necessity.

Conversely, assume equality of the reference returns,
gradients, and all influence entries specified in
Eq.~\eqref{eq:equiv}. We prove equality of ordered
derivatives by induction on their order.
The first-order case follows from gradient equality.
Consider an ordered derivative of order $l\le k$,
with $l\ge2$, whose suffix $S$ begins at position $j$.
The induction hypothesis gives
$C_S^M=C_S^{\widetilde M}$.

If this common coefficient is zero, the factorization
implies that both extended coefficients vanish.
Otherwise, $\ell_j^M\le l-1\le k-1$, so the assumed
influence equality yields
\[
 C_{ia,S}^M
 =W_{ia,j}^M C_S^M
 =W_{ia,j}^{\widetilde M}C_S^{\widetilde M}
 =C_{ia,S}^{\widetilde M}.
\]
Thus all ordered derivatives through order $k$ agree.
Derivatives containing two coordinates from the same
time layer vanish in both models by
Theorem~\ref{thm:factor}. Together with equality
of the reference returns, this proves equality
of the complete order-$k$ jets.
\end{proof}

\subsection{Proof of Corollary~\ref{cor:reuse}
(Reward-Independent Reuse)}
\label{proof:reuse}

\begin{proof}
The quantities $d^\top=\rho^\top G^0$ and $K=DG^0$
depend only on the transition law, initial distribution,
and reference policy, and are therefore invariant
under changes of the task reward.

The transition independence of the probe
contrasts follows from its centering.
Indeed, at any position $i$,
\begin{align*}
 \sum_{a\in\mathcal A}x^0_{ia}r_{\probe}(i,a)
 &=
 \sum_{a\in\mathcal A}x^0_{ia}
 \big[\mathbf1\{a\ne0\}-(1-x^0_{i0})\big]\\
 &=
 \sum_{a>0}x^0_{ia}
 -(1-x^0_{i0})
 \sum_{a\in\mathcal A}x^0_{ia}\\
 &=(1-x^0_{i0})-(1-x^0_{i0})\\
 &=0.
\end{align*}
Thus the reference expected immediate probe
reward vector is zero.

Let $V^{0,\probe}$ denote the reference
value vector for the probe reward.
Its Bellman equation gives
\begin{align*}
 V^{0,\probe}&=P^0V^{0,\probe},\\
 (I-P^0)V^{0,\probe}&=0,\\
 V^{0,\probe}&=G^0 0=0.
\end{align*}
Therefore, for every $a>0$,
\begin{align*}
 A^\probe_{ia}
 &=r_\probe(i,a)-r_\probe(i,0)
   +\sum_jD_{ia,j}V^{0,\probe}(j)\\
 &=[1-(1-x^0_{i0})]
   -[-(1-x^0_{i0})]\\
 &=1.
\end{align*}
Substituting this unit contrast into
Eq.~\eqref{eq:gradient} gives
\begin{align*}
 g^\probe_{ia}
 &=d_iA^\probe_{ia}=d_i,\\
 B^\probe_{ia,jb}
 &=d_iK_{ia,j}A^\probe_{jb}\\
 &=d_iK_{ia,j},
 \qquad t_i<t_j.
\end{align*}

By Eq.~\eqref{eq:probederiv}, the exact probe jet gives
\[
 d_i=g^\probe_{i1},
 \qquad
 K_{ia,j}=\frac{B^\probe_{ia,j1}}{d_i}
 \quad(t_i<t_j).
\]
For any new task reward, its reference gradient determines
\[
 A_{ia}=\frac{g_{ia}}{d_i},
\]
which is well defined because $d_i>0$.
Theorem~\ref{thm:factor} then identifies the complete
task objective from $(J_M(\xzero),d,A,K)$.
Since $\mathcal X$ is compact and $J_M$ is continuous,
its global maximum is attained.
Thus the same reward-independent representation
identifies the optimal value and permits recovery
of a globally optimal policy for every new task.
\end{proof}


\subsection{Proof of Theorem~\ref{thm:plan}
(Exact Planning)}
\label{proof:plan}

\begin{proof}
Let $\widehat x$ be the policy returned by
Algorithm~\ref{alg:dr}.
By Algorithm~\ref{alg:dr}, the reconstructed
correction at every position $j$ satisfies
\begin{align*}
 z_j
 &=\sum_{b>0}
 (\widehat x_{jb}-x^0_{jb})h_{jb}\\
 &=(\Delta_{\widehat x}h)_j.
\end{align*}
Substituting this expression into the
backward contrast update gives
\begin{align*}
 h_{ia}
 &=A_{ia}+\sum_{j:t_j>t_i}K_{ia,j}z_j\\
 &=A_{ia}+
 \sum_{j:t_j>t_i}\sum_{b>0}
 K_{ia,j}(\widehat x_{jb}-x^0_{jb})h_{jb}\\
 &=A_{ia}+
 (K\Delta_{\widehat x}h)_{ia}.
\end{align*}
The final equality uses the temporal support
of $K$. Stacking these identities over all
nonbaseline decision coordinates yields
\[
 h=A+K\Delta_{\widehat x}h.
\]
Because $K\Delta_{\widehat x}$ is strictly time-forward,
this system has a unique solution. Comparing it with
Eq.~\eqref{eq:contrast_recursion} gives
\[
 h=A^{\widehat x}.
\]
The greedy selection in Algorithm~\ref{alg:dr}
therefore implies
\[
 \widehat x_i
 \in\argmax_{y_i}
 \sum_{a\in\mathcal A}y_{ia}Q^{\widehat x}(i,a),
\]
where the maximization is over the action simplex at $i$.
Indeed, using $h_{i0}=0$ and
$h_{ia}=A^{\widehat x}_{ia}$ for $a>0$,
we have, for any $a\in\mathcal A$,
\[
 Q^{\widehat x}(i,a)
 =Q^{\widehat x}(i,0)+h_{ia}.
\]
Hence
\begin{align*}
 Q^{\widehat x}(i,\widehat a_i)
 &=Q^{\widehat x}(i,0)+h_{i\widehat a_i}\\
 &=Q^{\widehat x}(i,0)+\max_a h_{ia}\\
 &=\max_a Q^{\widehat x}(i,a).
\end{align*}
Since $\widehat x_i$ is a point mass
at $\widehat a_i$, it follows that
\begin{align*}
 V^{\widehat x}(i)
 &=\sum_{a\in\mathcal A}
 \widehat x_{ia}Q^{\widehat x}(i,a)\\
 &=Q^{\widehat x}(i,\widehat a_i)\\
 &=\max_a Q^{\widehat x}(i,a)\\
 &=\max_a
 \left[r(i,a)+\sum_jP(j\mid i,a)
 V^{\widehat x}(j)\right].
\end{align*}

At the terminal layer, all transition rows
are zero, and hence
\[
 V^{\widehat x}(i)=\max_a r(i,a)=V^*(i).
\]
Suppose that $V^{\widehat x}(j)=V^*(j)$
at every position in layers later than $t_i$.
Using the time-forward transition structure,
we obtain
\begin{align*}
 V^{\widehat x}(i)
 &=\max_a
 \left[r(i,a)+\sum_jP(j\mid i,a)
 V^{\widehat x}(j)\right]\\
 &=\max_a
 \left[r(i,a)+\sum_jP(j\mid i,a)V^*(j)\right]\\
 &=V^*(i).
\end{align*}
Backward induction establishes
$V^{\widehat x}=V^*$ at every position.
In particular,
\[
 J_M(\widehat x)
 =\rho^\top V^{\widehat x}
 =\rho^\top V^*
 =J_M^*.
\]
Thus $\widehat x$ is optimal at every
time--state position. Thus $V^{\widehat x}$ satisfies
the finite-horizon Bellman optimality equations,
whose solution is unique by backward induction.
Hence $V^{\widehat x}=V^*$, and $\widehat x$ is
optimal at every position.

The equivalence with reconstruction in the
normalized coordinates can also be established
directly. Let $h^{\mathrm W}$ and
$z^{\mathrm W}$ denote the reconstructed
quantities obtained by replacing $(A,K)$
with $(g,W)$ in Eq.~\eqref{eq:backward}.

At the terminal layer,
\[
 h^{\mathrm W}_{ia}
 =g_{ia}=d_iA_{ia}=d_ih_{ia}.
\]
Since $d_i>0$, the maximizing actions are
unchanged by this scaling.

Suppose that the two reconstructions use
identical tie-breaking and that
$z^{\mathrm W}_j=d_jz_j$ at every later
position. At the current position,
\begin{align*}
 h^{\mathrm W}_{ia}
 &=g_{ia}+
 \sum_{j:t_j>t_i}W_{ia,j}z^{\mathrm W}_j\\
 &=d_iA_{ia}+
 \sum_{j:t_j>t_i}
 \frac{d_iK_{ia,j}}{d_j}d_jz_j\\
 &=d_i
 \left(A_{ia}+
 \sum_{j:t_j>t_i}K_{ia,j}z_j\right)\\
 &=d_ih_{ia}.
\end{align*}
Consequently, the same action is selected
at position $i$, and
\begin{align*}
 z^{\mathrm W}_i
 &=\sum_{a>0}
 (\widehat x_{ia}-x^0_{ia})h^{\mathrm W}_{ia}\\
 &=d_i\sum_{a>0}
 (\widehat x_{ia}-x^0_{ia})h_{ia}\\
 &=d_iz_i.
\end{align*}
Backward induction therefore shows that
the two representations yield identical
greedy policies under common tie-breaking.

The dense influence array contains $n(m-1)$ rows
and $n$ columns. Computing all backward corrections
requires at most $O(n^2(m-1))$ operations, and storing
the influence array and auxiliary quantities requires
$O(n^2(m-1))$ memory.
The required information is recoverable from the
second-order probe jet and first-order task information
by Eq.~\eqref{eq:probederiv}.
\end{proof}

\subsection{Proof of Proposition~\ref{prop:model_equivalence}
(Model-Induced Reconstruction Equivalence)}
\label{proof:model_equivalence}

\begin{proof}
Apply Theorem~\ref{thm:plan} to the valid model
$\widetilde M$ with its exact representation
$(\widetilde A,\widetilde K)$.
The reconstructed policy is optimal at every
time--state position, and its reconstructed contrasts
equal its continuation-dependent action contrasts,
as established in the proof of that theorem.

Since an all-state optimal policy has value function
$\widetilde V^*$, its action-value function equals
$\widetilde Q^*$. Consequently,
\[
 h_{ia}
 =
 \widetilde Q^*(i,a)-\widetilde Q^*(i,0).
\]
Subtracting the same baseline action value preserves
the set of maximizing actions. Therefore DR and
Bellman backward induction select from identical
optimal action sets at every position and produce
the same deterministic policy under identical
tie-breaking.
\end{proof}


\subsection{Proof of Theorem~\ref{thm:separation}
(Worst-Case Information-Order Separation)}
\label{proof:separation}

\begin{proof}
By Theorem~\ref{thm:factor}, the task objective is
a polynomial of degree at most $H$. Its order-$H$
jet therefore determines the entire objective,
giving $\kappa_0^{\rm wc}\le H$.

For the reverse inequality, consider the pair in
Appendix~\ref{app:chain}, with $p=1/H$.
The two models differ only in the initial
action-conditioned transitions, which are swapped.
Since the initial reference action distribution
is uniform, their reference transition matrices,
and hence reference visitations, coincide.

Under the common reference policy,
$q_2^+=q_2^-=1/2$. Moreover, at every
intermediate $\mathrm G$ position,
$x^0_{(t,\mathrm G),1}=p$. Therefore,
\begin{align*}
 q_{t+1}^\sigma
 &=q_t^\sigma p+(1-q_t^\sigma)p\\
 &=p,
 \qquad 2\le t<H.
\end{align*}
Thus the reference visitation probability
of $\mathrm G$ is $1/2$ at layer $2$
and $p$ at every subsequent layer.
The corresponding probabilities of
$\mathrm B$ are $1/2$ and $1-p$.

Because $p=1/H\le1/2$, every time--state
position satisfies $d_i\ge p$.
The specified reference action probabilities
also satisfy $x^0_{ia}\ge p$ for all $i,a$.
It follows that
\[
 \min_{i,a\in\mathcal A}d_ix^0_{ia}
 \ge
 \left(\min_i d_i\right)
 \left(\min_{i,a\in\mathcal A}x^0_{ia}\right)
 \ge p^2=H^{-2}.
\]
Finally, the construction contains
\[
 n=1+2(H-1)=2H-1
\]
time--state positions.

To derive the return difference explicitly,
let $q_t^\sigma$ denote the probability
of reaching $\mathrm G$ at layer $t$ in
model $M_\sigma$, as defined in
Appendix~\ref{app:chain}.
The initial transitions imply
\[
 q_2^+=x_{1,1},
 \qquad
 q_2^-=1-x_{1,1}.
\]
For every intermediate layer,
the law of total probability gives
\begin{align*}
 q_{t+1}^\sigma
 &=q_t^\sigma x_{(t,\mathrm G),1}
 +(1-q_t^\sigma)p\\
 &=p+
 (x_{(t,\mathrm G),1}-p)q_t^\sigma.
\end{align*}
Subtracting the two model-specific recursions
yields
\[
 q_{t+1}^+-q_{t+1}^-
 =
 (x_{(t,\mathrm G),1}-p)
 (q_t^+-q_t^-).
\]
Repeated substitution therefore gives
\begin{align*}
 q_H^+-q_H^-
 &=(q_2^+-q_2^-)
 \prod_{t=2}^{H-1}
 (x_{(t,\mathrm G),1}-p)\\
 &=(2x_{1,1}-1)
 \prod_{t=2}^{H-1}
 (x_{(t,\mathrm G),1}-p).
\end{align*}
Moreover, since all earlier rewards vanish,
\begin{align*}
 J_\sigma(x)
 &=q_H^\sigma x_{(H,\mathrm G),1}
 +(1-q_H^\sigma)\frac12\\
 &=\frac12+
 q_H^\sigma
 (x_{(H,\mathrm G),1}-1/2).
\end{align*}
Consequently,
\begin{align*}
 J_+(x)-J_-(x)
 &=(q_H^+-q_H^-)
 (x_{(H,\mathrm G),1}-1/2)\\
 &=(2x_{1,1}-1)
 (x_{(H,\mathrm G),1}-1/2)\\
 &\qquad\cdot
 \prod_{t=2}^{H-1}
 (x_{(t,\mathrm G),1}-p).
\end{align*}
This establishes Eq.~\eqref{eq:chain}.

By Eq.~\eqref{eq:chain}, the return difference is
\[
 J_+(x)-J_-(x)
 =
 2\delta_{1,1}\delta_{(H,\mathrm G),1}
 \prod_{t=2}^{H-1}\delta_{(t,\mathrm G),1}.
\]
This homogeneous polynomial has degree $H$
in the policy deviations. All derivatives of
order below $H$ therefore vanish at $\xzero$,
establishing
\[
 \I_{H-1}(J_+)=\I_{H-1}(J_-).
\]

At the terminal layer, we have
\[
 V^*(H,\mathrm G)-V^*(H,\mathrm B)=\frac12.
\]
Whenever the optimal value at $\mathrm G$ exceeds
that at $\mathrm B$ in the next layer, action $1$
is optimal at the current $\mathrm G$ state.
For $2\le t<H$, the Bellman equations then give
\begin{align*}
 V^*(t,\mathrm G)
 &=V^*(t+1,\mathrm G),\\
 V^*(t,\mathrm B)
 &=pV^*(t+1,\mathrm G)
 +(1-p)V^*(t+1,\mathrm B).
\end{align*}
Subtracting these equations yields
\begin{align*}
 &V^*(t,\mathrm G)-V^*(t,\mathrm B)\\
 &=(1-p)
 [V^*(t+1,\mathrm G)-V^*(t+1,\mathrm B)].
\end{align*}
By backward induction, both models admit the same
optimal continuation, and
\[
 V^*(2,\mathrm G)-V^*(2,\mathrm B)
 =\frac12(1-p)^{H-2}.
\]
Define
\[
 \mathfrak b_H=\frac14(1-p)^{H-2}.
\]
Since the initial action-conditioned transitions
are swapped, the optimal initial action gaps have
common magnitude $2\mathfrak b_H$, with opposite
preferred actions.

For any policy with initial action-1 probability
$q=x_{1,1}$, replacing its continuation by the
common optimal continuation cannot decrease either
model's return. Consequently,
\[
 J_+^*-J_+(x)\ge 2\mathfrak b_H(1-q),
 \qquad
 J_-^*-J_-(x)\ge 2\mathfrak b_Hq.
\]
Averaging these inequalities gives
\[
 \frac12\sum_{\sigma\in\{+,-\}}
 [J_\sigma^*-J_\sigma(x)]
 \ge\mathfrak b_H.
\]
Equality is attained by the common optimal
continuation and $q=1/2$. Hence
\[
 \inf_x\max_\sigma[J_\sigma^*-J_\sigma(x)]
 =
 \frac14\left(1-\frac1H\right)^{H-2}
 \ge\frac1{4e},
\]
where the last inequality follows from
$\log(1-u)\ge-u/(1-u)$ for $0<u<1$, since
\[
 (H-2)\log(1-1/H)
 \ge-\frac{H-2}{H-1}\ge-1.
\]
Exponentiating both sides gives
$(1-1/H)^{H-2}\ge e^{-1}$.
The averaged inequality also holds after taking
expectations over any common randomized output policy.
Therefore $\kappa_0^{\rm wc}=H$.

For the augmented oracle, Corollary~\ref{cor:reuse}
establishes sufficiency of
$(\I_1(J_M),\I_2(J_{\probe,M}))$.
Conversely, the constructed pair has identical
first-order task jets and reference visitation.
The centered probe has zero reference return and
gradient $g^\probe_{ia}=d_i$ by
Eq.~\eqref{eq:probederiv}, so its first-order jets
also coincide.
The positive regret lower bound therefore excludes
first-order augmented sufficiency.
Combining both directions proves
$\kappa_{0,\probe}^{\rm wc}=2$.
\end{proof}


\subsection{Proof of Theorem~\ref{thm:local_attenuation}
(Local Information Attenuation)}
\label{proof:local_attenuation}

\begin{proof}
Let $\mathcal T$ denote the collection of the
$H$ distinct decision coordinates appearing
in Eq.~\eqref{eq:local_product}, namely
\[
 \mathcal T=
 \{(1,1)\}
 \cup
 \{((t,\mathrm G),1):2\le t\le H\}.
\]
Then the return difference can be written as
\[
 J_+(x)-J_-(x)
 =2\prod_{(i,a)\in\mathcal T}\delta_{ia}.
\]

Consider an arbitrary order-$l$ mixed derivative
with distinct coordinates belonging to a subset
$\mathcal U\subseteq\mathcal T$, where
$|\mathcal U|=l$.
Since
$\partial_{ia}\delta_{jb}
=\mathbf1\{i=j,\ a=b\}$, we have
\begin{align*}
 &\left(\prod_{(i,a)\in\mathcal U}
 \partial_{ia}\right)(J_+(x)-J_-(x))\\
 &=2
 \left(\prod_{(i,a)\in\mathcal U}
 \partial_{ia}\delta_{ia}\right)
 \prod_{(j,b)\in\mathcal T\setminus\mathcal U}
 \delta_{jb}\\
 &=2
 \prod_{(j,b)\in\mathcal T\setminus\mathcal U}
 \delta_{jb}.
\end{align*}
For every $x\in\mathcal N_R(\xzero)$,
we have $|\delta_{jb}|\le R$. Hence
\begin{align*}
 &\left|
 \left(\prod_{(i,a)\in\mathcal U}
 \partial_{ia}\right)
 (J_+(x)-J_-(x))
 \right|\\
 &\le
 2\prod_{(j,b)\in\mathcal T\setminus\mathcal U}
 |\delta_{jb}|\\
 &\le2R^{|\mathcal T\setminus\mathcal U|}\\
 &=2R^{H-l}.
\end{align*}
If any differentiated coordinate lies outside
$\mathcal T$, or if any coordinate is
differentiated more than once, the derivative
is identically zero.

Thus every entry of the order-$l$ derivative
tensor satisfies the same upper bound, giving
\[
 \sup_{x\in\mathcal N_R(\xzero)}
 \norm{\nabla^lJ_+(x)-\nabla^lJ_-(x)}_{\max}
 \le2R^{H-l}.
\]
The case $l=0$ follows from the original
product representation with $\mathcal U=\varnothing$.

For every query policy $x$, define the common
oracle response by the entrywise midpoint
\[
 \widetilde{\I}_k(J;x)
 =
 \frac12\big(\I_k(J_+;x)+\I_k(J_-;x)\big),
\]
where $\I_k(J_\sigma;x)$ denotes the exact jet
through order $k$ evaluated at $x$.
Let $\widetilde{\nabla^lJ}(x)$ denote
the order-$l$ component of the common
midpoint response. For either model
$\sigma\in\{+,-\}$, we have
\begin{align*}
 &\norm{
 \widetilde{\nabla^lJ}(x)
 -\nabla^lJ_\sigma(x)
 }_{\max}\\
 &=
 \frac12
 \norm{\nabla^lJ_+(x)
 -\nabla^lJ_-(x)}_{\max}\\
 &\le R^{H-l}.
\end{align*}
Since $0<R<1$ and $0\le l\le k<H$,
it follows that
\[
 R^{H-l}
 =R^{H-k}R^{k-l}
 \le R^{H-k}
 \le\epsilon_{\mathrm{obs}}.
\]
Thus the midpoint response is admissible
under both models.

Conditioned on any realization of the learner's
internal randomness, identical responses induce
identical subsequent queries and final outputs.
The two models therefore induce the same
distribution over output policies.

The averaged regret inequality established in
the proof of Theorem~\ref{thm:separation} gives
\[
 \max_{\sigma\in\{+,-\}}
 \E[J_\sigma^*-J_\sigma(\widehat x)]
 \ge
 \frac14\left(1-\frac1H\right)^{H-2}
 \ge\frac1{4e}.
\]
The construction changes neither the reference
policy nor the transition laws, so the visitation
and coverage guarantees remain unchanged.
\end{proof}

\subsection{Proof of Theorem~\ref{thm:local_sample}
(Local Reward Sample Complexity)}
\label{proof:local_sample}

\begin{proof}
Use the Bernoulli-return construction in
Appendix~\ref{app:local_construction}.
The expected objectives, optimal policies and
reference coverage are unchanged.
For every query policy $x\in\mathcal N_R(\xzero)$,
the observed return has distribution
$\operatorname{Bernoulli}(J_\sigma(x))$, with
\[
 J_\sigma(x)\in[1/4,3/4],
 \qquad
 |J_+(x)-J_-(x)|\le2R^H.
\]
The second inequality follows from
Theorem~\ref{thm:local_attenuation} with $l=0$.

For Bernoulli parameters $u,v\in(0,1)$,
using $\log z\le z-1$ gives
\begin{align*}
 &\mathrm{KL}(\operatorname{Bern}(u)
 \Vert\operatorname{Bern}(v))\\
 &=u\log\frac{u}{v}
 +(1-u)\log\frac{1-u}{1-v}\\
 &\le
 u\frac{u-v}{v}
 +(1-u)\frac{v-u}{1-v}\\
 &=(u-v)
 \left(\frac{u}{v}-\frac{1-u}{1-v}\right)\\
 &=\frac{(u-v)^2}{v(1-v)}.
\end{align*}
Consequently, the conditional KL divergence
of a single return observation is at most
\[
 \frac{4R^{2H}}{3/16}
 =\frac{64}{3}R^{2H}.
\]

Let $\mathbb P_+$ and $\mathbb P_-$ denote
the laws of the complete adaptive transcripts,
including the learner's internal randomness.
Let $\mathcal F_{q-1}$ denote the transcript before
query $q$, including the learner's internal random
seed, and let $x^{(q)}$ be the selected query policy.
Conditional on the same transcript, the learner
selects the same policy under both models.
Thus the query-selection rule contributes no
additional KL divergence.

More explicitly, let $\xi$ denote the learner's
internal random seed, and let $Y^{(q)}$
denote the sampled return from query $q$.
Conditional on $\xi$ and the previous returns,
the selected query policy is determined by
the learner's decision rule.

Writing $Y^{(<q)}$ for the previous returns,
the conditional likelihood of a complete
return sequence under model $M_\sigma$ is
\begin{align*}
 &\mathbb P_\sigma
 (Y^{(1)}=y_1,\ldots,
 Y^{(N_{\mathrm q})}=y_{N_{\mathrm q}}\mid\xi)\\
 &=
 \prod_{q=1}^{N_{\mathrm q}}
 \mathbb P_\sigma
 (Y^{(q)}=y_q\mid\xi,Y^{(<q)}=y_{<q})\\
 &=
 \prod_{q=1}^{N_{\mathrm q}}
 J_\sigma(x^{(q)})^{y_q}
 [1-J_\sigma(x^{(q)})]^{1-y_q}.
\end{align*}
Here the last equality uses independent
environment randomness across episodes,
conditional on the selected query policies.

Since the random seed has the same distribution
under both models, the transcript log-likelihood
ratio is
\begin{align*}
 \log\frac{d\mathbb P_+}{d\mathbb P_-}
 =\sum_{q=1}^{N_{\mathrm q}}
 \Bigg[
 &Y^{(q)}
 \log\frac{J_+(x^{(q)})}{J_-(x^{(q)})}\\
 &+(1-Y^{(q)})
 \log\frac{1-J_+(x^{(q)})}
 {1-J_-(x^{(q)})}
 \Bigg].
\end{align*}
Taking conditional expectations under
$\mathbb P_+$ converts each summand into
the KL divergence between the corresponding
conditional Bernoulli distributions.

By the chain rule for relative entropy under adaptive sampling \citep{kaufmann2016complexity},
\begin{align*}
 &\mathrm{KL}(\mathbb P_+\Vert\mathbb P_-)\\
 &=\sum_{q=1}^{N_{\mathrm q}}
 \E_+\Big[
 \mathrm{KL}\big(
 \operatorname{Bern}(J_+(x^{(q)}))
 \,\Vert\\[-2pt]
 &\hspace{36mm}
 \operatorname{Bern}(J_-(x^{(q)}))
 \big)\Big]\\
 &\le\sum_{q=1}^{N_{\mathrm q}}
 \frac{64}{3}R^{2H}\\
 &=\frac{64}{3}N_{\mathrm q}R^{2H},
\end{align*}
where each conditional divergence is evaluated
at the query policy determined by $\mathcal F_{q-1}$.
Pinsker's inequality \citep{tsybakov2009introduction} then implies
\[
 \mathrm{TV}(\mathbb P_+,\mathbb P_-)
 \le
 \sqrt{\frac{32N_{\mathrm q}}{3}}R^H.
\]

Define
$L_\sigma(x)=J_\sigma^*-J_\sigma(x)$
and
$\mathfrak b_H=\frac14(1-1/H)^{H-2}$,
as in the proof of Theorem~\ref{thm:separation}.
The proof of Theorem~\ref{thm:separation} establishes
\[
 L_+(x)+L_-(x)\ge2\mathfrak b_H
 \qquad\text{for every }x\in\mathcal X.
\]
Let $\lambda=\mathbb P_++\mathbb P_-$ and
$f_\sigma=d\mathbb P_\sigma/d\lambda$.
The final policy is a measurable function of the
complete transcript. Moreover,
\begin{align*}
 \int\min\{f_+,f_-\}\,d\lambda
 &=\frac12\int
 (f_++f_--|f_+-f_-|)\,d\lambda\\
 &=1-\mathrm{TV}(\mathbb P_+,\mathbb P_-).
\end{align*}
Because the learner's output $\widehat x$
is determined by the complete transcript,
both model-specific regret functions can
be evaluated on the same transcript space.
By the Radon--Nikodym representation,
\begin{align*}
 &\E_+[L_+(\widehat x)]
 +\E_-[L_-(\widehat x)]\\
 &=
 \int L_+(\widehat x)f_+\,d\lambda
 +\int L_-(\widehat x)f_-\,d\lambda\\
 &=
 \int
 \big[
 L_+(\widehat x)f_+
 +L_-(\widehat x)f_-
 \big]\,d\lambda\\
 &\ge
 \int
 \big[L_+(\widehat x)+L_-(\widehat x)\big]
 \min\{f_+,f_-\}\,d\lambda\\
 &\ge
 2\mathfrak b_H
 \int\min\{f_+,f_-\}\,d\lambda\\
 &=
 2\mathfrak b_H
 [1-\mathrm{TV}(\mathbb P_+,\mathbb P_-)].
\end{align*}
The first inequality uses the nonnegativity
of both regrets, and the second uses the
pointwise two-model regret lower bound.
Since the maximum of two numbers is at least
their arithmetic mean,
\begin{align*}
 &\max_{\sigma\in\{+,-\}}
 \E_\sigma[L_\sigma(\widehat x)]\\
 &\ge
 \frac12\left(
 \E_+[L_+(\widehat x)]
 +\E_-[L_-(\widehat x)]
 \right)\\
 &\ge
 \mathfrak b_H
 [1-\mathrm{TV}(\mathbb P_+,\mathbb P_-)]\\
 &\ge
 \mathfrak b_H
 \left[
 1-\sqrt{\frac{32N_{\mathrm q}}{3}}R^H
 \right].
\end{align*}
The left-hand side is nonnegative. Therefore,
\[
 \max_\sigma\E_\sigma[L_\sigma(\widehat x)]
 \ge
 \mathfrak b_H
 \left[
 1-\sqrt{\frac{32N_{\mathrm q}}{3}}R^H
 \right]_+.
\]
If $N_{\mathrm q}\le(3/128)R^{-2H}$,
the bracket is at least $1/2$.
Since $\mathfrak b_H\ge1/(4e)$, the worst-case expected
regret is at least $1/(8e)$.
The claimed sample-complexity lower bound follows.
\end{proof}


\subsection{Proof of Theorem~\ref{thm:generic}
(Generic Second-Order Sufficiency)}
\label{proof:generic}

\begin{proof}
For the fixed model $M$, each coordinate derivative
$\partial_{ia}J_M(x)$ is a polynomial in the
independent policy coordinates.
Let $\mathcal S$ be the set of positions at which
at least one such derivative is not identically zero.

For each $j\in\mathcal S$, choose a nonbaseline
action $b_j^\dagger$ such that
$\partial_{jb_j^\dagger}J_M$ is not identically
zero as a polynomial.
Define its zero set by
\[
 \mathcal Z_j=
 \left\{
 x\in\operatorname{int}(\mathcal X):
 \partial_{jb_j^\dagger}J_M(x)=0
 \right\}.
\]
Since the zero set of a nonzero polynomial
has Lebesgue measure zero,
each $\mathcal Z_j$ is Lebesgue-null.

Let
\[
 \mathcal Z=
 \bigcup_{j\in\mathcal S}\mathcal Z_j.
\]
Because the number of positions is finite,
$\mathcal Z$ is also Lebesgue-null.
Absolute continuity of the reference-policy
distribution therefore implies
\[
 \Pr(\xzero\in\mathcal Z)=0.
\]

For every reference policy outside $\mathcal Z$
and every $j\in\mathcal S$, we have
\[
 g_{jb_j^\dagger}
 =
 \partial_{jb_j^\dagger}J_M(\xzero)
 \ne0.
\]
Conversely, if $j\notin\mathcal S$, then
$\partial_{jb}J_M$ is identically zero
for every $b>0$, and hence
$g_{jb}=0$ for every nonbaseline action.
Consequently, almost surely,
\[
 j\in\mathcal S
 \quad\Longleftrightarrow\quad
 \exists b>0:\ g_{jb}\ne0.
\]
Fix a reference policy satisfying this property.

If $j\notin\mathcal S$, then $J_M$ is independent
of every policy coordinate at $j$. In particular,
all mixed derivatives involving such a coordinate
vanish identically.

For every $j\in\mathcal S$, choose $b_j$ as in
Eq.~\eqref{eq:generic_completion}.
By Eq.~\eqref{eq:normalized_factor},
\[
 W_{ia,j}=\frac{B_{ia,jb_j}}{g_{jb_j}}
 \qquad(t_i<t_j).
\]
Hence all incoming influence entries to
$\mathcal S$ are identified by the second-order jet.
Moreover, whenever $i\notin\mathcal S$,
the derivative $\partial_{ia}J_M$ is
identically zero for every $a>0$. Hence
\begin{align*}
 B_{ia,jb_j}
 &=
 \partial_{jb_j}
 \big(\partial_{ia}J_M\big)(\xzero)\\
 &=0.
\end{align*}
For $j\in\mathcal S$, we have selected
$b_j$ so that $g_{jb_j}\ne0$.
The normalized factorization therefore implies
\begin{align*}
 0=B_{ia,jb_j}
 &=W_{ia,j}g_{jb_j},\\
 W_{ia,j}
 &=\frac{B_{ia,jb_j}}{g_{jb_j}}\\
 &=0.
\end{align*}
Thus there is no nonzero directed influence
from a position outside $\mathcal S$ into
a later position in $\mathcal S$.

Now consider any model $\widetilde M$ having the
same second-order jet. Its gradients and all
incoming influence entries to $\mathcal S$ agree
with those of $M$. In particular, it also has
no nonzero influence edge from the complement
of $\mathcal S$ into $\mathcal S$.

By Eq.~\eqref{eq:normalized_factor}, a nonzero
ordered derivative in either model must terminate
at a position in $\mathcal S$. If its chain
contains any position outside $\mathcal S$,
there must be an edge entering $\mathcal S$
from its complement, whose influence is zero.
Thus every nonzero derivative consists entirely
of positions in $\mathcal S$.

For every ordered chain entirely contained
in $\mathcal S$, equality of the first- and
second-order observations gives
\begin{align*}
 C_{i_1a_1,\ldots,i_la_l}^M
 &=
 \left(
 \prod_{u=1}^{l-1}
 W_{i_ua_u,i_{u+1}}^M
 \right)g_{i_la_l}^M\\
 &=
 \left(
 \prod_{u=1}^{l-1}
 W_{i_ua_u,i_{u+1}}^{\widetilde M}
 \right)g_{i_la_l}^{\widetilde M}\\
 &=
 C_{i_1a_1,\ldots,i_la_l}^{\widetilde M}.
\end{align*}
For any ordered chain not entirely contained
in $\mathcal S$, either its endpoint gradient
is zero or at least one of its influence
factors is zero in both models. Its coefficient
therefore vanishes in both models.

Thus every ordered derivative agrees between
the two models. The remaining derivatives
vanish by Theorem~\ref{thm:factor}.
Since both objectives have degree at most $H$,
their Taylor expansions around $\xzero$
are finite and exact. Equality of their
reference returns and all derivative
coefficients consequently implies
\[
 J_M(x)=J_{\widetilde M}(x)
 \qquad\text{for every }x\in\mathcal X.
\]

The same argument shows that setting incoming
influence entries to zero at positions outside
$\mathcal S$ cannot change any nonzero derivative.
Therefore the completion $\overline W$ in
Eq.~\eqref{eq:generic_completion} reproduces
the complete objective, proving almost-sure
second-order sufficiency.
\end{proof}

\subsection{Proof of Proposition~\ref{prop:common}
(Common Optimum)}
\label{proof:common}

\begin{proof}
For any finite-horizon model $\widetilde M$,
a policy is optimal at every time--state position
if and only if its action distribution at each
position is supported on
$\mathcal A_i^*(\widetilde M)$.
Necessity follows from Bellman optimality,
and sufficiency follows by backward induction.

A common all-state optimal policy must therefore
have nonempty support contained in
\[
 \bigcap_{\widetilde M\in\C_k(M)}
 \mathcal A_i^*(\widetilde M)
\]
at every position. Conversely, choosing any action
from each of these intersections yields a common
deterministic all-state optimal policy.

For the regret characterization, define
\[
 F(x)=\sup_{\widetilde M\in\C_k(M)}
 [J_{\widetilde M}^*-J_{\widetilde M}(x)].
\]
Each model-specific regret is continuous in $x$.
Their supremum is lower semicontinuous, so $F$
attains its minimum on the compact policy space
$\mathcal X$.
Hence $\reg_k(M)=0$ if and only if a common
initial-distribution optimal policy exists.

For any model $\widetilde M$, let
$d_{\widetilde M}^x$ denote visitation
under $x$, and let $\widetilde P^x$
and $\widetilde r^x$ denote its policy-dependent
transition matrix and expected immediate
reward vector.

The value function under $x$ satisfies
\[
 V_{\widetilde M}^x
 =
 \widetilde r^x+\widetilde P^x
 V_{\widetilde M}^x.
\]
Consequently,
\begin{align*}
 &(I-\widetilde P^x)
 (V_{\widetilde M}^*-V_{\widetilde M}^x)\\
 &=
 V_{\widetilde M}^*-\widetilde P^x
 V_{\widetilde M}^*
 -(I-\widetilde P^x)V_{\widetilde M}^x\\
 &=
 V_{\widetilde M}^*
 -\widetilde r^x
 -\widetilde P^xV_{\widetilde M}^*.
\end{align*}
At each position $i$, the last vector has
component
\begin{align*}
 &V_{\widetilde M}^*(i)
 -\widetilde r^x_i
 -(\widetilde P^xV_{\widetilde M}^*)_i\\
 &=
 V_{\widetilde M}^*(i)
 -
 \sum_{a\in\mathcal A}x_{ia}
 Q_{\widetilde M}^*(i,a)\\
 &=
 \sum_{a\in\mathcal A}x_{ia}
 [V_{\widetilde M}^*(i)
 -Q_{\widetilde M}^*(i,a)].
\end{align*}

Multiplying the vector identity by
$\rho^\top(I-\widetilde P^x)^{-1}$,
and using
\[
 (d_{\widetilde M}^x)^\top
 =\rho^\top(I-\widetilde P^x)^{-1},
\]
gives
\begin{align*}
 &J_{\widetilde M}^*-J_{\widetilde M}(x)\\
 &=
 \rho^\top
 (V_{\widetilde M}^*-V_{\widetilde M}^x)\\
 &=
 \sum_i d_{\widetilde M,i}^x
 \sum_{a\in\mathcal A}x_{ia}
 [V_{\widetilde M}^*(i)
 -Q_{\widetilde M}^*(i,a)].
\end{align*}
Every summand is nonnegative.
Under the stated positive-visitation condition,
zero regret requires that every action assigned
positive probability be optimal at its position.
Thus initial-distribution optimality is equivalent
to all-state optimality under this condition.
The claimed equivalence follows.
\end{proof}


\subsection{Proof of Theorem~\ref{thm:unstable}
(Uniform Instability)}
\label{proof:unstable}

\begin{proof}
Consider the three-layer construction in
Appendix~\ref{app:chain}. Both models have the same
uniform reference policy and reference transition
matrix. Their reference visitation equals $1$
at the initial position and $1/2$ at each position
in the subsequent layers. Thus the minimum
reference state--action probability is $1/4$.

Under the uniform reference policy, the
terminal state values satisfy
\begin{align*}
 V^0(3,\mathrm G)
 &=\frac12\cdot0+\frac12\cdot1
 =\frac12,\\
 V^0(3,\mathrm B)
 &=\frac12\left(\frac12-\frac\eta2\right)
 +\frac12\left(\frac12+\frac\eta2\right)\\
 &=\frac12.
\end{align*}
Because the terminal values coincide, every
intermediate state has the same expected
continuation value, independently of its
action-conditioned transition law. Thus
\[
 V^0(2,s)=\frac\eta2+\frac12
 \qquad(s\in\{\mathrm G,\mathrm B\}).
\]
The initial reference return in either model is
\begin{align*}
 J_\sigma(\xzero)
 &=\frac\eta2+
 \frac12V^0(2,\mathrm G)
 +\frac12V^0(2,\mathrm B)\\
 &=\frac12+\eta.
\end{align*}

The reference action contrasts at the
initial position satisfy
\begin{align*}
 A^{M_\pm}_{1,1}
 &=\eta\pm
 [V^0(2,\mathrm G)-V^0(2,\mathrm B)]\\
 &=\eta.
\end{align*}
At either intermediate state, the difference
between the continuation values induced by
the two actions is zero, so
\[
 A_{(2,s),1}=\eta.
\]
At the terminal positions, the contrasts are
the differences in immediate rewards:
\begin{align*}
 A_{(3,\mathrm G),1}&=1-0=1,\\
 A_{(3,\mathrm B),1}
 &=\left(\frac12+\frac\eta2\right)
 -\left(\frac12-\frac\eta2\right)\\
 &=\eta.
\end{align*}
Applying Eq.~\eqref{eq:gradient}, together
with the common reference visitations, gives
\begin{align*}
 g_{1,1}&=\eta,\\
 g_{(2,s),1}&=\frac\eta2,\\
 g_{(3,\mathrm G),1}&=\frac12,\\
 g_{(3,\mathrm B),1}&=\frac\eta2.
\end{align*}
Since $\eta>0$, every gradient component
is strictly positive, and the two models
have identical reference returns and gradients.

To derive the return difference, consider the
common continuation value $V^x$ at layers
$2$ and $3$ under an arbitrary policy $x$.
The terminal values are
\begin{align*}
 V^x(3,\mathrm G)
 &=x_{(3,\mathrm G),1},\\
 V^x(3,\mathrm B)
 &=\frac12+
 \eta(x_{(3,\mathrm B),1}-1/2).
\end{align*}
Hence
\[
 V^x(3,\mathrm G)-V^x(3,\mathrm B)
 =
 \delta_{(3,\mathrm G),1}
 -\eta\delta_{(3,\mathrm B),1}.
\]

The intermediate state values satisfy
\begin{align*}
 V^x(2,\mathrm G)
 &=
 \eta x_{(2,\mathrm G),1}\\
 &\quad+
 x_{(2,\mathrm G),1}V^x(3,\mathrm G)\\
 &\quad+
 (1-x_{(2,\mathrm G),1})V^x(3,\mathrm B),\\
 V^x(2,\mathrm B)
 &=
 \eta x_{(2,\mathrm B),1}\\
 &\quad+\frac12V^x(3,\mathrm G)
 +\frac12V^x(3,\mathrm B).
\end{align*}
Subtracting yields
\begin{align*}
 &V^x(2,\mathrm G)-V^x(2,\mathrm B)\\
 &=
 \eta(x_{(2,\mathrm G),1}
 -x_{(2,\mathrm B),1})\\
 &\quad+
 (x_{(2,\mathrm G),1}-1/2)
 [V^x(3,\mathrm G)-V^x(3,\mathrm B)].
\end{align*}

Since the two models have swapped initial
action-conditioned transitions, their return
difference is
\begin{align*}
 J_+(x)-J_-(x)
 &=
 (2x_{1,1}-1)
 [V^x(2,\mathrm G)-V^x(2,\mathrm B)].
\end{align*}

Writing the return difference given in
Appendix~\ref{app:chain} in policy deviations yields
\begin{align*}
 J_+-J_-
 =2\delta_{1,1}\big[
 &\eta(\delta_{(2,\mathrm G),1}
       -\delta_{(2,\mathrm B),1})\\
 &+\delta_{(2,\mathrm G),1}
   (\delta_{(3,\mathrm G),1}
   -\eta\delta_{(3,\mathrm B),1})
 \big].
\end{align*}
Taking the mixed derivative with respect
to the initial action probability and the
intermediate good-state action probability
gives
\begin{align*}
 &(B_+-B_-)_{1,1;\,(2,\mathrm G),1}\\
 &=
 \left.
 \partial_{1,1}\partial_{(2,\mathrm G),1}
 (J_+-J_-)
 \right|_{x=\xzero}\\
 &=
 \left.
 2\big[
 \eta+\delta_{(3,\mathrm G),1}
 -\eta\delta_{(3,\mathrm B),1}
 \big]
 \right|_{x=\xzero}\\
 &=2\eta.
\end{align*}
Similarly,
\begin{align*}
 &(B_+-B_-)_{1,1;\,(2,\mathrm B),1}\\
 &=
 \left.
 \partial_{1,1}\partial_{(2,\mathrm B),1}
 (J_+-J_-)
 \right|_{x=\xzero}\\
 &=-2\eta.
\end{align*}
All other Hessian differences vanish at
$\xzero$, except for the corresponding
symmetric entries, because the remaining
terms are cubic in the policy deviations.
Therefore,
\[
 \norm{B_+-B_-}_{\max}=2\eta.
\]

At the terminal layer, action $1$ is uniquely
optimal at both states because their immediate
reward contrasts are strictly positive.
Their optimal values are
\[
 V^*(3,\mathrm G)=1,
 \qquad
 V^*(3,\mathrm B)=\frac12+\frac\eta2.
\]
At the intermediate good state, the optimal
continuation action contrast is
\begin{align*}
 A^*_{(2,\mathrm G),1}
 &=\eta+
 V^*(3,\mathrm G)-V^*(3,\mathrm B)\\
 &=\eta+\frac{1-\eta}{2}>0.
\end{align*}
At the intermediate bad state, both actions
have the same transition distribution, so
\[
 A^*_{(2,\mathrm B),1}=\eta>0.
\]
Thus action $1$ is uniquely optimal at every
terminal and intermediate position in both
models.

Using these optimal actions gives
\begin{align*}
 V^*(2,\mathrm G)
 &=\eta+V^*(3,\mathrm G)
 =\eta+1,\\
 V^*(2,\mathrm B)
 &=\eta+\frac12V^*(3,\mathrm G)
 +\frac12V^*(3,\mathrm B)\\
 &=\eta+\frac34+\frac\eta4.
\end{align*}
Consequently,
\begin{align*}
 C_\eta
 &=
 V^*(2,\mathrm G)-V^*(2,\mathrm B)\\
 &=
 (\eta+1)
 -\left(\eta+\frac34+\frac\eta4\right)\\
 &=\frac{1-\eta}{4}.
\end{align*}
The two initial action contrasts are respectively
$\eta+C_\eta$ and $\eta-C_\eta$.
Since $\eta<1/5$, we have $C_\eta>\eta$,
so the preferred initial actions are opposite.

For any policy with initial action-1 probability
$q$, replacing its continuation by the common
optimal continuation weakly improves its return
under both models. Thus its regrets are at least
\[
 (C_\eta+\eta)(1-q),
 \qquad
 (C_\eta-\eta)q,
\]
respectively, with equality for the common optimal
continuation. The first regret expression is strictly
decreasing in $q$, whereas the second is
strictly increasing in $q$.
Because $C_\eta>\eta>0$, their intersection
lies in $(0,1)$ and minimizes their maximum.
Solving the equality gives
\begin{align*}
 (C_\eta+\eta)(1-q^*)
 &=(C_\eta-\eta)q^*,\\
 C_\eta+\eta
 &=\big[(C_\eta+\eta)
 +(C_\eta-\eta)\big]q^*,\\
 &=2C_\eta q^*.
\end{align*}
Hence
\[
 q^*=\frac{C_\eta+\eta}{2C_\eta}.
\]
Substituting this value into either regret
expression yields
\begin{align*}
 (C_\eta+\eta)(1-q^*)
 &=
 (C_\eta+\eta)
 \left(1-\frac{C_\eta+\eta}{2C_\eta}\right)\\
 &=
 \frac{(C_\eta+\eta)(C_\eta-\eta)}
 {2C_\eta}\\
 &=\frac{C_\eta^2-\eta^2}{2C_\eta}.
\end{align*}
The resulting minimax regret equals
\begin{align*}
 \frac{C_\eta^2-\eta^2}{2C_\eta}
 &=
 \frac{C_\eta-\eta}{2}
 \left(1+\frac{\eta}{C_\eta}\right)\\
 &\ge\frac{C_\eta-\eta}{2}
 =\frac{1-5\eta}{8}.
\end{align*}
For randomized policies, the same lower bounds
hold with $q$ replaced by its expectation,
so randomization cannot reduce the minimax value.
\end{proof}

\subsection{Proof of Theorem~\ref{thm:stable}
(Stable Decision Reconstruction)}
\label{proof:stable}

\begin{proof}
For any feasible policy $x$, define
$G^x=(I-P^x)^{-1}$.
Since $P^x$ is substochastic and strictly
time-forward, $\norm{P^x}_\infty\le1$ and
$(P^x)^H=0$. Therefore,
\[
 \norm{G^x}_\infty
 \le\sum_{l=0}^{H-1}\norm{(P^x)^l}_\infty
 \le H.
\]
Each row of $D$ is the difference between two
transition probability vectors, so
\[
 \norm{D}_\infty
 \le\max_{i,a>0}\sum_j
 [P(j\mid i,a)+P(j\mid i,0)]
 \le2.
\]
Similarly, since both $x_i$ and $x_i^0$ are
probability distributions,
\[
 \norm{\Delta_x}_\infty
 =\max_i\sum_{a>0}|x_{ia}-x^0_{ia}|
 \le2.
\]
Using the definitions of $G^0$ and $G^x$,
we have
\begin{align*}
 G^x-G^0
 &=
 G^0(I-P^0)G^x
 -G^0(I-P^x)G^x\\
 &=
 G^0[(I-P^0)-(I-P^x)]G^x\\
 &=
 G^0(P^x-P^0)G^x\\
 &=
 G^0\Delta_xDG^x.
\end{align*}
Since $K=DG^0$, direct matrix multiplication
gives
\begin{align*}
 &(I-K\Delta_x)(I+DG^x\Delta_x)\\
 &=
 (I-DG^0\Delta_x)(I+DG^x\Delta_x)\\
 &=
 I+DG^x\Delta_x-DG^0\Delta_x\\
 &\quad-DG^0\Delta_xDG^x\Delta_x\\
 &=
 I+D(G^x-G^0)\Delta_x\\
 &\quad-DG^0\Delta_xDG^x\Delta_x\\
 &=
 I+D(G^x-G^0-G^0\Delta_xDG^x)\Delta_x\\
 &=I.
\end{align*}
Since these matrices are square, it follows that
\[
 (I-K\Delta_x)^{-1}
 =I+DG^x\Delta_x.
\]
Taking the induced infinity norm and applying
the triangle inequality and submultiplicativity
gives
\begin{align*}
 \norm{(I-K\Delta_x)^{-1}}_\infty
 &\le
 \norm{I}_\infty+
 \norm{DG^x\Delta_x}_\infty\\
 &\le
 1+\norm{D}_\infty
 \norm{G^x}_\infty
 \norm{\Delta_x}_\infty\\
 &\le1+2H\cdot2\\
 &=1+4H.
\end{align*}
Therefore,
\begin{equation}
 \norm{(I-K\Delta_x)^{-1}}_\infty
 \le C_H,\qquad C_H=1+4H.
 \label{eq:proof_resolvent_bound}
\end{equation}

Both $K\Delta_x$ and $\widehat K\Delta_x$
are strictly time-forward, so their corresponding
resolvents exist. To derive the inverse
perturbation identity, observe that
\begin{align*}
 &(I-\widehat K\Delta_x)^{-1}
 -(I-K\Delta_x)^{-1}\\
 &=
 (I-K\Delta_x)^{-1}
 (I-K\Delta_x)
 (I-\widehat K\Delta_x)^{-1}\\
 &\quad-
 (I-K\Delta_x)^{-1}
 (I-\widehat K\Delta_x)
 (I-\widehat K\Delta_x)^{-1}\\
 &=
 (I-K\Delta_x)^{-1}
 \big[(I-K\Delta_x)
 -(I-\widehat K\Delta_x)\big]\\
 &\qquad\cdot
 (I-\widehat K\Delta_x)^{-1}\\
 &=
 (I-K\Delta_x)^{-1}
 (\widehat K-K)\Delta_x
 (I-\widehat K\Delta_x)^{-1}.
\end{align*}
Rearranging gives
\begin{align*}
 &(I-\widehat K\Delta_x)^{-1}\\
 &=
 (I-K\Delta_x)^{-1}\\
 &\quad+
 (I-K\Delta_x)^{-1}
 (\widehat K-K)\Delta_x
 (I-\widehat K\Delta_x)^{-1}.
\end{align*}
Taking induced infinity norms and using
$\norm{\Delta_x}_\infty\le2$ yields
\begin{align*}
 &\norm{(I-\widehat K\Delta_x)^{-1}}_\infty\\
 &\le C_H+
 2C_H\epsilon_K
 \norm{(I-\widehat K\Delta_x)^{-1}}_\infty.
\end{align*}
Since $2C_H\epsilon_K\le1/2$, rearranging gives
\[
 \norm{(I-\widehat K\Delta_x)^{-1}}_\infty
 \le\frac{C_H}{1-2C_H\epsilon_K}
 \le2C_H.
\]

Let $\widehat h$ denote the contrasts reconstructed
by Algorithm~\ref{alg:dr}.
The estimated and true contrasts satisfy
\[
 \begin{aligned}
 \widehat h
 &=\widehat A+\widehat K\Delta_{\widehat x}\widehat h,\\
 A^{\widehat x}
 &=A+K\Delta_{\widehat x}A^{\widehat x}.
 \end{aligned}
\]
Subtracting the two contrast recursions gives
\begin{align*}
 \widehat h-A^{\widehat x}
 &=
 \widehat A-A
 +\widehat K\Delta_{\widehat x}\widehat h
 -K\Delta_{\widehat x}A^{\widehat x}\\
 &=
 \widehat A-A
 +\widehat K\Delta_{\widehat x}\widehat h\\
 &\quad-
 \widehat K\Delta_{\widehat x}A^{\widehat x}
 +\widehat K\Delta_{\widehat x}A^{\widehat x}\\
 &\quad-K\Delta_{\widehat x}A^{\widehat x}\\
 &=
 \widehat A-A
 +\widehat K\Delta_{\widehat x}
 (\widehat h-A^{\widehat x})\\
 &\quad+
 (\widehat K-K)\Delta_{\widehat x}
 A^{\widehat x}.
\end{align*}
Moving the term involving the contrast error
to the left-hand side yields
\begin{align*}
 &(I-\widehat K\Delta_{\widehat x})
 (\widehat h-A^{\widehat x})\\
 &=
 (\widehat A-A)
 +(\widehat K-K)\Delta_{\widehat x}
 A^{\widehat x}.
\end{align*}
Multiplying by the inverse gives
\begin{align*}
 \widehat h-A^{\widehat x}
 &=
 (I-\widehat K\Delta_{\widehat x})^{-1}\\
 &\quad\cdot
 \big[
 (\widehat A-A)
 +(\widehat K-K)\Delta_{\widehat x}
 A^{\widehat x}
 \big].
\end{align*}

Since task rewards lie in $[0,1]$,
\[
 0\le Q^{\widehat x}(i,a)
 \le H-t_i+1\le H.
\]
Therefore,
\begin{align*}
 |A^{\widehat x}_{ia}|
 &=
 |Q^{\widehat x}(i,a)
 -Q^{\widehat x}(i,0)|\\
 &\le H,
\end{align*}
which implies
$\norm{A^{\widehat x}}_\infty\le H$.

Using the inverse bound established above,
we obtain
\begin{align*}
 &\norm{\widehat h-A^{\widehat x}}_\infty\\
 &\le
 \norm{(I-\widehat K\Delta_{\widehat x})^{-1}}_\infty\\
 &\quad\cdot
 \Big[
 \norm{\widehat A-A}_\infty
 +\norm{\widehat K-K}_\infty
 \norm{\Delta_{\widehat x}}_\infty
 \norm{A^{\widehat x}}_\infty
 \Big]\\
 &\le
 2C_H(\epsilon_A+\epsilon_K\cdot2\cdot H)\\
 &=2C_H(\epsilon_A+2H\epsilon_K).
\end{align*}

Extend both contrast vectors to the baseline
action by assigning it value zero.
Let $b_i$ be an action maximizing
$A^{\widehat x}_{ia}$ at position $i$, and let
$\widehat a_i$ be the action selected by
Algorithm~\ref{alg:dr}. Since
$\widehat h_{i\widehat a_i}\ge\widehat h_{ib_i}$,
we have
\begin{align*}
 &A^{\widehat x}_{ib_i}
 -A^{\widehat x}_{i\widehat a_i}\\
 &=
 (A^{\widehat x}_{ib_i}-\widehat h_{ib_i})
 +(\widehat h_{ib_i}-\widehat h_{i\widehat a_i})\\
 &\qquad+
 (\widehat h_{i\widehat a_i}
 -A^{\widehat x}_{i\widehat a_i})\\
 &\le
 2\norm{\widehat h-A^{\widehat x}}_\infty.
\end{align*}
Subtracting the common baseline action value
does not change action differences. Hence
\[
 \max_a Q^{\widehat x}(i,a)
 -V^{\widehat x}(i)
 \le2\norm{\widehat h-A^{\widehat x}}_\infty.
\]
The same local optimality-gap bound holds
for any policy whose action distribution is
supported on the maximizers of $\widehat h$.
Indeed, for every action $a$ in this support,
the preceding argument gives
\[
 \max_b Q^{\widehat x}(i,b)
 -Q^{\widehat x}(i,a)
 \le2\norm{\widehat h-A^{\widehat x}}_\infty.
\]
Averaging over $\widehat x_i$ yields
\begin{align*}
 &\max_b Q^{\widehat x}(i,b)
 -V^{\widehat x}(i)\\
 &=
 \sum_{a\in\mathcal A}\widehat x_{ia}
 [\max_bQ^{\widehat x}(i,b)
 -Q^{\widehat x}(i,a)]\\
 &\le2\norm{\widehat h-A^{\widehat x}}_\infty.
\end{align*}

Let $x^*$ be an optimal policy, with
transition matrix $P^{x^*}$ and expected
immediate reward vector $r^{x^*}$.
Its Bellman equation gives
\begin{align*}
 &(I-P^{x^*})(V^*-V^{\widehat x})\\
 &=
 (I-P^{x^*})V^*
 -(I-P^{x^*})V^{\widehat x}\\
 &=
 r^{x^*}+P^{x^*}V^{\widehat x}
 -V^{\widehat x}.
\end{align*}
At each position $i$, the right-hand side
has component
\begin{align*}
 &r_i^{x^*}
 +(P^{x^*}V^{\widehat x})_i
 -V^{\widehat x}(i)\\
 &=
 \sum_{a\in\mathcal A}x^*_{ia}
 [Q^{\widehat x}(i,a)-V^{\widehat x}(i)].
\end{align*}
Multiplying by $\rho^\top(I-P^{x^*})^{-1}$
and writing
\[
 (d^{x^*})^\top
 =\rho^\top(I-P^{x^*})^{-1},
\]
we obtain the performance difference representation
\citep{kakade2002approximately}
\begin{align*}
 J^*-J(\widehat x)
 &=\sum_i d_i^{x^*}
 \sum_{a\in\mathcal A}x^*_{ia}
 [Q^{\widehat x}(i,a)-V^{\widehat x}(i)]\\
 &\le\sum_i d_i^{x^*}
 [\max_aQ^{\widehat x}(i,a)-V^{\widehat x}(i)]\\
 &\le2\norm{\widehat h-A^{\widehat x}}_\infty
 \sum_i d_i^{x^*}.
\end{align*}
Since $\sum_i d_i^{x^*}\le H$, it follows that
\begin{equation}
 J^*-J(\widehat x)
 \le2H\norm{\widehat h-A^{\widehat x}}_\infty.
 \label{eq:proof_greedy_gap}
\end{equation}
Substituting the contrast error bound proves
\[
 J^*-J(\widehat x)
 \le4HC_H(\epsilon_A+2H\epsilon_K).
\]
\end{proof}

\subsection{Proof of Corollary~\ref{cor:probe_stable}
(Stability of Probe-Based Observation)}
\label{proof:probe_stable}

\begin{proof}
The assumption $e_d\le d_{\min}/2$ ensures
$\widehat d_i\ge d_{\min}/2>0$ for every $i$.
Using the recovery formula for $\widehat A$
and the identity $g_{ia}=d_iA_{ia}$, we obtain
\begin{align*}
 \widehat A_{ia}-A_{ia}
 &=
 \frac{\widehat g_{ia}}{\widehat d_i}
 -A_{ia}\\
 &=
 \frac{\widehat g_{ia}
 -\widehat d_i A_{ia}}{\widehat d_i}\\
 &=
 \frac{
 (\widehat g_{ia}-g_{ia})
 -A_{ia}(\widehat d_i-d_i)}
 {\widehat d_i}.
\end{align*}
Since $\widehat d_i\ge d_{\min}/2$,
taking absolute values yields
\begin{align*}
 |\widehat A_{ia}-A_{ia}|
 &\le
 \frac{
 |\widehat g_{ia}-g_{ia}|
 +|A_{ia}||\widehat d_i-d_i|}
 {\widehat d_i}\\
 &\le
 \frac{2}{d_{\min}}(e_g+He_d).
\end{align*}
Taking the maximum over $i,a>0$ gives
\[
 \epsilon_A
 \le\frac{2}{d_{\min}}(e_g+He_d).
\]

Similarly, using $L_{ia,j}=d_iK_{ia,j}$,
\begin{align*}
 \widehat K_{ia,j}-K_{ia,j}
 &=
 \frac{\widehat L_{ia,j}}{\widehat d_i}
 -K_{ia,j}\\
 &=
 \frac{
 (\widehat L_{ia,j}-L_{ia,j})
 -K_{ia,j}(\widehat d_i-d_i)}
 {\widehat d_i}.
\end{align*}
For each fixed $(i,a)$, summing absolute
values over target positions gives
\begin{align*}
 &\sum_j|\widehat K_{ia,j}-K_{ia,j}|\\
 &\le
 \frac1{\widehat d_i}
 \left[
 \sum_j|\widehat L_{ia,j}-L_{ia,j}|
 +|\widehat d_i-d_i|
 \sum_j|K_{ia,j}|
 \right]\\
 &\le
 \frac{2}{d_{\min}}
 \left[e_L+e_d\sum_j|K_{ia,j}|\right].
\end{align*}

By the conditional occupancy definition,
\begin{align*}
 \sum_j|K_{ia,j}|
 &=
 \sum_{t=t_i+1}^{H}
 \sum_{j:t_j=t}
 |p(j\mid i,a)-p(j\mid i,0)|\\
 &\le
 \sum_{t=t_i+1}^{H}
 \sum_{j:t_j=t}
 [p(j\mid i,a)+p(j\mid i,0)]\\
 &\le2(H-t_i)\\
 &\le2(H-1).
\end{align*}
Consequently,
\begin{align*}
 \epsilon_K
 &=
 \max_{i,a>0}
 \sum_j|\widehat K_{ia,j}-K_{ia,j}|\\
 &\le
 \frac{2}{d_{\min}}
 [e_L+2(H-1)e_d].
\end{align*}
The regret guarantee follows directly from
Theorem~\ref{thm:stable} whenever its perturbation
condition holds. Neither bound requires a positive
lower bound on the task contrasts.
\end{proof}

\subsection{Proof of Corollary~\ref{cor:sample}
(Finite-Reference-Sample Consistency)}
\label{proof:sample}

\begin{proof}
Let $N_{ia}$ denote the number of reference
trajectories containing state--action pair $(i,a)$.
Because trajectories are independent and each
time--state position occurs at most once per trajectory,
\[
 N_{ia}\sim\operatorname{Binomial}(N,d_ix^0_{ia}).
\]
Since
\[
 \E[N_{ia}]=Nd_ix^0_{ia}\ge N\mu,
\]
the event $N_{ia}<N\mu/2$ is contained in
the event $N_{ia}<Nd_ix^0_{ia}/2$.
Applying the multiplicative Chernoff bound
gives
\begin{align*}
 \Pr(N_{ia}<N\mu/2)
 &\le
 \Pr\left(
 N_{ia}<\frac12Nd_ix^0_{ia}
 \right)\\
 &\le
 \exp\left(-\frac18Nd_ix^0_{ia}\right)\\
 &\le
 \exp(-N\mu/8).
\end{align*}
Taking a union bound over all state--action
pairs yields
\begin{align*}
 &\Pr\left(
 \exists(i,a):N_{ia}<N\mu/2
 \right)\\
 &\le
 \sum_{i,a\in\mathcal A}
 \Pr(N_{ia}<N\mu/2)\\
 &\le nm\exp(-N\mu/8).
\end{align*}
Thus, with probability at least $1-\alpha/2$,
all counts satisfy $N_{ia}\ge N\mu/2$,
provided
\[
 N\mu\ge8\log(2nm/\alpha).
\]

For each fixed pair $(i,a)$, condition on the
indicators specifying which trajectories contain
that pair. The selected remaining returns are
independent, bounded in $[0,H]$, and have
conditional mean $Q^0(i,a)$.
Likewise, the selected future-visitation indicators
are independent Bernoulli variables with means
$p(j\mid i,a)$.

Applying Hoeffding's inequality \citep{hoeffding1963probability}
conditional on these indicators gives, for every $u>0$,
\[
 \Pr\big(
 |\widehat Q^0(i,a)-Q^0(i,a)|>Hu
 \mid \text{selection indicators}
 \big)
 \le2e^{-2N_{ia}u^2},
\]
and
\[
 \Pr\big(
 |\widehat p(j\mid i,a)-p(j\mid i,a)|>u
 \mid \text{selection indicators}
 \big)
 \le2e^{-2N_{ia}u^2}.
\]
These inequalities hold whenever $N_{ia}>0$.

For each estimate, intersect its deviation event
with the event $N_{ia}\ge N\mu/2$.
Taking expectations over the selection indicators
bounds the probability of this intersection by
$2\exp(-N\mu u^2)$.

There are at most $nm$ return estimates and
$n^2m$ conditional occupancy estimates.
Choosing
\[
 u=
 \sqrt{\frac{\log(4nm(n+1)/\alpha)}{N\mu}}
\]
makes the union of these deviation events have
probability at most
\[
 2nm(n+1)e^{-N\mu u^2}=\frac{\alpha}{2}.
\]
Combining the deviation event with the count
event, whose failure probability is at most
$\alpha/2$, gives a simultaneous event of
probability at least $1-\alpha$ on which
\begin{align*}
 \max_{i,a}
 |\widehat Q^0(i,a)-Q^0(i,a)|
 &\le Hu,\\
 \max_{i,a,j:t_j>t_i}
 |\widehat p(j\mid i,a)-p(j\mid i,a)|
 &\le u.
\end{align*}
Recall that
\[
 u=
 \sqrt{\frac{\log(4nm(n+1)/\alpha)}{N\mu}},
 \qquad
 u_N=
 \sqrt{\frac{\log(n^2m/\alpha)}{N\mu}}.
\]
Since $n+1\le2n$, we have
\begin{align*}
 u^2
 &\le
 \frac{\log(8n^2m/\alpha)}{N\mu}\\
 &=
 \frac{\log(n^2m/\alpha)+\log 8}{N\mu}\\
 &\le4u_N^2,
\end{align*}
where the last inequality follows from
$n^2m/\alpha\ge2$.
Consequently, $u\le2u_N$.

Using Eq.~\eqref{eq:estimators}, the
task-contrast estimation error satisfies
\begin{align*}
 |\widehat A_{ia}-A_{ia}|
 &=
 \Big|
 [\widehat Q^0(i,a)-Q^0(i,a)]\\
 &\qquad-
 [\widehat Q^0(i,0)-Q^0(i,0)]
 \Big|\\
 &\le
 |\widehat Q^0(i,a)-Q^0(i,a)|\\
 &\qquad+
 |\widehat Q^0(i,0)-Q^0(i,0)|\\
 &\le2Hu\\
 &\le4Hu_N.
\end{align*}
Similarly, for every temporally ordered pair,
\begin{align*}
 |\widehat K_{ia,j}-K_{ia,j}|
 &=
 \Big|
 [\widehat p(j\mid i,a)-p(j\mid i,a)]\\
 &\qquad-
 [\widehat p(j\mid i,0)-p(j\mid i,0)]
 \Big|\\
 &\le
 |\widehat p(j\mid i,a)-p(j\mid i,a)|\\
 &\qquad+
 |\widehat p(j\mid i,0)-p(j\mid i,0)|\\
 &\le2u\\
 &\le4u_N.
\end{align*}
For temporally inadmissible entries,
both the true and estimated influences
are zero.

Therefore,
\begin{align*}
 \epsilon_A
 &=
 \max_{i,a>0}|\widehat A_{ia}-A_{ia}|\\
 &\le4Hu_N,\\
 \epsilon_K
 &=
 \max_{i,a>0}
 \sum_j|\widehat K_{ia,j}-K_{ia,j}|\\
 &\le4nu_N.
\end{align*}
In particular,
\[
 \epsilon_A=O(Hu_N),
 \qquad
 \epsilon_K=O(nu_N).
\]
The policy regret guarantee follows from
Theorem~\ref{thm:stable} under its stated
small-perturbation condition.
\end{proof}

\subsection{Proof of Corollary~\ref{cor:sample_separation}
(Observation-Channel Sample Separation)}
\label{proof:sample_separation}

\begin{proof}
The return-only lower bound follows directly from
Theorem~\ref{thm:local_sample}, since expected regret
below $\epsilon<1/(8e)$ requires
$N_{\mathrm q}=\Omega(R^{-2H})$.

For the trajectory-based upper bound, the same
construction satisfies
\[
 n=2H-1,\qquad m=2,\qquad \mu\ge H^{-2}.
\]
Corollary~\ref{cor:sample} therefore gives
\[
 u_N=
 O\left(
 H\sqrt{\frac{\log(H/\alpha)}{N}}
 \right).
\]
With probability at least $1-\alpha$,
\[
 \epsilon_A,\epsilon_K
 =
 O\left(
 H^2\sqrt{\frac{\log(H/\alpha)}{N}}
 \right).
\]
For a sufficiently large absolute constant $c_0$,
the small-perturbation condition
$2C_H\epsilon_K\le1/2$ holds whenever
\[
 N\ge c_0H^6\log(H/\alpha).
\]

Since $C_H=1+4H=O(H)$,
Theorem~\ref{thm:stable} then yields
\begin{align*}
 J^*-J(\widehat x)
 &\le4HC_H(\epsilon_A+2H\epsilon_K)\\
 &=O\left(
 H^2(H^2+2H^3)
 \sqrt{\frac{\log(H/\alpha)}{N}}
 \right)\\
 &=O\left(
 H^5\sqrt{\frac{\log(H/\alpha)}{N}}
 \right).
\end{align*}
Thus a sufficiently large absolute constant $c'$
ensures that
\[
 N\ge
 c'\frac{H^{10}}{\epsilon^2}\log(H/\alpha)
\]
satisfies both the estimation and perturbation
conditions and gives regret at most $\epsilon$.
This proves the claimed exponential-versus-polynomial
separation between the two observation channels.
\end{proof}


\subsection{Proof of Proposition~\ref{prop:neural_exact}
(Exact Neural Realization)}
\label{proof:neural_exact}

\begin{proof}
We first verify the population regression
identity underlying the neural influence
representation.

Let $w_{t,\ell}$ denote the common sampling
probability of the ordered time pair
$(t,\ell)$, where $t<\ell$.
For every temporally ordered triple $(i,a,j)$,
the positive-pair probability is
\[
 p_{\mathrm{pos}}(i,a,j)
 =
 w_{t_i,t_j}d_ix^0_{ia}p(j\mid i,a).
\]
The negative-pair distribution replaces the
conditional future visitation by an independent
reference state marginal. Hence
\[
 p_{\mathrm{neg}}(i,a,j)
 =
 w_{t_i,t_j}d_ix^0_{ia}d_j.
\]
Since all the corresponding reference
probabilities and time-pair sampling
probabilities are positive,
\begin{align*}
 \frac{p_{\mathrm{pos}}(i,a,j)}
 {p_{\mathrm{neg}}(i,a,j)}
 &=
 \frac{
 w_{t_i,t_j}d_ix^0_{ia}p(j\mid i,a)}
 {w_{t_i,t_j}d_ix^0_{ia}d_j}\\
 &=\frac{p(j\mid i,a)}{d_j}\\
 &=\Gamma_{ia,j}.
\end{align*}

Consequently, for any integrable function
$f$ of a temporally ordered triple,
\begin{align*}
 \E_+[f(i,a,j)]
 &=
 \sum_{\substack{i,a,j\\t_i<t_j}}
 p_{\mathrm{pos}}(i,a,j)f(i,a,j)\\
 &=
 \sum_{\substack{i,a,j\\t_i<t_j}}
 p_{\mathrm{neg}}(i,a,j)
 \Gamma_{ia,j}f(i,a,j)\\
 &=
 \E_-[\Gamma_{ia,j}f(i,a,j)].
\end{align*}
Applying this identity with
$f(i,a,j)=\widehat\Gamma_{ia,j}$ gives
\begin{align*}
 \mathcal L_{\mathrm{inf}}
 &=
 \E_-[\widehat\Gamma_{ia,j}^{\,2}]
 -2\E_+[\widehat\Gamma_{ia,j}]\\
 &=
 \E_-\left[
 \widehat\Gamma_{ia,j}^{\,2}
 -2\Gamma_{ia,j}\widehat\Gamma_{ia,j}
 \right]\\
 &=
 \E_-\left[
 (\widehat\Gamma_{ia,j}-\Gamma_{ia,j})^2
 -\Gamma_{ia,j}^{\,2}
 \right]\\
 &=
 \E_-\left[
 (\widehat\Gamma_{ia,j}-\Gamma_{ia,j})^2
 \right]
 -\E_-[\Gamma_{ia,j}^{\,2}].
\end{align*}
The final term is independent of the embedding
parameters $\theta,\nu$. This establishes
Eq.~\eqref{eq:neural_ratio_identity}.
Under the assumed exact embedding representation,
Eq.~\eqref{eq:occupancy_ratio} gives
\[
 \begin{aligned}
 K_{ia,j}
 &=d_j(\Gamma_{ia,j}-\Gamma_{i0,j})\\
 &=d_j[u_\theta(i,a)-u_\theta(i,0)]^\top
 v_\nu(j)
 \end{aligned}
\]
for every temporally ordered pair.

Replacing the empirical reference average
in Eq.~\eqref{eq:neural_context_update}
by its population expectation gives
\begin{align*}
 c_{t-1}-c_t
 &=
 \E_{i_t\sim\xzero}
 [v_\nu(i_t)\widehat z_{i_t}]\\
 &=
 \sum_{j:t_j=t}
 \Pr_{\xzero}(i_t=j)
 v_\nu(j)\widehat z_j\\
 &=
 \sum_{j:t_j=t}
 d_jv_\nu(j)\widehat z_j.
\end{align*}
The last equality uses the fact that a
time--state position occurs at most once
along a finite-horizon trajectory.

Summing the population updates from layer
$t+1$ through layer $H$ yields
\begin{align*}
 c_t-c_H
 &=
 \sum_{\ell=t+1}^{H}
 (c_{\ell-1}-c_\ell)\\
 &=
 \sum_{\ell=t+1}^{H}
 \sum_{j:t_j=\ell}
 d_jv_\nu(j)\widehat z_j\\
 &=
 \sum_{j:t_j>t}
 d_jv_\nu(j)\widehat z_j.
\end{align*}
Since $c_H=0$, we conclude that
\[
 c_t
 =
 \sum_{j:t_j>t}
 d_jv_\nu(j)\widehat z_j.
\]
Substitution into Eq.~\eqref{eq:neural_backward},
together with $\widehat A=A$, yields
\[
 \begin{aligned}
 \widehat h_{ia}
 &=A_{ia}+
 [u_\theta(i,a)-u_\theta(i,0)]^\top c_{t_i}\\
 &=A_{ia}+
 \sum_{j:t_j>t_i}K_{ia,j}\widehat z_j.
 \end{aligned}
\]
Moreover, because $\widehat x_i$ is a point
mass at the selected greedy action
$\widehat a_i$,
\begin{align*}
 \widehat z_i
 &=
 \widehat h_{i\widehat a_i}
 -\sum_{a\in\mathcal A}
 x^0_{ia}\widehat h_{ia}\\
 &=
 \sum_{a\in\mathcal A}
 \widehat x_{ia}\widehat h_{ia}
 -\sum_{a\in\mathcal A}
 x^0_{ia}\widehat h_{ia}\\
 &=
 \sum_{a\in\mathcal A}
 (\widehat x_{ia}-x^0_{ia})
 \widehat h_{ia}\\
 &=
 \sum_{a>0}
 (\widehat x_{ia}-x^0_{ia})
 \widehat h_{ia}\\
 &=
 (\Delta_{\widehat x}\widehat h)_i,
\end{align*}
where the baseline term vanishes because
$\widehat h_{i0}=0$.
Thus Neural DR implements exactly the backward
recursion in Eq.~\eqref{eq:backward}.
With common tie-breaking, Neural DR reproduces
both the contrasts and policy of
Algorithm~\ref{alg:dr}.
With arbitrary maximizing tie-breaking, the
same backward recursion still produces an
all-state optimal policy by
Theorem~\ref{thm:plan}. Therefore,
\begin{align*}
 \widehat h_{ia}
 &=A^{\widehat x}_{ia}\\
 &=Q^{\widehat x}(i,a)-Q^{\widehat x}(i,0)\\
 &=Q^*(i,a)-Q^*(i,0).
\end{align*}
By Proposition~\ref{prop:model_equivalence},
these are also the contrasts reconstructed by
exact tabular DR.
Thus different maximizing tie-breaking rules
may produce different optimal policies, but
they do not change the exact reconstructed
action contrasts.

For realizability, choose $p=n$ and let
$v_\nu(j)=e_j$, the $j$th standard basis vector.
For each $(i,a)$, define the $j$th component of
$u_\theta(i,a)$ to equal $\Gamma_{ia,j}$ whenever
$t_j>t_i$, and zero otherwise.
Then
\[
 u_\theta(i,a)^\top v_\nu(j)=\Gamma_{ia,j}
 \qquad(t_j>t_i).
\]
Hence the exact representation belongs to the
unrestricted embedding class of dimension $n$.
\end{proof}

\subsection{Proof of Theorem~\ref{thm:neural_stable}
(Neural Reconstruction Stability)}
\label{proof:neural_stable}

\begin{proof}
Let
\[
 e=\widehat h-A-K\Delta_{\widehat x}\widehat h,
\]
so that $\norm{e}_\infty=e_{\mathrm{DR}}$.
By Eq.~\eqref{eq:contrast_recursion},
\[
 A^{\widehat x}
 =
 A+K\Delta_{\widehat x}A^{\widehat x}.
\]
Subtracting the exact contrast recursion
from the reconstructed contrast identity
gives
\begin{align*}
 e
 &=\widehat h-A-K\Delta_{\widehat x}\widehat h\\
 &=\widehat h-A^{\widehat x}
 +K\Delta_{\widehat x}A^{\widehat x}
 -K\Delta_{\widehat x}\widehat h\\
 &=(\widehat h-A^{\widehat x})
 -K\Delta_{\widehat x}
 (\widehat h-A^{\widehat x})\\
 &=(I-K\Delta_{\widehat x})
 (\widehat h-A^{\widehat x}).
\end{align*}
Since $K\Delta_{\widehat x}$ is nilpotent,
the corresponding inverse exists, and hence
\[
 \widehat h-A^{\widehat x}
 =
 (I-K\Delta_{\widehat x})^{-1}e.
\]
Applying the induced infinity norm yields
\begin{align*}
 \norm{\widehat h-A^{\widehat x}}_\infty
 &\le
 \norm{(I-K\Delta_{\widehat x})^{-1}}_\infty
 \norm{e}_\infty\\
 &\le C_He_{\mathrm{DR}},
\end{align*}
where the last inequality follows from
Eq.~\eqref{eq:proof_resolvent_bound}.
Since $\widehat x$ is greedy with respect to
$\widehat h$, Eq.~\eqref{eq:proof_greedy_gap}
then gives
\[
 J^*-J(\widehat x)
 \le2HC_He_{\mathrm{DR}}.
\]

For Neural DR, the reconstruction residual
can be expanded coordinatewise as
\begin{align*}
 e_{ia}
 &=
 \widehat h_{ia}-A_{ia}
 -(K\Delta_{\widehat x}\widehat h)_{ia}\\
 &=
 \widehat h_{ia}-A_{ia}
 -\sum_jK_{ia,j}
 \sum_{b>0}
 (\widehat x_{jb}-x^0_{jb})\widehat h_{jb}\\
 &=
 \widehat h_{ia}-A_{ia}
 -\sum_{j:t_j>t_i}
 K_{ia,j}\widehat z_j.
\end{align*}
Substituting Eq.~\eqref{eq:neural_backward}
then gives
\begin{align*}
 e_{ia}
 &=
 (\widehat A_{ia}-A_{ia})\\
 &\quad+
 [u_\theta(i,a)-u_\theta(i,0)]^\top c_{t_i}\\
 &\quad-
 \sum_{j:t_j>t_i}K_{ia,j}\widehat z_j.
\end{align*}
Taking absolute values and applying the
triangle inequality yields
\begin{align*}
 |e_{ia}|
 &\le
 |\widehat A_{ia}-A_{ia}|\\
 &\quad+
 \left|
 [u_\theta(i,a)-u_\theta(i,0)]^\top c_{t_i}
 -\sum_{j:t_j>t_i}K_{ia,j}\widehat z_j
 \right|\\
 &\le
 \epsilon_A+\epsilon_{\mathrm{corr}}.
\end{align*}
Taking the maximum over all nonbaseline
decision coordinates gives
\[
 e_{\mathrm{DR}}
 =\max_{i,a>0}|e_{ia}|
 \le\epsilon_A+\epsilon_{\mathrm{corr}}.
\]
Substitution into the first bound proves
\[
 J^*-J(\widehat x)
 \le2HC_H(\epsilon_A+\epsilon_{\mathrm{corr}}).
\]
\end{proof}


\subsection{Proof of Theorem~\ref{thm:direction}
(Directional Observability in Cyclic Dynamics)}
\label{proof:direction}

\begin{proof}
In the discounted setting, the value functions
under $x$ and $\xzero$ satisfy
\[
 V^x=r^x+\gamma P^xV^x,
 \qquad
 V^0=r^0+\gamma P^0V^0.
\]
As in the finite-horizon setting, write
$\bar r_i=r(i,1)-r(i,0)$ for the immediate
reward contrast. Then
\[
 r^x-r^0=\Delta_x\bar r,
 \qquad
 P^x-P^0=\Delta_xD.
\]
Subtracting the two Bellman equations gives
\begin{align*}
 V^x-V^0
 &=
 r^x-r^0+
 \gamma P^xV^x-\gamma P^0V^0\\
 &=
 \Delta_x\bar r+
 \gamma P^0(V^x-V^0)
 +\gamma\Delta_xDV^x.
\end{align*}
Moving the reference transition term to
the left-hand side yields
\begin{align*}
 (I-\gamma P^0)(V^x-V^0)
 &=
 \Delta_x(\bar r+\gamma DV^x)\\
 &=\Delta_x A^x.
\end{align*}
Since $0<\gamma<1$, the state-space
resolvent $G^0=(I-\gamma P^0)^{-1}$
exists. Hence
\[
 V^x-V^0=G^0\Delta_xA^x.
\]

Using the discounted action-value equations,
the difference between the task contrasts
under the two policies satisfies
\begin{align*}
 A^x-A
 &=
 (\bar r+\gamma DV^x)
 -(\bar r+\gamma DV^0)\\
 &=\gamma D(V^x-V^0)\\
 &=\gamma DG^0\Delta_xA^x\\
 &=K\Delta_xA^x,
\end{align*}
where $K=\gamma DG^0$.
Consequently,
\[
 (I-K\Delta_x)A^x=A.
\]

Unlike the finite-horizon setting,
$K\Delta_x$ need not be nilpotent.
To establish invertibility, define
$G^x=(I-\gamma P^x)^{-1}$.
Both $G^0$ and $G^x$ exist because
$0<\gamma<1$. The resolvent difference is
\begin{align*}
 G^x-G^0
 &=
 G^0[(I-\gamma P^0)
 -(I-\gamma P^x)]G^x\\
 &=\gamma G^0(P^x-P^0)G^x\\
 &=\gamma G^0\Delta_xDG^x.
\end{align*}
Therefore,
\begin{align*}
 &(I-K\Delta_x)(I+\gamma DG^x\Delta_x)\\
 &=
 (I-\gamma DG^0\Delta_x)
 (I+\gamma DG^x\Delta_x)\\
 &=
 I+\gamma D(G^x-G^0)\Delta_x\\
 &\quad-\gamma^2DG^0\Delta_xDG^x\Delta_x\\
 &=
 I+\gamma D
 (G^x-G^0-\gamma G^0\Delta_xDG^x)
 \Delta_x\\
 &=I.
\end{align*}
Hence
\[
 (I-K\Delta_x)^{-1}
 =I+\gamma DG^x\Delta_x.
\]
It follows that
\[
 A^x=(I-K\Delta_x)^{-1}A.
\]
Finally, multiplying the value perturbation
identity by $\rho^\top$ gives
\begin{align*}
 J_M(x)-J_M(\xzero)
 &=\rho^\top(V^x-V^0)\\
 &=\rho^\top G^0\Delta_xA^x\\
 &=d^\top\Delta_x(I-K\Delta_x)^{-1}A.
\end{align*}
For binary actions, $\Delta_x$ is the diagonal
matrix with entries
$\delta_i=x_{i1}-x^0_{i1}$. Thus
\[
 \norm{\Delta_x}_\infty
 =\max_i|\delta_i|
 =\norm{x-\xzero}_\infty.
\]
For $x$ sufficiently close to $\xzero$,
we may ensure that
$\norm{K\Delta_x}_\infty\le1/2$.
The Neumann expansion then gives
\begin{align*}
 (I-K\Delta_x)^{-1}
 &=\sum_{q=0}^\infty(K\Delta_x)^q\\
 &=I+K\Delta_x
 +\sum_{q=2}^\infty(K\Delta_x)^q.
\end{align*}
The remainder satisfies
\begin{align*}
 \left\|
 \sum_{q=2}^\infty(K\Delta_x)^q
 \right\|_\infty
 &\le
 \sum_{q=2}^\infty
 \norm{K\Delta_x}_\infty^q\\
 &=
 \frac{\norm{K\Delta_x}_\infty^2}
 {1-\norm{K\Delta_x}_\infty}\\
 &\le2\norm{K\Delta_x}_\infty^2\\
 &\le2\norm K_\infty^2
 \norm{x-\xzero}_\infty^2.
\end{align*}
Consequently,
\[
 (I-K\Delta_x)^{-1}
 =
 I+K\Delta_x+
 O(\norm{x-\xzero}_\infty^2).
\]
Multiplication by the leading factor
$d^\top\Delta_x$ introduces one additional
factor of $\norm{x-\xzero}_\infty$.
In particular,
\begin{align*}
 &\left|
 d^\top\Delta_x
 \left(\sum_{q=2}^{\infty}
 (K\Delta_x)^q\right)A
 \right|\\
 &\le
 \norm{d}_1
 \norm{\Delta_x}_\infty
 \left\|
 \sum_{q=2}^{\infty}(K\Delta_x)^q
 \right\|_\infty
 \norm{A}_\infty\\
 &\le
 2\norm{d}_1\norm{K}_\infty^2
 \norm{A}_\infty
 \norm{x-\xzero}_\infty^3.
\end{align*}

Substituting into the objective representation,
and writing $\delta_i=x_{i1}-x^0_{i1}$, yields
\begin{align*}
 J_M(x)-J_M(\xzero)
 &=d^\top\Delta_x A
 +d^\top\Delta_x K\Delta_x A\\
 &\qquad+O(\norm{x-\xzero}_\infty^3)\\
 &=\sum_i d_iA_i\delta_i
 +\sum_{i,j}d_iK_{ij}A_j\delta_i\delta_j\\
 &\qquad+O(\norm{x-\xzero}_\infty^3).
\end{align*}
Since the discounted objective is analytic in a
neighborhood of the interior reference policy,
its gradient and Hessian are determined by these
linear and quadratic coefficients.

The linear term immediately gives $g_i=d_iA_i$.
For $i\ne j$, both ordered terms contribute to
the coefficient of $\delta_i\delta_j$, giving
\[
 B_{ij}=d_iK_{ij}A_j+d_jK_{ji}A_i.
\]
For $i=j$, differentiating the quadratic term
$d_iK_{ii}A_i\delta_i^2$ twice gives
\[
 B_{ii}=2d_iK_{ii}A_i.
\]
Using $L_{ij}=d_iK_{ij}$, both cases can be
written as
\[
 g_i=d_iA_i,\qquad
 B_{ij}=L_{ij}A_j+L_{ji}A_i,
\]
which establishes Eq.~\eqref{eq:cyclic_hessian}.

Both predetermined probes have zero expected
immediate reward at each state under $\xzero$.
Their reference value functions are therefore zero,
and their reference action contrasts are respectively
$1$ and $\beta_i$.
Thus
\[
 g_i^{(1)}=d_i,
\]
and their Hessians satisfy
\[
 B_{ij}^{(1)}=L_{ij}+L_{ji},
 \qquad
 B_{ij}^{(2)}=\beta_jL_{ij}+\beta_iL_{ji}.
\]
Multiplying the first Hessian equation by
$\beta_i$ and subtracting it from the second gives
\begin{align*}
 B_{ij}^{(2)}-\beta_iB_{ij}^{(1)}
 &=\beta_jL_{ij}+\beta_iL_{ji}\\
 &\quad-\beta_i(L_{ij}+L_{ji})\\
 &=(\beta_j-\beta_i)L_{ij}.
\end{align*}
For $i\ne j$, pairwise distinct probe weights imply
\[
 L_{ij}
 =
 \frac{B_{ij}^{(2)}-\beta_iB_{ij}^{(1)}}
 {\beta_j-\beta_i},
\]
while $L_{ii}=B_{ii}^{(1)}/2$.
Since $d_i>0$, we recover
\[
 K_{ij}=L_{ij}/d_i,\qquad A_i=g_i/d_i.
\]
The discounted objective representation above
therefore identifies the complete task objective.

For the unit-probe ambiguity, let $\Xi$ denote
the difference between two candidate matrices $L$
with common $d$ and $A$.
Equality of their unit-probe Hessians is equivalent to
\[
 \Xi+\Xi^\top=0.
\]
Equality of their task Hessians additionally requires
\[
 \Xi_{ij}A_j+\Xi_{ji}A_i=0,
\]
which, by skew-symmetry, is equivalent to
\[
 \Xi_{ij}(A_i-A_j)=0.
\]
Furthermore, since $D\mathbf1=0$ and
$G^0\mathbf1=(1-\gamma)^{-1}\mathbf1$,
\[
 K\mathbf1=0,\qquad L\mathbf1=0.
\]
Preserving this constraint requires $\Xi\mathbf1=0$.
Conversely, any perturbation satisfying these three
conditions preserves both Hessians and the row-sum
constraint. This establishes Eq.~\eqref{eq:null}.

The condition $\Xi_{ij}(A_i-A_j)=0$ restricts
nonzero entries to blocks of states sharing the
same contrast value. Within a block of size $n_v$,
the space of skew-symmetric matrices has dimension
$n_v(n_v-1)/2$.

Consider the linear row-sum map on the
skew-symmetric matrices within a fixed
contrast block of size $n_v$.
For any such matrix $\Xi_v$, skew-symmetry
implies
\begin{align*}
 \mathbf1^\top\Xi_v\mathbf1
 &=
 (\mathbf1^\top\Xi_v\mathbf1)^\top\\
 &=
 \mathbf1^\top\Xi_v^\top\mathbf1\\
 &=-\mathbf1^\top\Xi_v\mathbf1.
\end{align*}
Hence
\[
 \mathbf1^\top\Xi_v\mathbf1=0,
\]
so every row-sum vector belongs to
$\mathbf1^\perp$.

Conversely, for any
$y\in\R^{n_v}$ satisfying
$\mathbf1^\top y=0$, define
\[
 \Xi_v(y)=
 \frac{y\mathbf1^\top-\mathbf1y^\top}{n_v}.
\]
Its transpose satisfies
\begin{align*}
 \Xi_v(y)^\top
 &=
 \frac{\mathbf1y^\top-y\mathbf1^\top}{n_v}\\
 &=-\Xi_v(y),
\end{align*}
and its row-sum vector satisfies
\begin{align*}
 \Xi_v(y)\mathbf1
 &=
 \frac{
 y(\mathbf1^\top\mathbf1)
 -\mathbf1(y^\top\mathbf1)}
 {n_v}\\
 &=
 \frac{n_vy-0}{n_v}\\
 &=y.
\end{align*}
Thus every vector in $\mathbf1^\perp$
is attained by the row-sum map.
Its image is exactly $\mathbf1^\perp$,
and its rank is therefore $n_v-1$.
By rank-nullity, its kernel has dimension
\[
 \frac{n_v(n_v-1)}2-(n_v-1)
 =
 \frac{(n_v-1)(n_v-2)}2.
\]
Summing over the contrast blocks proves the claimed
dimension of the linear ambiguity space.

It remains to verify that this ambiguity can change
optimal decisions in a valid Markov model.
Consider the four-state construction in
Appendix~\ref{app:cyclic}.
Since $D^\pm\mathbf1=0$, every transition row
sums to one. Moreover,
\[
 (P_a^\pm)_{ij}
 \ge\frac14-\frac12
 \left(\frac14+\frac1{20}\right)
 =\frac1{10}>0.
\]
The two models share the same reference transition
matrix, reference value vector and visitation,
with
\[
 V^0=\mathbf1,\qquad d=\frac12\mathbf1,
 \qquad K^\pm=\frac12D^\pm.
\]
Thus
\[
 L^+-L^-=\frac1{40}T.
\]
The matrix $T$ is skew-symmetric, has zero row sums,
and is supported on the first three states,
whose task contrasts are all zero.
Therefore Eq.~\eqref{eq:null} holds, and the two
models have identical task and unit-probe Hessians.
Their reference returns and gradients also agree.

To construct a common candidate optimal value
vector for the two models, consider a vector
$v$ satisfying
\[
 v_1=v_3,\qquad
 \zeta_2=v_2-v_1>0,\qquad
 \zeta_4=v_4-v_1>0.
\]
This is a candidate construction; its optimality
will be verified through the discounted Bellman
equations.

Let $\overline v=\mathbf1^\top v/4$.
For $\sigma\in\{+1,-1\}$, the action value
induced by continuation vector $v$ is
\begin{align*}
 &r(i,a)+\frac12\sum_j
 (P_a^\sigma)_{ij}v_j\\
 &=
 \frac12+(a-1/2)A_i
 +\frac12\sum_j
 \left[P^0_{ij}
 +(a-1/2)D^\sigma_{ij}\right]v_j\\
 &=
 \frac12+\frac12\overline v
 +(a-1/2)
 \left[A_i+\frac12(D^\sigma v)_i\right].
\end{align*}
Using $v_1=v_3$ and the definitions of
$D^0$ and $T$, we obtain
\[
 D^0v=
 \begin{pmatrix}
 0\\
 \zeta_4/4\\
 0\\
 0
 \end{pmatrix},
 \qquad
 Tv=
 \begin{pmatrix}
 \zeta_2\\
 0\\
 -\zeta_2\\
 0
 \end{pmatrix}.
\]
Since $D^\sigma=D^0+\sigma T/20$,
the continuation-dependent action contrast is
\[
 A+\frac12D^\sigma v
 =
 \begin{pmatrix}
 \sigma\zeta_2/40\\
 \zeta_4/8\\
 -\sigma\zeta_2/40\\
 1
 \end{pmatrix}.
\]
Maximizing over the two actions uses the identity
\[
 \max_{a\in\{0,1\}}(a-1/2)b
 =\frac12|b|.
\]
The Bellman optimality equations for the
candidate vector therefore reduce to
\begin{align*}
 v_1=v_3
 &=\frac12+\frac12\overline v
 +\frac{\zeta_2}{80},\\
 v_2
 &=\frac12+\frac12\overline v
 +\frac{\zeta_4}{16},\\
 v_4
 &=\frac12+\frac12\overline v+\frac12.
\end{align*}
Subtracting the first equation from the
second and third gives
\begin{align*}
 \zeta_2
 &=\frac{\zeta_4}{16}
 -\frac{\zeta_2}{80},\\
 \zeta_4
 &=\frac12-\frac{\zeta_2}{80}.
\end{align*}
The first equation implies
$81\zeta_2=5\zeta_4$. Substituting the second
equation yields
\begin{align*}
 81\zeta_2
 &=5\left(\frac12-\frac{\zeta_2}{80}\right)\\
 &=\frac52-\frac{\zeta_2}{16}.
\end{align*}
Multiplying by $16$ gives
\[
 1297\zeta_2=40.
\]
Consequently,
\[
 \zeta_2=\frac{40}{1297},
 \qquad
 \zeta_4=\frac{648}{1297}.
\]
Since
\[
 \overline v
 =v_1+\frac{\zeta_2+\zeta_4}{4},
\]
the first Bellman equation becomes
\begin{align*}
 v_1
 &=
 \frac12+\frac12
 \left(v_1+\frac{\zeta_2+\zeta_4}{4}\right)
 +\frac{\zeta_2}{80}.
\end{align*}
Rearranging and substituting the obtained
differences gives
\begin{align*}
 v_1
 &=1+\frac{\zeta_2+\zeta_4}{4}
 +\frac{\zeta_2}{40}\\
 &=1+\frac{688}{4\cdot1297}
 +\frac1{1297}\\
 &=\frac{1470}{1297}.
\end{align*}
Using the definitions of $\zeta_2$ and
$\zeta_4$, we arrive at the candidate vector
\[
 v=\frac1{1297}
 \begin{pmatrix}
 1470\\1510\\1470\\2118
 \end{pmatrix}.
\]
Using the matrices defined in
Appendix~\ref{app:cyclic}, we obtain
\[
 D^0v=\frac1{1297}
 \begin{pmatrix}0\\162\\0\\0\end{pmatrix},
 \qquad
 Tv=\frac1{1297}
 \begin{pmatrix}40\\0\\-40\\0\end{pmatrix}.
\]
Since $D^\sigma=D^0+\frac{\sigma}{20}T$,
\[
 \frac12D^\sigma v
 =\frac1{1297}
 \begin{pmatrix}
 \sigma\\81\\-\sigma\\0
 \end{pmatrix}.
\]
For $\sigma\in\{+1,-1\}$, the action contrast
under continuation value $v$ is
\[
 h^\sigma
 =A+\frac12D^\sigma v
 =\frac1{1297}
 \begin{pmatrix}
 \sigma\\81\\-\sigma\\1297
 \end{pmatrix}.
\]
Hence the unique greedy action vectors are
\[
 a^+=(1,1,0,1)^\top,\qquad
 a^-=(0,1,1,1)^\top.
\]
Writing $\overline v=\frac14\mathbf1^\top v
=1642/1297$, we have
\[
 \frac12+\frac12\overline v
 =\frac{2939}{2\cdot1297}.
\]
Furthermore, the selected actions satisfy
\[
 \left(a_i^\sigma-\frac12\right)h_i^\sigma
 =\frac12|h_i^\sigma|.
\]
Combining these two identities, the greedy
Bellman update evaluated at $v$ is
\begin{align*}
 &\left(\frac12+\frac12\overline v\right)
 \mathbf1+\frac12|h^\sigma|\\
 &=
 \frac1{2\cdot1297}
 \left[
 \begin{pmatrix}
 2939\\2939\\2939\\2939
 \end{pmatrix}
 +
 \begin{pmatrix}
 1\\81\\1\\1297
 \end{pmatrix}
 \right]\\
 &=
 \frac1{2\cdot1297}
 \begin{pmatrix}
 2940\\3020\\2940\\4236
 \end{pmatrix}\\
 &=
 \frac1{1297}
 \begin{pmatrix}
 1470\\1510\\1470\\2118
 \end{pmatrix}\\
 &=v.
\end{align*}
Equivalently, for every state and either model,
\[
 v_i=
 \frac12+\frac12\overline v+
 \left(a_i^\sigma-\frac12\right)h_i^\sigma.
\]
for every state and both models.
By the specified reward and transition laws,
the right-hand side equals
\[
 r(i,a_i^\sigma)
 +\frac12\sum_j(P_{a_i^\sigma}^\sigma)_{ij}v_j.
\]
Since $a_i^\sigma$ uniquely maximizes this
action value, $v$ satisfies the discounted
Bellman optimality equations in both models.

Uniqueness of the discounted Bellman fixed point
implies $v=V_\sigma^*$.
All components of $h^\sigma$ are nonzero,
so each model has a unique optimal action at every
state. In particular, the optimal actions at state
$1$ are opposite, despite equality of the task
and unit-probe second-order jets.
The common optimal initial-distribution value is
$\rho^\top v=1642/1297$, as reported in
Appendix~\ref{app:cyclic}.
This completes the proof.
\end{proof}

%% file: 03background.tex
\section{Related Work}
\label{app:related_work}

Our work connects local policy information,
decision-relevant representations, and
input--output identification.

\paragraph{Policy derivatives and optimization.}
Policy-gradient theory characterizes local policy
responses and convergence \citep{williams1992simple,sutton1999policy,agarwal2021theory},
while Hessian and Taylor-based methods exploit
higher-order information
\citep{furmston2016approximate,tang2020taylor}.
Worst-case convergence results also demonstrate
limitations of particular policy-gradient updates
\citep{li2023softmax}.
In contrast, we study which globally different
objectives and optimal decisions are indistinguishable
under restricted local reward observations,
independently of the optimization update rule.

\paragraph{Credit assignment and restricted reward feedback.}
Temporal credit assignment studies how actions
contribute to delayed outcomes
\citep{arjona2019rudder,pignatelli2023survey}.
Recent theoretical work considers learning from
trajectory-level, aggregate, or outcome-based
reward feedback
\citep{efroni2021reinforcement,cassel2024near,
lancewicki2025near,chen2026outcome}.
In contrast, we characterize the information
contained in local derivatives of the policy
objective and identify which decision influences
are hidden by task-dependent reward contrasts.
Our return-only lower bound further restricts
policy queries to a neighborhood of a fixed
reference policy.

\paragraph{Decision-relevant representations.}
Value equivalence studies model information sufficient
for planning \citep{grimm2020value,grimm2021proper}.
Successor representations, successor features and
reward-free exploration separate predictive information
from task rewards
\citep{dayan1993improving,barreto2017successor,jin2020reward}.
Our influence representation is closely related to
action-conditioned successor occupancies.
Our contribution concerns their observability through
local scalar-return derivatives and their recovery
through a centered observation channel.
Unlike reward shaping \citep{ng1999policy},
the probe is not added to the optimized objective.

\paragraph{Neural predictive representations.}
Neural successor features and forward--backward
representations learn reusable predictive information
\citep{barreto2018transfer,touati2021learning,
touati2022does,eysenbach2022contrastive}.
Neural DR instead uses occupancy embeddings under
a fixed reference policy to implement an exact
downstream contrast-correction identity.
The occupancy-ratio learning objective is related
to direct density-ratio estimation
\citep{kanamori2009least}, while our reconstruction
recursion specifies how the learned representation
is used for task-specific optimal decisions.

\paragraph{System identification.}
Restricted-input identifiability in bilinear systems
\citep{sontag2009input} is algebraically related to our
policy-dependent resolvent.
We focus on Markov constraints, policy-simplex
interventions, reward-dependent visibility, and
decision regret within information-equivalence classes.
Related work on decision-relevant observability
studies relative ignorability under incomplete
state information \citep{bleile2025relative}.
Our analysis instead concerns information loss
in scalar reward observations, even when the
underlying state is fully observable.

%% file: analysis/channel_limits.tex
\begin{figure}[!htbp]
\centering
\includegraphics[width=\linewidth]{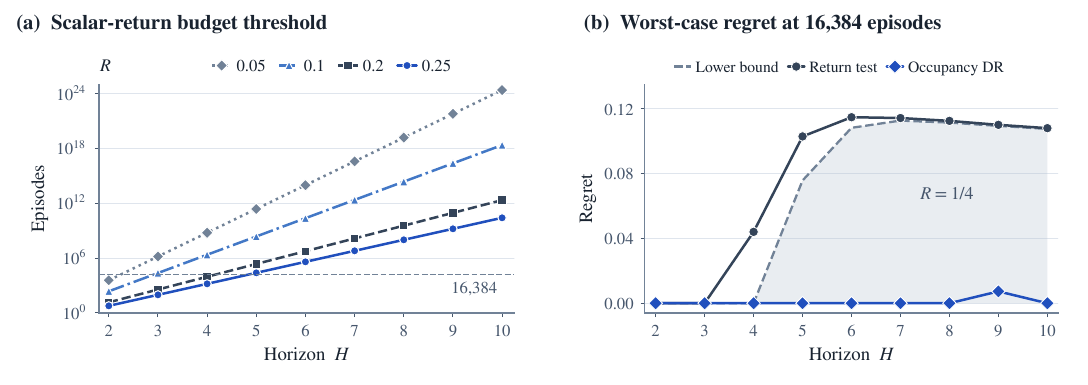}
\caption{Information available per episode. (a) Upper endpoint of the budget
range covered by the constant lower bound for adaptive scalar queries.
The horizontal line marks the evaluation budget. (b) At $R=1/4$,
the shaded lower bound applies to scalar observations. The trajectory
curve gives the larger of the two empirical means over 30 datasets per model.}
\label{fig:channel_limits}
\end{figure}

\paragraph{What the episode lower bound measures.}
For the return-only oracle, Theorem~\ref{thm:local_sample} guarantees
worst-case expected regret of at least $1/(8e)$ whenever
$N_{\mathrm q}\le (3/128)R^{-2H}$. At $R=1/4$, this sufficient
condition covers sixteen times as many episodes with each additional
layer, reaching $25{,}769{,}803{,}776$ at $H=10$.
At the actual budget of 16,384, Eq.~\eqref{eq:local_sample_lb} gives
$0.10757$ and the fixed-query test incurs $0.10804$
(Figure~\ref{fig:channel_limits}). The zero mean regret observed at this
horizon with occupancy DR is consistent with the theorem because its
trajectories reveal the intermediate states and actions.

%% file: analysis/noise_stability.tex
\begin{figure}[!htbp]
\centering
\includegraphics[width=\linewidth]{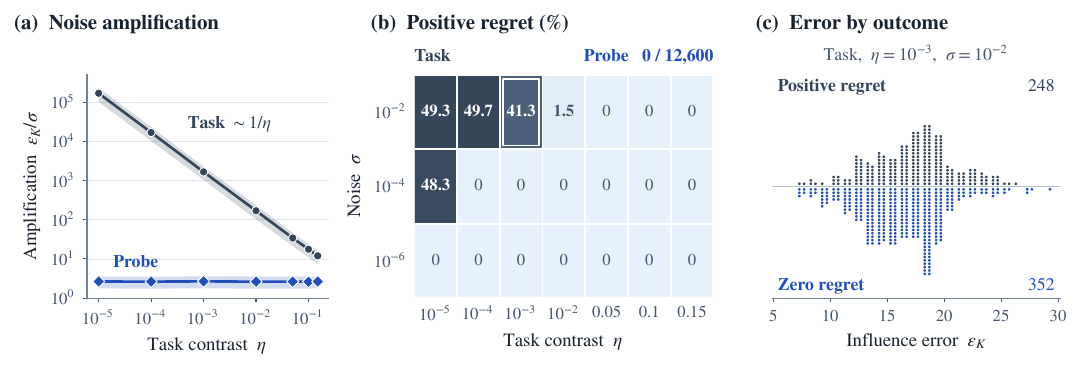}
\caption{Independent perturbations of the ordered Hessian entries.
(a) Mean and 5th--95th percentiles of $\epsilon_K/\sigma$ across
1,800 draws per contrast and method. (b) Percentage of task inversions
with regret above $10^{-10}$ in each cell. No probe inversion exceeded
that tolerance in 12,600 draws. (c) One dot per task draw in the outlined
cell, grouped into unit-width bins and split by outcome.}
\label{fig:noise_stability}
\end{figure}

\paragraph{How often amplified error changes a decision.}
Let $\sigma_{\mathrm{noise}}$ denote the Hessian perturbation amplitude. We normalized the influence error in each draw by $\sigma_{\mathrm{noise}}$. In Figure~\ref{fig:noise_stability}, the shorter notation $\sigma$ denotes this noise amplitude.
With exact gradients, a weak task anchor divides the perturbation by
a quantity proportional to $\eta$. The probe uses the fixed visitation
probability instead. The mean amplification for the task followed
approximately $1/\eta$, while that for the probe stayed close to $2.7$
(Figure~\ref{fig:noise_stability}). At $(\eta,\sigma)=(10^{-3},10^{-2})$,
task inversion incurred positive regret in 248 of 600 draws. Its
error distribution overlapped substantially with that of the other
352 draws. The row norm alone therefore gave little indication of
which of these policies would change a consequential decision.

%% file: analysis/finite_samples.tex
\begin{figure}[!htbp]
\centering
\includegraphics[width=\linewidth]{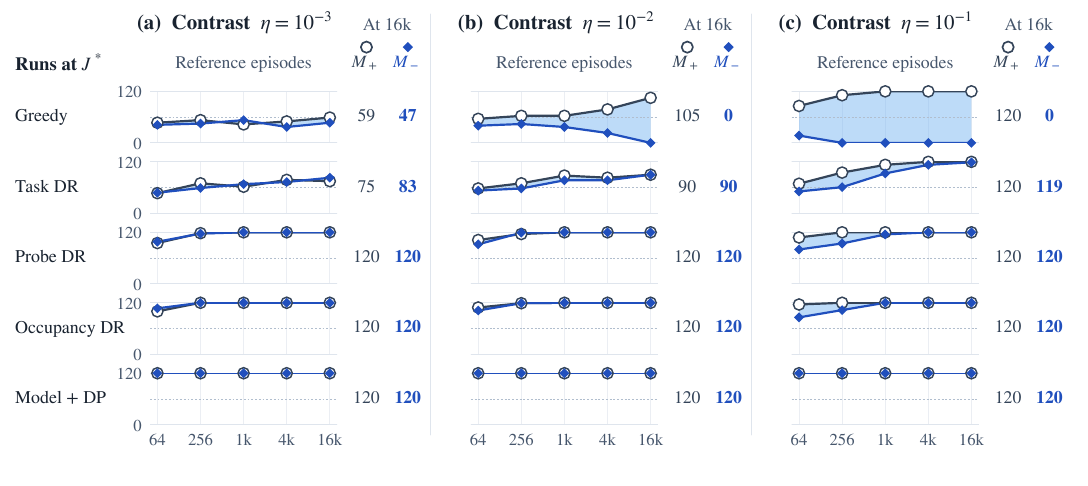}
\caption{Optimal returns on paired reference datasets. Each point counts
policies within $10^{-10}$ of the generating model's optimum on
120 datasets (40 per seed). The shaded region separates the two
model counts. The right columns repeat the last observations.
Here 1k denotes 1,024 episodes.}
\label{fig:finite_samples}
\end{figure}

\paragraph{When more reference data sharpens a wrong preference.}
At $\eta=0.01$, raising the budget from 64 to 16,384 episodes increased
the number of optimal Greedy policies from 56 to 105 in $M_+$ and
decreased it from 40 to zero in $M_-$, out of 120 in each model
(Figure~\ref{fig:finite_samples}). The reference preference for action~1
agrees with the optimal continuation only in $M_+$.
At $\eta=0.001$, task-Hessian DR attained $J^*$ in 158 of 240 trials
at 16,384 episodes. With 64 episodes, probe-Hessian DR attained it in
193 and occupancy DR in 207. Empirical model-based DP attained it in
all 3,600 of its trials. The gains here are relative to the task-based
estimators in this particular pair.

%% file: analysis/reward_reuse.tex
\begin{figure}[!htbp]
\centering
\includegraphics[width=\linewidth]{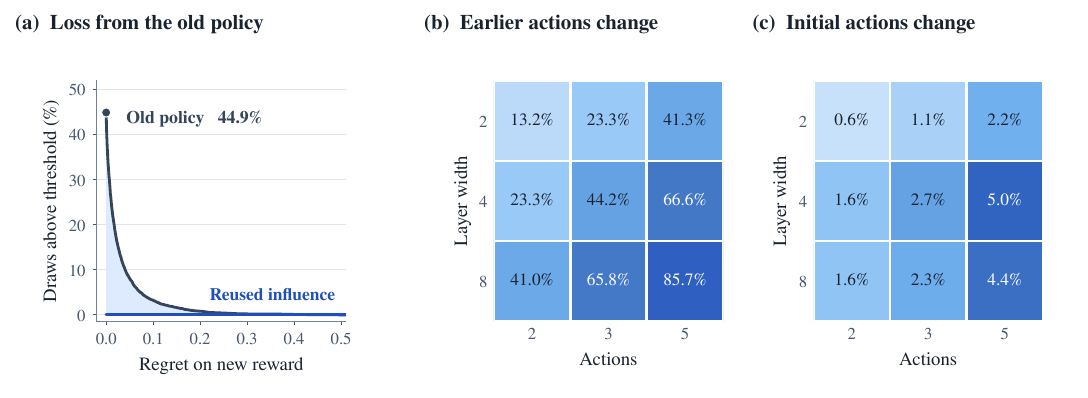}
\caption{Reward reuse on the same dynamics. (a) Fraction of draws exceeding
each regret threshold on the modified reward. Regret up to $10^{-10}$
counts as zero. (b,c) Fraction with at least one changed action before
the last layer or in the initial layer, respectively. Each cell pools
900 draws across horizons and seeds. Color scales run from zero to
$100\%$ in (b) and to $6\%$ in (c).}
\label{fig:reward_reuse}
\end{figure}

\paragraph{Reusing influence when the reward changes.}
We replayed the 8,100 random dynamics draws with their original
reference policies. For each draw we obtained $(d,K)$ once from the
exact probe. We then replaced every action reward by the action-0
reward at alternate terminal states, as in the preceding check.
Holding the original policy fixed incurred regret above $10^{-10}$ on
3,640 draws ($44.9\%$). With the same $(d,K)$, updating the task
gradient and running the backward recursion attained the DP optimum
on every draw (Figure~\ref{fig:reward_reuse}).

Although only terminal rewards changed, the replanned policy changed
an action before the terminal layer in 3,640 draws and at an initial
state in 193. These counts exclude terminal tie breaking. With the
updated reference return, the largest absolute value error over ten
test policies per draw was below $3.6\times10^{-15}$. This tests
Corollary~\ref{cor:reuse} with exact population information. Sampling
error in the cached influence would require a separate analysis.

\FloatBarrier

%% file: table/appendix/tabular.tex
\begin{table}[tbp]
\centering
\caption{Number of policies attaining the optimal expected return, out of 18 task--seed pairs at each reference budget. We use an absolute tolerance of $10^{-10}$ for Bellman evaluation.}
\label{tab:tabular}
\small
\setlength{\tabcolsep}{9pt}
\renewcommand{\arraystretch}{1.08}
\begin{tabular}{@{}lrrrrr@{}}
\toprule
Method & 64 & 256 & 1,024 & 4,096 & 16,384 \\
\midrule
Reference greedy & 0 & 0 & 0 & 0 & 0 \\
Task-Hessian DR & 0 & 1 & 1 & 3 & 9 \\
Probe-Hessian DR & 1 & 2 & 5 & 10 & 12 \\
Occupancy DR & 1 & 5 & 13 & 16 & 18 \\
Empirical model + DP & 1 & 10 & 16 & 18 & 18 \\
Tabular CQL & 1 & 8 & 16 & 18 & 18 \\
\bottomrule
\end{tabular}
\end{table}

%% file: analysis/temporal_credit.tex
\begin{figure}[!htbp]
\centering
\includegraphics[width=\linewidth]{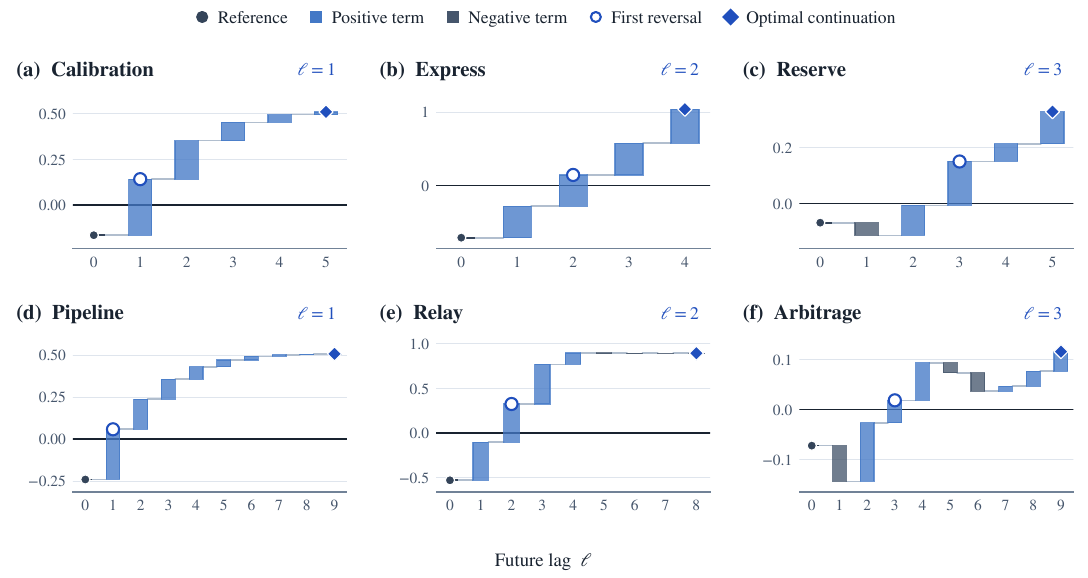}
\caption{Contributions to the optimal first-action contrast in native task
units, computed by DP. Bars add signed terms to the preceding level.
The open circle marks the first positive cumulative contrast. The final
level equals the Bellman contrast on all six tasks. The horizontal axis
measures future lag, independent of the training budget.}
\label{fig:temporal_credit}
\end{figure}

\paragraph{Which future layers reverse the first preference.}
Let $a^*$ be the optimal initial action and $b$ the population
reference-greedy action. For future position $j$, write
$z_j^*=\max_a Q_j^*(a)-\sum_a x^0_{ja}Q_j^*(a)$.
Starting from the reference contrast for $a^*$ versus $b$, we added
the contribution of each future layer in chronological order,
\[
 c_\ell=\sum_{j:\,t_j=1+\ell}
       (K_{1a^*,j}-K_{1b,j})z_j^* .
\]
Here the baseline action has a zero influence row. The first positive
partial sum occurred at lag one on Calibration and Pipeline, two on
Express and Relay, and three on Reserve and Arbitrage
(Figure~\ref{fig:temporal_credit}). On both storage tasks the first
term initially strengthened the wrong preference. The later terms
outweighed it. Each $z_j^*$ already uses the full optimal continuation,
so these lags describe a decomposition of the exact score.

%% file: analysis/influence_projection.tex
\begin{figure}[!htbp]
\centering
\includegraphics[width=\linewidth]{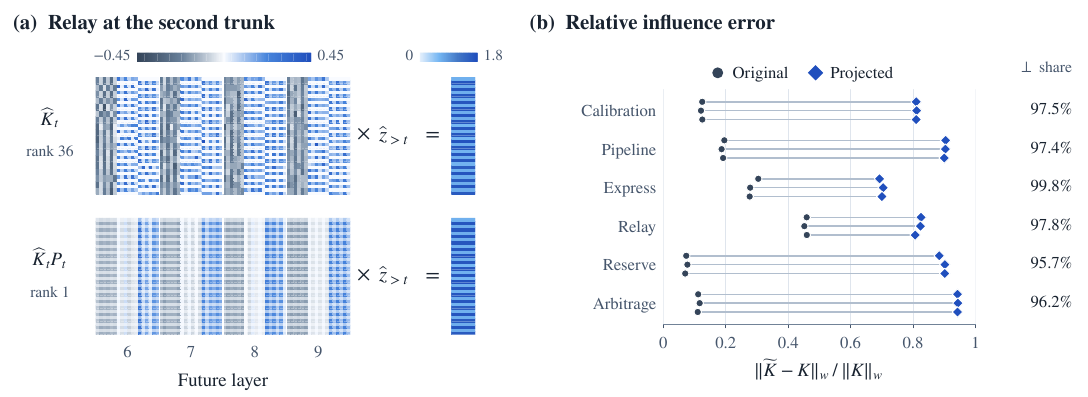}
\caption{A task-specific projection after planning. (a) At layer five on
Relay (seed 0), the $36\times72$ nonbaseline block changes from
rank 36 to rank one while its product with the future gains stays
fixed. Narrow strips show the products. (b) Each line links the
two relative errors for one seed. Percentages average the orthogonal
share over three seeds per task.}
\label{fig:influence_projection}
\end{figure}

\paragraph{A projection that preserves the fitted scores.}
We refitted occupancy DR on the same 4,096-trajectory prefixes and
verified their dataset identifiers. For layer $t$, concatenate the
fitted future improvements after subtracting the mean within each
future layer. Let $P_t$ project orthogonally onto this vector, with
$P_t=0$ for a zero vector. Each block of the fitted influence has
zero row sums, so
\[
 \widehat K_t P_t\widehat z_{>t}
 =\widehat K_t\widehat z_{>t}.
\]
Backward induction then preserves every fitted score. On Relay, the
mean relative influence error increased from $0.457$ to $0.819$
(Figure~\ref{fig:influence_projection}). Across all 18 runs, the largest
score change was below $1.4\times10^{-14}$ and every policy stayed
unchanged, including the suboptimal ones.

For $E_t=\widehat K_t-K_t$, the fraction of squared error orthogonal
to the centered improvement direction,
$1-\sum_t\|E_tP_t\|_w^2/\sum_t\|E_t\|_w^2$, ranged from $95.09\%$
to $99.84\%$. This projection uses the fitted solution itself.
Its guarantee applies to that particular backward pass. A new
reward can require a different direction.

%% file: analysis/policy_reconstruction.tex
\paragraph{Predicting the returns of unseen policies.}
For each task and seed we evaluated ten policies drawn independently
of fitting, using a symmetric Dirichlet distribution with concentration
one at each position. All three estimators used the same policies
and the same data prefix at each budget. We report absolute prediction
error as a fraction of the task optimum to compare the six original
tasks on a common scale.

\begin{figure}[!htbp]
\centering
\includegraphics[width=\linewidth]{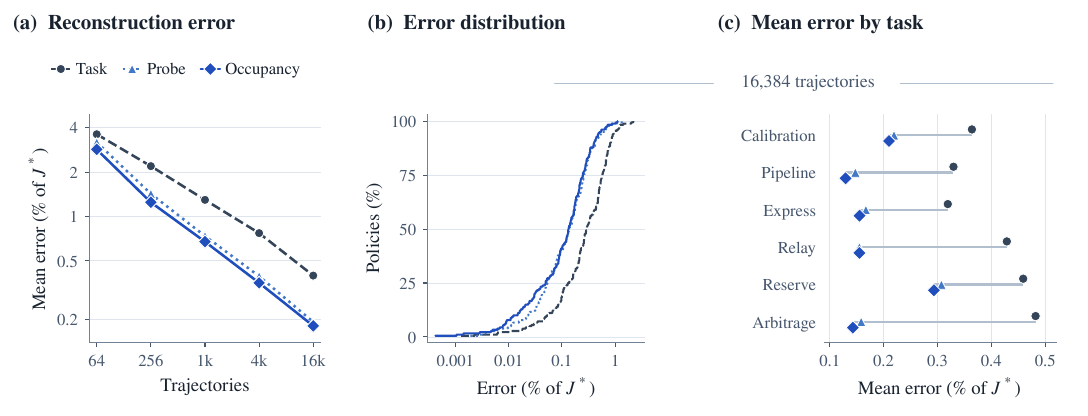}
\caption{Reconstruction of test returns. (a) Mean of
$100|\widehat J(x)-J(x)|/J^*$ over 180 evaluations per method
and budget, with DP as ground truth. Here 1k denotes 1,024 trajectories.
(b,c) Empirical cumulative distribution and task means at the largest
budget. Policies within a fitted run share its estimation error.}
\label{fig:policy_reconstruction}
\end{figure}

At 16,384 trajectories the mean errors were $0.397\%$ for task-Hessian
DR, $0.193\%$ for probe-Hessian DR and $0.181\%$ for occupancy DR
(Figure~\ref{fig:policy_reconstruction}). The corresponding 90th
percentiles were $0.805\%$, $0.419\%$ and $0.400\%$. Both alternative
estimators reduced the mean error on each task. The improvement
extends to policies that the planner never selected.

%% file: analysis/matched_critics.tex
\begin{figure}[!htbp]
\centering
\includegraphics[width=\linewidth]{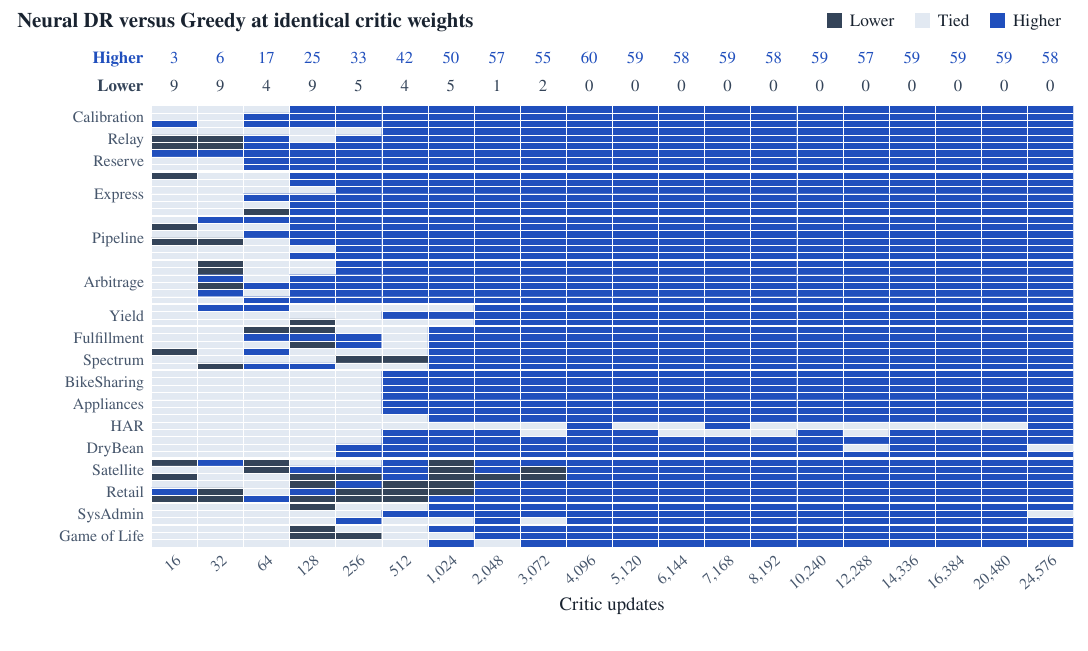}
\caption{Sign of the paired return difference on 17 tasks. Rows follow
individual task--seed pairs across critic checkpoints. Blue, pale
and dark cells indicate higher, tied and lower DR returns, respectively,
with tolerance $10^{-10}$. Column totals count pairs. Repeated
checkpoints follow the same training runs.}
\label{fig:matched_critics}
\end{figure}

\paragraph{The correction at identical critic weights.}
We matched the dataset, evaluation seed and critic identifier at each
of 20 shared critic checkpoints. At 128 critic updates, Neural DR
outperformed Greedy in 25 paired runs and underperformed it in nine.
At 4,096 critic updates all 60 pairs favored DR. No later recorded
checkpoint had a negative pair, and 58 gains and two ties remained
at 24,576 (Figure~\ref{fig:matched_critics}). The early losses show
why a comparison only at the endpoint can hide the dependence on
training progress. At critic update $t$, Greedy used $t$ optimizer
updates and DR used $2t$, counting its influence model.

%% file: table/main/benchmark.tex
\begin{table}[!htbp]
\centering
\caption{Expected return at 49,152 updates. First gives the earliest update count at which all seeds attained $J^*$. Sustained requires the same at every later checkpoint. Best gives the earliest neural baseline for each criterion. A dot means none qualified. Bold marks the earlier time.}
\label{tab:benchmark}
\small
\setlength{\tabcolsep}{5.0pt}
\renewcommand{\arraystretch}{1.0}
\begin{tabular}{@{}llrrrrrrr@{}}
\toprule
 & & \multicolumn{3}{c}{Expected return} & \multicolumn{2}{c}{First} & \multicolumn{2}{c}{Sustained}\\
\cmidrule(lr){3-5}\cmidrule(lr){6-7}\cmidrule(l){8-9}
Task & Version & $J^*$ & Greedy & DR & DR & Best & DR & Best \\
\midrule
Calibration & Original & 3.362 & 2.117 & 3.362 & \textbf{512} & 2,048 & \textbf{512} & 2,048 \\
Relay & Original & 6.420 & 4.600 & 6.420 & \textbf{14,336} & 24,576 & \textbf{20,480} & 24,576 \\
Reserve & Original & 1.747 & 1.177 & 1.747 & \textbf{512} & 1,024 & \textbf{512} & 1,024 \\
\midrule
Express & Automatic & 3.529 & 2.677 & 3.529 & \textbf{1,024} & 2,048 & \textbf{1,024} & 2,048 \\
Pipeline & Automatic & 7.477 & 4.637 & 7.477 & \textbf{1,024} & 2,048 & \textbf{1,024} & 2,048 \\
Arbitrage & Automatic & 5.077 & 3.455 & 5.077 & 3,072 & \textbf{2,048} & 3,072 & \textbf{2,048} \\
\midrule
Yield & Inspection & 6.770 & 4.464 & 6.770 & 3,072 & $\cdot$ & 3,072 & $\cdot$ \\
Fulfillment & Inspection & 6.862 & 4.424 & 6.862 & 3,072 & $\cdot$ & 3,072 & $\cdot$ \\
Spectrum & Inspection & 6.589 & 4.053 & 6.589 & \textbf{2,048} & 20,480 & \textbf{2,048} & 24,576 \\
\midrule
BikeSharing & Lot & 3.785 & 2.008 & 3.785 & \textbf{1,024} & 3,072 & \textbf{1,024} & 5,120 \\
Appliances & Lot & 3.517 & 1.994 & 3.517 & \textbf{1,024} & 3,072 & \textbf{1,024} & 3,072 \\
HAR & Lot & 3.865 & 3.495 & 3.865 & \textbf{2,048} & 3,072 & \textbf{2,048} & 49,152 \\
DryBean & Lot & 3.868 & 2.012 & 3.868 & \textbf{2,048} & 5,120 & 49,152 & $\cdot$ \\
\bottomrule
\end{tabular}
\end{table}

%% file: analysis/optimality_speed.tex
\begin{figure}[!htbp]
\centering
\includegraphics[width=\linewidth]{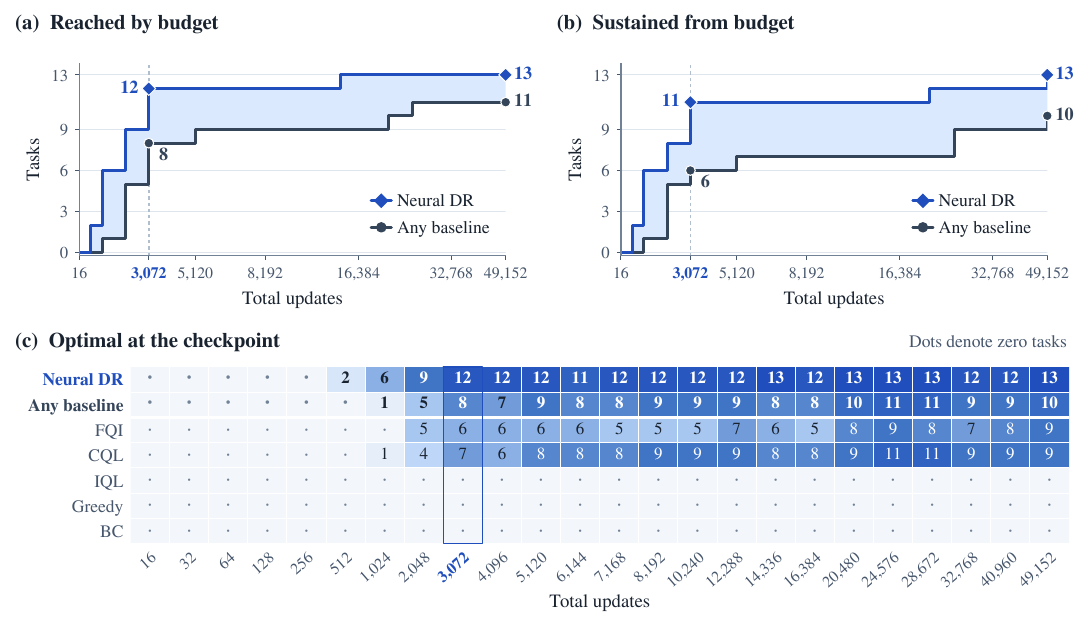}
\caption{All-seed optimality at equal total update budgets. Top panels count
tasks that have qualified at least once or qualify at every checkpoint
from the indicated budget onward. The lower panel counts qualifications
at each checkpoint separately. The upper axes are linear through
8,192 updates and logarithmic thereafter. All counts use the 24
recorded checkpoints and the $10^{-10}$ tolerance.}
\label{fig:optimality_speed}
\end{figure}

\paragraph{How quickly optimal decisions persist.}
Across the 13 exactly evaluated tasks, 3,072 updates consumed
one sixteenth of the final budget. By that checkpoint, Neural DR
had reached $J^*$ in all seeds on 12 tasks and sustained it from
then onward on 11 (Figure~\ref{fig:optimality_speed}). The corresponding
counts for the best qualifying neural baseline on each task were
eight and six. By the last checkpoint at least one baseline had
reached the optimum at some point on 11 tasks, and ten still
qualified. This distinction matters when a method later loses an
optimal decision.

The baseline comparison allows a different method for each task.
A single method must meet the criterion across all seeds and, for
sustained performance, at every remaining checkpoint on that task.
The comparison counts optimizer updates. Wall-clock costs can differ.

%% file: analysis/inspection_regret.tex
\begin{figure}[!htbp]
\centering
\includegraphics[width=\linewidth]{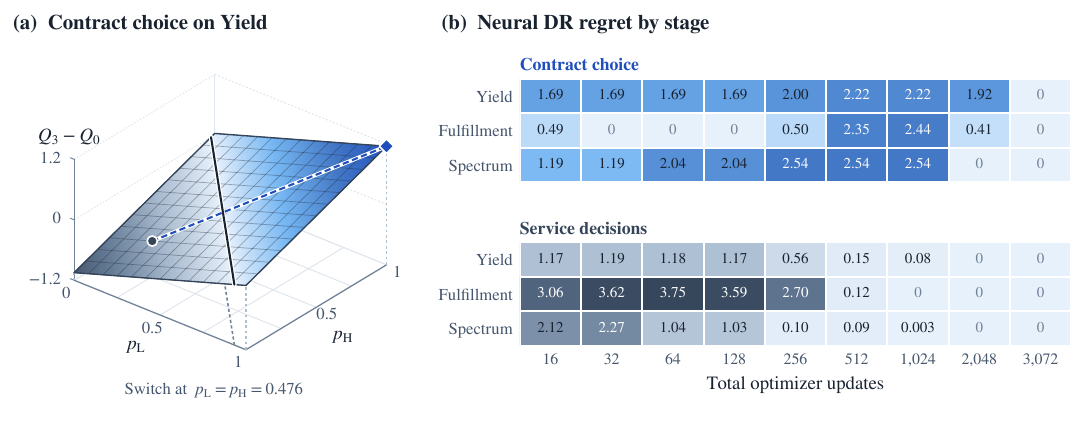}
\caption{Automatic inspection. (a) Exact one-cycle contrast between contracts
3 and 0. The dark line marks equality, the circle uniform service
and the diamond perfect peak selection. (b) Mean two-cycle regret
of Neural DR over three seeds. Each entry uses the exact expected
return. Episode totals serve only to infer contracts.}
\label{fig:inspection_regret}
\end{figure}

\paragraph{Separating contract and service losses.}
On Yield, let $p_{\rm L}$ and $p_{\rm H}$ denote the probability
of selecting peak demand after a pass in the two load regimes.
Summing expected payments over the four service steps and including
the initial contract payment gives
\[
 Q_3-Q_0=-1.04870+1.12464p_{\rm L}+1.07712p_{\rm H}.
\]
Along the diagonal the two contracts tie at $0.4763$
(Figure~\ref{fig:inspection_regret}). Uniform service falls below
this threshold. Correct peak selection moves the preference toward
the higher pass probability.

We inferred each deterministic policy's ordered pair of contracts
by replaying the evaluation draws. Each cycle starts from a fixed
state. For each candidate pair we enumerated possible subsequent
rewards, allowing all service actions since these leave later states
unchanged. Exactly one pair matched all 256 recorded episode totals
within $10^{-10}$ at each of 81 task--seed--checkpoint combinations.
Let $C$ be the exact expected return with those contracts and optimal
service. Then $J^*-J=(J^*-C)+(C-J)$. At 2,048 updates all nine runs
had zero service loss to numerical precision. The remaining mean
contract losses were $1.922$ on Yield, $0.406$ on Fulfillment and
zero on Spectrum. Both terms vanished at 3,072.

%% file: table/appendix/records.tex
\begin{table}[tbp]
\centering
\caption{UCI observations used by the allocation simulator. Counts refer to processed records. Each record has $d_{\rm obs}$ visible features. The number of actions is $m$.}
\label{tab:records}
\small
\setlength{\tabcolsep}{5pt}
\renewcommand{\arraystretch}{1.08}
\begin{tabular}{@{}lrrrrl@{}}
\toprule
Task & Train & Held out & $d_{\rm obs}$ & $m$ & Split rule\\
\midrule
BikeSharing~\citep{uciBike} & 8,464 & 8,686 & 20 & 4 & Train on 2011, test on 2012\\
Retail~\citep{uciRetail} & 10,415 & 6,352 & 8 & 4 & Hold out from 1 Sep 2011\\
HAR~\citep{uciHAR} & 7,352 & 2,947 & 64 & 6 & Official subject split\\
Satellite~\citep{uciSat} & 4,435 & 2,000 & 36 & 6 & Official image patch split\\
Appliances~\citep{uciApp} & 14,798 & 4,931 & 20 & 4 & Chronological 75/25 split\\
DryBean~\citep{uciBean} & 10,157 & 3,386 & 16 & 7 & Stratified by class, seed 2026\\
\bottomrule
\end{tabular}
\end{table}

%% file: analysis/heldout_passes.tex
\paragraph{Gains conditional on additional passes.}
We compared Neural DR and Greedy at identical critic weights
(24,576 critic updates) on 768 paired episodes per task. For each
of the twelve deterministic policies we replayed the evaluation
draws and enumerated contract pairs and feasible subsequent payments.
Only one pair per policy matched all 256 episode totals within
$10^{-10}$. DR chose the highest pass probability in both cycles
and Greedy the lowest. The common draws therefore give zero, one
or two additional passes for DR.

\begin{figure}[!htbp]
\centering
\includegraphics[width=\linewidth]{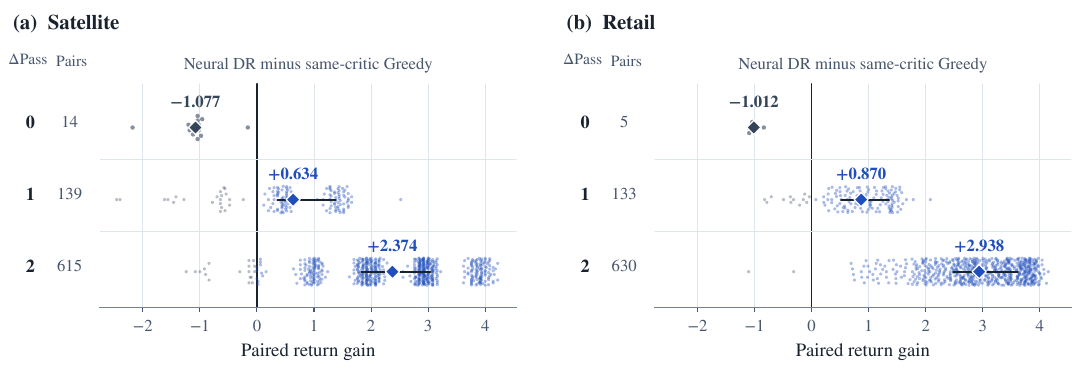}
\caption{Held-out return gains by the difference in pass counts.
Each dot represents one paired episode. Horizontal positions give
observed DR minus Greedy returns. Diamonds and bars show means and
interquartile ranges. The three seeds contribute 256 pairs each.}
\label{fig:heldout_passes}
\end{figure}

With two additional passes the mean gain was $2.374$ on Satellite
and $2.938$ on Retail (Figure~\ref{fig:heldout_passes}). With no
additional passes the median was $-1.04$ on both tasks, equal to the
two forgone initial payments. This last group contained only 14 and
five pairs, respectively. These conditional summaries describe the
realized episodes. They do not isolate a causal effect of passing
inspection or provide additional independent training runs.

%% file: analysis/visibility.tex
\begin{figure}[!htbp]
\centering
\includegraphics[width=\linewidth]{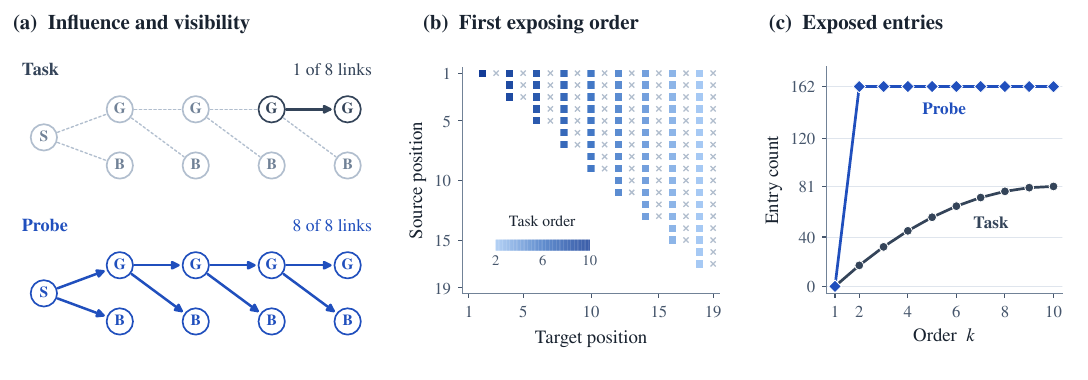}
\caption{Direct visibility of downstream influence in $M_+$. (a) Solid arrows
indicate nonzero links visible in the stated Hessian, dashed links
those masked by the reward. (b) The first task order exposing each
time-ordered entry of $W$ at $H=10$. Crosses denote infinite anchor
order. Blank positions fail the time ordering. (c) Cumulative counts
over all candidate entries at that horizon.}
\label{fig:visibility}
\end{figure}

\paragraph{Which influences have an observable anchor.}
At $H=5$, the chain has eight nonzero influence entries. Only one
survives multiplication by the downstream task contrast in the
Hessian, while all eight survive under the centered probe
(Figure~\ref{fig:visibility}a). At $H=10$ we ask a different question
about all 162 time-ordered entries, including zeros. By
Theorem~\ref{thm:equiv}, a task anchor first exposes the incoming
entry to $j$ at order $\ell_j+1$ when $\ell_j$ is finite.
The task directly exposes 17 entries at order two and 81 by order ten.
The probe exposes all 162 at order two. The count concerns direct
recovery by derivative ratios. Constraints on valid dynamics may
relate entries that lack their own anchor.

\FloatBarrier

%% file: analysis/chain_geometry.tex
\begin{figure}[!htbp]
\centering
\includegraphics[width=\linewidth]{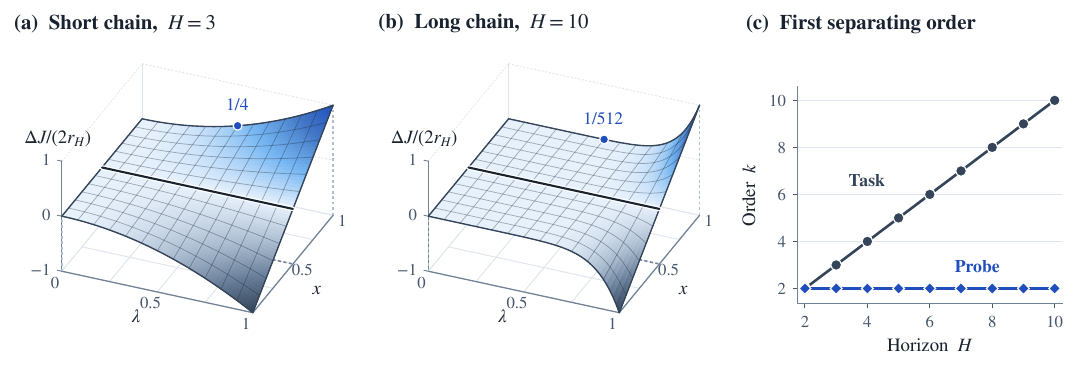}
\caption{Return separation along a common continuation path.
(a,b) Exact Bellman evaluations on the same vertical scale.
The dark line marks $x=1/2$ and the dot marks $(x,\lambda)=(1,1/2)$.
(c) Lowest order at which the two models differ in each channel.
The interpolation fraction $\lambda$ and the local query radius $R$ have different meanings.}
\label{fig:chain_geometry}
\end{figure}

\paragraph{How a decision becomes hard to observe.}
For this visualization only, write $x=x_{1,1}$ for the probability of action~1 at the root. At each subsequent
$\mathrm G$ position, move this probability a fraction $\lambda$ of the
way from its reference value to one. Equation~\eqref{eq:chain} then gives
\[
 \frac{J_+-J_-}{2\mathfrak b_H}=(2x-1)\lambda^{H-1},
 \qquad \mathfrak b_H=\tfrac14(1-1/H)^{H-2}.
\]
At $x=1$ and $\lambda=1/2$, the fraction of the full return difference
falls from $1/4$ at $H=3$ to $1/512$ at $H=10$
(Figure~\ref{fig:chain_geometry}). Yet the mixed probe derivative
linking the root to the next $\mathrm G$ position remains $+1$ in
$M_+$ and $-1$ in $M_-$. It reveals the direction of the first transition
even when the task signal requires improvements at every later layer.

\FloatBarrier

%% file: analysis/midpoint_regret.tex
\begin{figure}[!htbp]
\centering
\includegraphics[width=\linewidth]{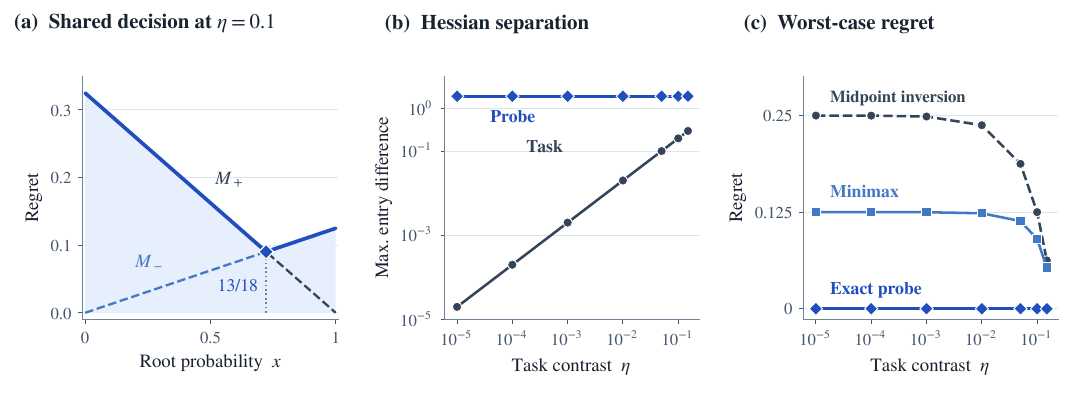}
\caption{Uniform instability with fixed coverage. (a) The solid envelope is
the larger of the two regrets. The diamond minimizes it.
(b) Maximum absolute difference between corresponding Hessian entries.
(c) Worst-case regrets for the midpoint inversion, the best common
decision and separate reconstruction with the exact probe and task
gradient. Markers in (b,c) denote the seven evaluated contrasts.}
\label{fig:midpoint_regret}
\end{figure}

\paragraph{The price of a common observation.}
With optimal continuation and common initial probability $x$, the
two regrets are $(1-x)(C_\eta+\eta)$ and $x(C_\eta-\eta)$.
Their maximum is minimized at $x=(C_\eta+\eta)/(2C_\eta)$, which
equals $13/18$ at $\eta=0.1$ (Figure~\ref{fig:midpoint_regret}).
The task Hessians approach each other at distance $2\eta$, while
the probe Hessians stay two units apart in maximum entry norm.

An adversary with entrywise error budget $\eta$ can report the same
task midpoint in both models. Even the best common decision then
incurs worst-case regret approaching $1/8$ as $\eta$ decreases.
Directly dividing this midpoint by the common task gradient and
planning gives a particular policy with worst-case regret approaching
$1/4$. The first number is intrinsic to the ambiguity. The second
depends on the reconstruction rule.

%% file: analysis/common_optimum.tex
\subsection{When different objectives share an optimum}
To illustrate Proposition~\ref{prop:common}, take a two-layer pair
with $P_\pm(\mathrm G\mid a)=1/2\pm(a-1/2)/2$, zero initial reward
and a uniform reference. The terminal reward is $a$ in $\mathrm G$.
In $\mathrm B$ it is $a$ for the first pair and $1/2$ for the second.
Within each pair the reference return and gradient coincide.
For this visualization, let $x$ and $y$ denote the
action-1 probabilities at the root and in $\mathrm G$,
respectively, and fix action~1 in $\mathrm B$.
Write $\pi_{x,y}$ for the resulting policy and define
\[
 \mathcal R_{\mathrm{pair}}(x,y)
 =
 \max_{\sigma\in\{+,-\}}
 [J_\sigma^*-J_\sigma(\pi_{x,y})].
\]

\begin{figure}[!htbp]
\centering
\includegraphics[width=\linewidth]{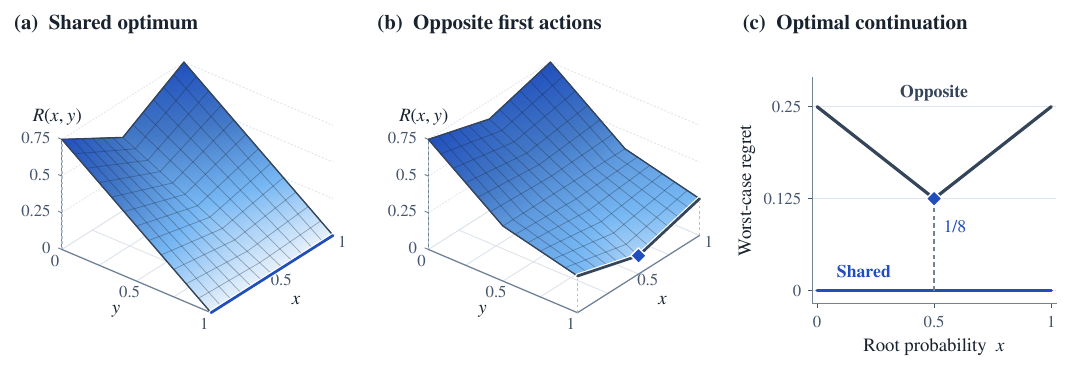}
\caption{Worst-case regret $\mathcal R_{\mathrm{pair}}(x,y)$ over two models with matching first-order
observations at the fully uniform reference. (a,b) The displayed
slice fixes the terminal $\mathrm B$ action at one to include an
optimal continuation. (c) At $y=1$, one pair admits every root
mixture, while the other has a unique minimax mixture at $x=1/2$.}
\label{fig:common_optimum}
\end{figure}

In the first pair the objectives differ by up to $1/2$ on this
slice, yet $y=1$ yields zero regret for every $x$
(Figure~\ref{fig:common_optimum}). In the second pair the largest
difference is only $1/4$, but at $y=1$ the worst regret is
$1/8+|x-1/2|/4$. The best common policy still loses $1/8$.
The change in optimal action sets determines whether the ambiguity
costs return. These calculations concern the two specified pairs.

\FloatBarrier

%% file: analysis/cyclic_direction.tex
\begin{figure}[!htbp]
\centering
\includegraphics[width=\linewidth]{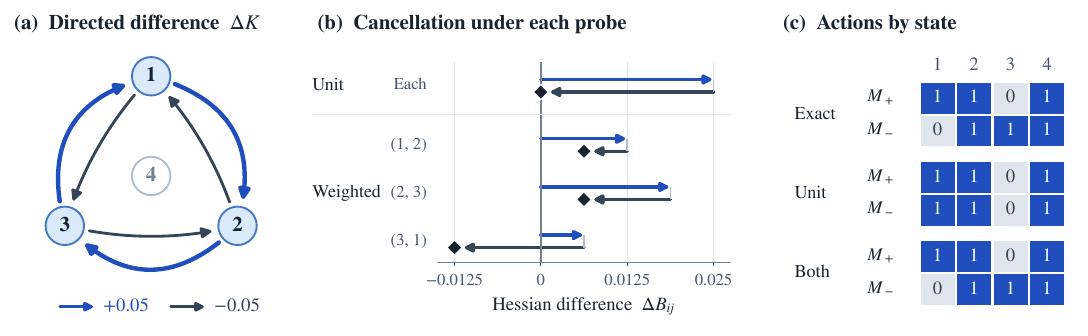}
\caption{Directional information in the four-state example.
(a) Signed differences in influence. State four has no incident
difference. (b) Contributions to the symmetric Hessian before and
after weighting the endpoints. (c) Actions obtained by enumerating
the 16 deterministic policies with the true and reconstructed values.}
\label{fig:cyclic_direction}
\end{figure}

\paragraph{Recovering the direction of a cycle.}
Write $\Delta K=K^+-K^-$. Since $d_i=1/2$ and the perturbation is
skew-symmetric, the two directed contributions to the unit-probe
Hessian cancel. The weighted probe leaves
$\Delta B^{(2)}_{ij}=(\beta_j-\beta_i)\Delta K_{ij}/2$.
The entries for $(1,2)$, $(2,3)$ and $(3,1)$ are respectively
$0.00625$, $0.00625$ and $-0.0125$
(Figure~\ref{fig:cyclic_direction}). This exposes the direction
lost under equal weights.

Using the task Hessian, the unit-probe Hessian and the zero row
sums, a minimum-norm reconstruction selected $(1,1,0,1)$ for both
models. It was correct only in $M_+$. With both probes the recovered
optima agreed with enumeration in both models. The one-probe
choice illustrates a particular solution of the ambiguous linear
system. The impossibility of choosing correctly in both models
follows from their common observations and distinct unique optima.

\FloatBarrier

%% file: ref.bib
@book{puterman2014markov,
  title={Markov decision processes: discrete stochastic dynamic programming},
  author={Puterman, Martin L},
  year={2014},
  publisher={John Wiley \& Sons}
}

@book{sutton1998reinforcement,
  title={Reinforcement learning: An introduction},
  author={Sutton, Richard S and Barto, Andrew G and Barto, Andrew},
  volume={1},
  number={1},
  year={1998},
  publisher={MIT press, Cambridge}
}

@article{williams1992simple,
  title={Simple statistical gradient-following algorithms for connectionist reinforcement learning},
  author={Williams, Ronald J},
  journal={Machine learning},
  volume={8},
  number={3},
  pages={229--256},
  year={1992},
  publisher={Springer}
}

@article{tang2026malinzero,
  title={Malinzero: Efficient low-dimensional search for mastering complex multi-agent planning},
  author={Tang, Sizhe and Chen, Jiayu and Lan, Tian},
  journal={Advances in Neural Information Processing Systems},
  volume={38},
  pages={75248--75278},
  year={2026}
}

@inproceedings{zhanggeometric,
  title={Geometric Coherence Learning for Structuring Value Functions in Plain MDPs},
  author={Zhang, Zuyuan and Fang, Zeyu and Lan, Tian},
  booktitle={Forty-third International Conference on Machine Learning}
}

@article{tang2026nonzero,
  title={Nonzero: Interaction-guided exploration for multi-agent monte carlo tree search},
  author={Tang, Sizhe and Zhang, Zuyuan and Imani, Mahdi and Lan, Tian},
  journal={arXiv preprint arXiv:2605.00751},
  year={2026}
}

@inproceedings{zhanghodgeflow,
  title={HodgeFlow Policy Search by Topologically Dissecting Temporal-Difference Signals in Non-Markovian Environments},
  author={Zhang, Zuyuan and Tang, Sizhe and Lan, Tian},
  booktitle={Forty-third International Conference on Machine Learning}
}

@inproceedings{tang2026towards,
  title={Towards Low-Dimensional Search for Mastering Multi-Agent Planning},
  author={Tang, Sizhe and Li, Yu and Imani, Mahdi and Lan, Tian},
  booktitle={Proceedings of the AAAI Symposium Series},
  volume={8},
  number={1},
  pages={613--617},
  year={2026}
}

@article{tang2026meld,
  title={MELD: Recursive Self-Improvement via Hierarchical Coordination for Multi-Agent Scientific Discovery},
  author={Tang, Sizhe and Zhang, Zuyuan and Fang, Zeyu and Lan, Tian},
  journal={arXiv preprint arXiv:2610.24454},
  year={2026}
}

@article{sutton1999policy,
  title={Policy gradient methods for reinforcement learning with function approximation},
  author={Sutton, Richard S and McAllester, David and Singh, Satinder and Mansour, Yishay},
  journal={Advances in neural information processing systems},
  volume={12},
  year={1999}
}

@article{agarwal2021theory,
  title={On the theory of policy gradient methods: Optimality, approximation, and distribution shift},
  author={Agarwal, Alekh and Kakade, Sham M and Lee, Jason D and Mahajan, Gaurav},
  journal={Journal of Machine Learning Research},
  volume={22},
  number={98},
  pages={1--76},
  year={2021}
}

@article{furmston2016approximate,
  title={Approximate newton methods for policy search in markov decision processes},
  author={Furmston, Thomas and Lever, Guy and Barber, David},
  journal={Journal of Machine Learning Research},
  volume={17},
  number={226},
  pages={1--51},
  year={2016}
}

@inproceedings{tang2020taylor,
  title={Taylor expansion policy optimization},
  author={Tang, Yunhao and Valko, Michal and Munos, R{\'e}mi},
  booktitle={International Conference on Machine Learning},
  pages={9397--9406},
  year={2020},
  organization={PMLR}
}

@article{li2023softmax,
  title={Softmax policy gradient methods can take exponential time to converge: G. Li et al.},
  author={Li, Gen and Wei, Yuting and Chi, Yuejie and Chen, Yuxin},
  journal={Mathematical Programming},
  volume={201},
  number={1},
  pages={707--802},
  year={2023},
  publisher={Springer}
}

@inproceedings{kakade2002approximately,
  title={Approximately optimal approximate reinforcement learning},
  author={Kakade, Sham and Langford, John},
  booktitle={Proceedings of the nineteenth international conference on machine learning},
  pages={267--274},
  year={2002}
}

@article{zhang2026matrix,
  title={Matrix-Space Reinforcement Learning for Reusing Local Transition Geometry},
  author={Zhang, Zuyuan and Joe-Wong, Carlee and Lan, Tian},
  journal={arXiv preprint arXiv:2605.14304},
  year={2026}
}

@article{dayan1993improving,
  title={Improving generalization for temporal difference learning: The successor representation},
  author={Dayan, Peter},
  journal={Neural computation},
  volume={5},
  number={4},
  pages={613--624},
  year={1993},
  publisher={MIT Press}
}

@article{barreto2017successor,
  title={Successor features for transfer in reinforcement learning},
  author={Barreto, Andr{\'e} and Dabney, Will and Munos, R{\'e}mi and Hunt, Jonathan J and Schaul, Tom and Van Hasselt, Hado and Silver, David},
  journal={Advances in neural information processing systems},
  volume={30},
  year={2017}
}

@inproceedings{barreto2018transfer,
  title={Transfer in deep reinforcement learning using successor features and generalised policy improvement},
  author={Barreto, Andre and Borsa, Diana and Quan, John and Schaul, Tom and Silver, David and Hessel, Matteo and Mankowitz, Daniel and Zidek, Augustin and Munos, Remi},
  booktitle={International conference on machine learning},
  pages={501--510},
  year={2018},
  organization={PMLR}
}

@article{grimm2020value,
  title={The value equivalence principle for model-based reinforcement learning},
  author={Grimm, Christopher and Barreto, Andr{\'e} and Singh, Satinder and Silver, David},
  journal={Advances in neural information processing systems},
  volume={33},
  pages={5541--5552},
  year={2020}
}

@article{grimm2021proper,
  title={Proper value equivalence},
  author={Grimm, Christopher and Barreto, Andr{\'e} and Farquhar, Greg and Silver, David and Singh, Satinder},
  journal={Advances in neural information processing systems},
  volume={34},
  pages={7773--7786},
  year={2021}
}

@inproceedings{jin2020reward,
  title={Reward-free exploration for reinforcement learning},
  author={Jin, Chi and Krishnamurthy, Akshay and Simchowitz, Max and Yu, Tiancheng},
  booktitle={International conference on machine learning},
  pages={4870--4879},
  year={2020},
  organization={PMLR}
}

@article{touati2021learning,
  title={Learning one representation to optimize all rewards},
  author={Touati, Ahmed and Ollivier, Yann},
  journal={Advances in Neural Information Processing Systems},
  volume={34},
  pages={13--23},
  year={2021}
}

@article{touati2022does,
  title={Does zero-shot reinforcement learning exist?},
  author={Touati, Ahmed and Rapin, J{\'e}r{\'e}my and Ollivier, Yann},
  journal={arXiv preprint arXiv:2209.14935},
  year={2022}
}

@article{eysenbach2022contrastive,
  title={Contrastive learning as goal-conditioned reinforcement learning},
  author={Eysenbach, Benjamin and Zhang, Tianjun and Levine, Sergey and Salakhutdinov, Russ R},
  journal={Advances in Neural Information Processing Systems},
  volume={35},
  pages={35603--35620},
  year={2022}
}

@article{kanamori2009least,
  title={A least-squares approach to direct importance estimation},
  author={Kanamori, Takafumi and Hido, Shohei and Sugiyama, Masashi},
  journal={The Journal of Machine Learning Research},
  volume={10},
  pages={1391--1445},
  year={2009},
  publisher={JMLR. org}
}

@inproceedings{ng1999policy,
  title={Policy invariance under reward transformations: Theory and application to reward shaping},
  author={Ng, Andrew Y and Harada, Daishi and Russell, Stuart},
  booktitle={Icml},
  volume={99},
  pages={278--287},
  year={1999},
  organization={Citeseer}
}

@article{sontag2009input,
  title={Input classes for identifiability of bilinear systems},
  author={Sontag, Eduardo D and Wang, Yuan and Megretski, Alexandre},
  journal={IEEE Transactions on Automatic Control},
  volume={54},
  number={2},
  pages={195--207},
  year={2009},
  publisher={IEEE}
}

@article{arjona2019rudder,
  title={Rudder: Return decomposition for delayed rewards},
  author={Arjona-Medina, Jose A and Gillhofer, Michael and Widrich, Michael and Unterthiner, Thomas and Brandstetter, Johannes and Hochreiter, Sepp},
  journal={Advances in Neural Information Processing Systems},
  volume={32},
  year={2019}
}

@article{pignatelli2023survey,
  title={A survey of temporal credit assignment in deep reinforcement learning},
  author={Pignatelli, Eduardo and Ferret, Johan and Geist, Matthieu and Mesnard, Thomas and van Hasselt, Hado and Pietquin, Olivier and Toni, Laura},
  journal={arXiv preprint arXiv:2312.01072},
  year={2023}
}

@inproceedings{efroni2021reinforcement,
  title={Reinforcement learning with trajectory feedback},
  author={Efroni, Yonathan and Merlis, Nadav and Mannor, Shie},
  booktitle={Proceedings of the AAAI conference on artificial intelligence},
  volume={35},
  number={8},
  pages={7288--7295},
  year={2021}
}

@article{zhang2026operator,
  title={Operator-guided invariance learning for continuous reinforcement learning},
  author={Zhang, Zuyuan and Yu, Fei Xu and Lan, Tian},
  journal={arXiv preprint arXiv:2605.06500},
  year={2026}
}

@article{cassel2024near,
  title={Near-optimal regret in linear mdps with aggregate bandit feedback},
  author={Cassel, Asaf and Luo, Haipeng and Rosenberg, Aviv and Sotnikov, Dmitry},
  journal={arXiv preprint arXiv:2405.07637},
  year={2024}
}

@article{lancewicki2025near,
  title={Near-optimal regret using policy optimization in online mdps with aggregate bandit feedback},
  author={Lancewicki, Tal and Mansour, Yishay},
  journal={arXiv preprint arXiv:2502.04004},
  year={2025}
}

@article{chen2026outcome,
  title={Outcome-based online reinforcement learning: Algorithms and fundamental limits},
  author={Chen, Fan and Jia, Zeyu and Rakhlin, Alexander and Xie, Tengyang},
  journal={Advances in Neural Information Processing Systems},
  volume={38},
  pages={106095--106133},
  year={2026}
}

@article{zhang2026geometry,
  title={Geometry of drifting mdps with path-integral stability certificates},
  author={Zhang, Zuyuan and Imani, Mahdi and Lan, Tian},
  journal={arXiv preprint arXiv:2601.21991},
  year={2026}
}

@article{bleile2025relative,
  title={A relative ignorability framework for decision-relevant observability in control theory and reinforcement learning},
  author={Bleile, MaryLena and Phung, Minh-Nhat and Tran, Minh-Binh},
  journal={arXiv preprint arXiv:2504.07722},
  year={2025}
}

@article{levine2020offline,
  title={Offline reinforcement learning: Tutorial, review, and perspectives on open problems},
  author={Levine, Sergey and Kumar, Aviral and Tucker, George and Fu, Justin},
  journal={arXiv preprint arXiv:2005.01643},
  year={2020}
}

@inproceedings{jin2021pessimism,
  title={Is pessimism provably efficient for offline rl?},
  author={Jin, Ying and Yang, Zhuoran and Wang, Zhaoran},
  booktitle={International conference on machine learning},
  pages={5084--5096},
  year={2021},
  organization={PMLR}
}

@inproceedings{ross2011reduction,
  title={A reduction of imitation learning and structured prediction to no-regret online learning},
  author={Ross, St{\'e}phane and Gordon, Geoffrey and Bagnell, Drew},
  booktitle={Proceedings of the fourteenth international conference on artificial intelligence and statistics},
  pages={627--635},
  year={2011},
  organization={JMLR Workshop and Conference Proceedings}
}

@article{zhang2026minimal,
  title={Minimal Markovization via stable quotients in holonomy-cover decision processes},
  author={Zhang, Zuyuan and Chen, Yongshan and Imani, Mahdi and Lan, Tian},
  journal={arXiv preprint arXiv:2607.27132},
  year={2026}
}

@article{ernst2005tree,
  title={Tree-based batch mode reinforcement learning},
  author={Ernst, Damien and Geurts, Pierre and Wehenkel, Louis},
  journal={Journal of Machine Learning Research},
  volume={6},
  year={2005},
  publisher={Microtome Publishing, Brookline, United States-Massachusetts}
}

@article{kumar2020conservative,
  title={Conservative q-learning for offline reinforcement learning},
  author={Kumar, Aviral and Zhou, Aurick and Tucker, George and Levine, Sergey},
  journal={Advances in neural information processing systems},
  volume={33},
  pages={1179--1191},
  year={2020}
}

@article{kostrikov2021offline,
  title={Offline reinforcement learning with implicit q-learning},
  author={Kostrikov, Ilya and Nair, Ashvin and Levine, Sergey},
  journal={arXiv preprint arXiv:2110.06169},
  year={2021}
}

@book{tsybakov2009introduction,
  title={Introduction to nonparametric estimation},
  author={Tsybakov, Alexandre B and Zaiats, Vladimir},
  volume={11},
  year={2009},
  publisher={Springer}
}

@article{hoeffding1963probability,
  title={Probability inequalities for sums of bounded random variables},
  author={Hoeffding, Wassily},
  journal={Journal of the American statistical association},
  volume={58},
  number={301},
  pages={13--30},
  year={1963},
  publisher={Taylor \& Francis}
}

@article{kaufmann2016complexity,
  title={On the complexity of best-arm identification in multi-armed bandit models},
  author={Kaufmann, Emilie and Capp{\'e}, Olivier and Garivier, Aur{\'e}lien},
  journal={The Journal of Machine Learning Research},
  volume={17},
  number={1},
  pages={1--42},
  year={2016},
  publisher={JMLR. org}
}

@misc{uciBike,
  author       = {Hadi Fanaee{-}T},
  title        = {Bike Sharing Dataset},
  publisher    = {{UCI-MLR}},
  year         = {2013},
  month        = dec,
  howpublished = {\url{https://doi.org/10.24432/C5W894}},
  note         = {Accessed on YYYY-MM-DD.},
  url          = {https://doi.org/10.24432/C5W894},
  doi          = {10.24432/C5W894},
  bibsource    = {dblp computer science bibliography, https://dblp.org}
}

@misc{uciRetail,
  author       = {Daqing Chen},
  title        = {Online Retail {II}},
  publisher    = {{UCI-MLR}},
  year         = {2019},
  month        = sep,
  howpublished = {\url{https://doi.org/10.24432/C5CG6D}},
  note         = {Accessed on YYYY-MM-DD.},
  url          = {https://doi.org/10.24432/C5CG6D},
  doi          = {10.24432/C5CG6D},
  bibsource    = {dblp computer science bibliography, https://dblp.org}
}

@misc{uciHAR,
  author       = {Jorge Luis Reyes{-}Ortiz and
                  Davide Anguita and
                  Alessandro Ghio and
                  Luca Oneto and
                  Xavier Parra},
  title        = {Human Activity Recognition Using Smartphones},
  publisher    = {{UCI-MLR}},
  year         = {2012},
  month        = dec,
  howpublished = {\url{https://doi.org/10.24432/C54S4K}},
  note         = {Accessed on YYYY-MM-DD.},
  url          = {https://doi.org/10.24432/C54S4K},
  doi          = {10.24432/C54S4K},
  bibsource    = {dblp computer science bibliography, https://dblp.org}
}

@misc{uciSat,
  author       = {Ashwin Srinivasan},
  title        = {Statlog (Landsat Satellite)},
  publisher    = {{UCI-MLR}},
  year         = {1993},
  month        = feb,
  howpublished = {\url{https://doi.org/10.24432/C55887}},
  note         = {Accessed on YYYY-MM-DD.},
  url          = {https://doi.org/10.24432/C55887},
  doi          = {10.24432/C55887},
  bibsource    = {dblp computer science bibliography, https://dblp.org}
}

@misc{uciApp,
  author       = {Luis Candanedo},
  title        = {Appliances energy prediction},
  publisher    = {{UCI-MLR}},
  year         = {2017},
  month        = feb,
  howpublished = {\url{https://doi.org/10.24432/C5VC8G}},
  note         = {Accessed on YYYY-MM-DD.},
  url          = {https://doi.org/10.24432/C5VC8G},
  doi          = {10.24432/C5VC8G},
  bibsource    = {dblp computer science bibliography, https://dblp.org}
}

@misc{uciBean,
  title        = {Dry Bean},
  publisher    = {{UCI-MLR}},
  year         = {2020},
  month        = sep,
  howpublished = {\url{https://doi.org/10.24432/C50S4B}},
  note         = {Accessed on YYYY-MM-DD.},
  url          = {https://doi.org/10.24432/C50S4B},
  doi          = {10.24432/C50S4B},
  bibsource    = {dblp computer science bibliography, https://dblp.org}
}

@inproceedings{sanner2010,
  author       = {Thomas Keller and
                  Patrick Eyerich},
  editor       = {Lee McCluskey and
                  Brian Charles Williams and
                  Jos{\'{e}} Reinaldo Silva and
                  Blai Bonet},
  title        = {{PROST:} Probabilistic Planning Based on {UCT}},
  booktitle    = {Proceedings of the Twenty-Second International Conference on Automated
                  Planning and Scheduling, {ICAPS} 2012, Atibaia, S{\~{a}}o Paulo, Brazil,
                  June 25-19, 2012},
  publisher    = {{AAAI}},
  year         = {2012},
  url          = {http://www.aaai.org/ocs/index.php/ICAPS/ICAPS12/paper/view/4715},
  bibsource    = {dblp computer science bibliography, https://dblp.org}
}

@article{ippc2011,
  author       = {Amanda Jane Coles and
                  Andrew Coles and
                  Angel Garc{\'{\i}}a Olaya and
                  Sergio Jim{\'{e}}nez Celorrio and
                  Carlos Linares L{\'{o}}pez and
                  Scott Sanner and
                  Sungwook Yoon},
  title        = {A Survey of the Seventh International Planning Competition},
  journal      = {{AI} Mag.},
  volume       = {33},
  number       = {1},
  pages        = {83--88},
  year         = {2012},
  url          = {https://doi.org/10.1609/aimag.v33i1.2392},
  doi          = {10.1609/AIMAG.V33I1.2392},
  bibsource    = {dblp computer science bibliography, https://dblp.org}
}
